\documentclass[11pt]{article}
\usepackage[margin=1in]{geometry}
\usepackage{amsmath,amssymb,amsthm,bm}
\usepackage{graphicx}
\usepackage{natbib}
\usepackage{hyperref}
\usepackage{enumitem}

\usepackage{xcolor}
\usepackage{algorithm}

\newtheorem{theorem}{Theorem}[section]
\newtheorem{proposition}{Proposition}[section]
\newtheorem{lemma}{Lemma}[section]

\title{Feature-Based Transfer Learning via Dependence-Adjusted False Negative Control}
\author{Xinge Jessie Jeng and Jingtian Bai\\
	Department of Statistics, North Carolina State University}
\date{}

\begin{document}
\maketitle

\raggedbottom

\begin{abstract}
Transfer learning improves prediction in a target domain by leveraging information from related source domains. Among existing approaches, feature-based transfer learning provides a natural strategy for high-dimensional regression by using source-domain information to guide feature extraction while fitting the prediction model in the target domain, thereby accommodating heterogeneous effect sizes across domains. However, there is limited theoretical understanding of when and why source-guided feature extraction improves target-domain prediction. We study a subset-based feature transfer framework for high-dimensional linear regression that requires only source-domain summary statistics, making it applicable when individual-level source data are unavailable because of privacy or data-sharing constraints. Source-domain information is first used to construct a reduced predictor set through false negative control (FNC), and the retained predictors are subsequently refitted in the target domain using ridge or ridgeless regression.

We develop a general analytical framework for studying subset-based feature transfer under linear regression and derive explicit prediction theories for ridge and ridgeless regression. The resulting theory identifies the target signal retention rate and reduced model dimension as the two fundamental quantities governing prediction improvement, and establishes estimator-specific conditions under which the gain from dimension reduction outweighs the loss caused by missing target signals. Guided by these theoretical insights, we develop a dependence-adjusted FNC procedure that exploits arbitrary covariance dependence among source-domain summary statistics to improve weak-signal recovery while producing compact reduced models. We further establish end-to-end theoretical guarantees for the resulting dependence-adjusted transfer learning procedures.

Extensive simulation studies demonstrate that the proposed dependence-adjusted FNC+Ridge and FNC+Ridgeless procedures consistently outperform existing benchmark methods across sparse and dense models with both independent and correlated predictors, particularly when the source and target domains exhibit substantial signal overlap. Taken together, the prediction theory and dependence-adjusted methodology provide both a theoretical foundation for feature-based transfer learning and a practical framework for high-dimensional prediction using only source-domain summary statistics.
\end{abstract}

\section{Introduction}

Transfer learning aims to improve prediction in a target domain by leveraging information from one or more related source domains
\citep{pan2010survey,weiss2016survey,zhuang2020comprehensive}.
It has become increasingly important in high-dimensional statistical learning, with applications in statistical genetics, biomedical studies, medical imaging, and other scientific fields where labeled target-domain data are limited but information from large external studies is available
\citep{li2022transfer,jeng2023transfer,zhang2025transfer}.
By exploiting shared predictive information across related populations or studies, transfer learning can improve prediction accuracy beyond what is achievable using target-domain data alone.

A fundamental challenge in transfer learning is domain heterogeneity. Source and target domains may differ in predictor distributions, dependence structures, effect sizes, noise levels, and other characteristics of the underlying data-generating mechanisms. Ignoring these differences can introduce bias and even degrade target-domain prediction, a phenomenon commonly referred to as \emph{negative transfer} \citep{zhang2022survey}. Effective transfer learning therefore requires identifying information that is relevant across domains while adapting the prediction model to the target population.

\subsection{Feature-based transfer learning}

Transfer learning methods can be broadly categorized into instance-based, parameter-based, feature-based, and relation-based approaches
\citep{pan2010survey,weiss2016survey,zhuang2020comprehensive}.
Among these, feature-based approaches leverage source-domain information to construct, transform, or select predictors for target-domain learning. This broad class encompasses feature augmentation, feature mapping, representation learning, and feature subset selection. Representative methods include Feature Augmentation \citep{daume2007frustratingly}, Transfer Component Analysis \citep{pan2011domain}, Joint Distribution Adaptation \citep{long2013transfer}, Subspace Alignment \citep{fernando2013unsupervised}, an Correlation Alignment \citep{sun2016return}. Other developments include concept-based transfer \citep{zhuang2013concept} and adversarial domain adaptation \citep{hassanpour2023survey}. These approaches primarily seek to construct feature representations that facilitate knowledge transfer across domains.

In parallel, transfer learning for high-dimensional regression has received growing attention in the statistical literature, with particular emphasis on theoretical guarantees for estimation and prediction
\citep{li2022transfer,chang2024heterogeneous,li2024estimation,cai2024transfer,zhang2025transfer,li2023transfer1}.
Much of this literature focuses on transferring regression coefficients or other model parameters across related studies, often by exploiting similarities in the underlying regression models. Related theoretical developments are also reviewed in \citet{zhu2026recent}. Although these methods provide effective ways to borrow information across domains, their transfer mechanisms differ from approaches that use source information primarily to guide feature extraction.

The present paper focuses on \emph{subset-based feature transfer}, in which source-domain information is used to select a subset of the original predictors before fitting a prediction model in the target domain. Unlike methods that construct transformed feature representations, subset-based transfer preserves the original feature identities. It also differs from parameter-based transfer methods by separating source-guided feature extraction from target-specific parameter estimation. This separation is particularly attractive when source and target regression coefficients differ, since the effects of retained predictors are estimated entirely from target-domain data rather than transferred directly from the source domain.

Subset-based feature transfer offers two potential advantages in high-dimensional regression. First, source-domain information can help identify potentially informative predictors when the target sample size is insufficient for reliable feature screening. Second, removing irrelevant predictors reduces the dimensionality of the target regression problem and may improve estimation stability and prediction accuracy. The approach is especially appealing when only source-domain summary statistics are available, as it avoids the need to access individual-level source observations while preserving interpretability and computational efficiency.

However, feature extraction does not necessarily improve prediction. Screening typically removes some informative predictors along with irrelevant ones. Although eliminating irrelevant predictors reduces model complexity and can lower estimation variability, discarding informative predictors results in a loss of predictive signal. Consequently, the effectiveness of feature transfer depends on balancing two competing objectives: retaining sufficient target-relevant signal and achieving substantial dimension reduction.

This trade-off is particularly important for ridge and ridgeless regression. In high-dimensional settings, their prediction performance depends on signal strength, regularization, model dimensionality, and predictor covariance structure
\citep{dobriban2018high,hastie2022surprises}.
Moreover, ridgeless regression can exhibit favorable prediction properties even in overparameterized regimes under suitable conditions
\citep{bartlett2020benign,hastie2022surprises}.
These results suggest that the predictive benefits of feature extraction cannot be assessed solely through variable selection accuracy. Instead, feature extraction should be evaluated in terms of how much predictive information it preserves relative to the reduction in model complexity.

Despite substantial progress in high-dimensional transfer learning, the theoretical foundations of subset-based feature transfer remain underdeveloped. Existing studies have largely emphasized parameter transfer, feature representation, or the accuracy of feature selection, whereas the connection between source-guided feature extraction and downstream target-domain prediction has received comparatively limited attention. In particular, a general characterization of how signal retention and dimension reduction jointly determine prediction improvement remains lacking. Establishing this connection is essential both for understanding when feature transfer is beneficial and for designing screening procedures that explicitly target improved prediction.

\subsection{Our approach}

Motivated by these considerations, we develop a prediction-oriented framework for subset-based feature transfer in high-dimensional linear regression. Rather than starting with a particular screening algorithm, we first establish a general theoretical characterization of how feature extraction affects downstream prediction. The analysis identifies two fundamental quantities governing prediction improvement: the target signal retention rate and the complexity of the reduced target model. By characterizing their joint effects on ridge and ridgeless regression, the theory provides a principled foundation for designing feature extraction procedures that balance predictive information retention against dimension reduction.

Guided by this characterization, we propose a two-stage transfer learning procedure. In the first stage, source-domain summary statistics are used to construct a reduced feature set through dependence-adjusted false negative control (FNC). The screening procedure is designed to retain a prescribed proportion of informative source-domain predictors while removing a substantial number of irrelevant features. In the second stage, ridge or ridgeless regression is fitted using the retained predictors and target-domain data. Because regression coefficients are estimated entirely from target-domain observations, the resulting predictor can accommodate heterogeneous effect sizes across domains while exploiting source-domain information to guide feature extraction.

The proposed screening procedure builds on the literature on false negative control in high-dimensional variable selection
\citep{jeng2019variable,jeng2019efficient,jeng2024weak}.
A key challenge is that source-domain summary statistics may exhibit substantial dependence induced by correlations among predictors. Such dependence can affect the identification of weak signals and the accuracy of feature screening. Related research has investigated false discovery proportion and signal proportion estimation under general dependence
\citep{fan2012estimating,jeng2023estimating,bai2025enhancing}.
By incorporating dependence adjustment into FNC, our approach seeks to improve the retention of weak predictive signals while producing compact reduced models, thereby addressing both quantities identified by the general prediction theory.

Our work is closely related to \citet{jeng2023transfer}, who proposed an FNC-based transfer learning procedure combining marginal feature screening with LASSO retraining. The present paper extends this framework in three fundamental directions. First, we develop a dependence-adjusted FNC procedure that accounts for general covariance dependence among source-domain summary statistics, improving the recovery of weak predictive signals. Second, we consider ridge and ridgeless regression for target-domain model fitting, extending the framework beyond sparse regression to settings where predictive information may be distributed across many correlated predictors. Third, and more fundamentally, we establish a general prediction theory for subset-based feature transfer and connect its prediction guarantees to the properties of the proposed dependence-adjusted screening procedure.

The main contributions of this paper are summarized as follows.

\begin{enumerate}
	
	\item \textbf{A general prediction theory for subset-based feature transfer.}
	We develop a theoretical framework that characterizes the prediction performance of ridge and ridgeless regression following feature extraction. The analysis identifies the target signal retention rate and reduced model complexity as two fundamental quantities governing prediction improvement. We establish estimator-specific conditions under which feature extraction improves prediction, thereby characterizing the trade-off between preserving predictive information and reducing model complexity.
	
	\item \textbf{Dependence-adjusted false negative control for source-guided feature extraction.}
	Motivated by the prediction theory, we develop an FNC procedure that accounts for general covariance dependence among source-domain summary statistics. The procedure is designed to improve weak-signal retention while removing irrelevant predictors, producing reduced models with favorable signal retention and dimensionality. It requires only source-domain summary statistics and does not rely on individual-level source observations.
	
	\item \textbf{End-to-end theoretical guarantees and prediction performance.}
	We establish theoretical guarantees for the resulting dependence-adjusted FNC+Ridge and FNC+Ridgeless procedures, connecting their prediction performance to source--target signal similarity and the FNP control level. These results characterize conditions under which source-guided feature extraction improves target-domain prediction and provide guidance on the degree of feature reduction. Extensive simulations demonstrate prediction gains across sparse and dense models with independent and correlated predictors, particularly when the source and target domains share substantial predictive information.
	
\end{enumerate}

\section{Prediction Theory for Subset-Based Feature Transfer}
\label{sec:general_theory}

In this section, we develop a general analytical framework for subset-based feature transfer under high-dimensional linear regression. Rather than analyzing any particular feature extraction procedure, the framework characterizes the extracted feature set through two quantities: the target signal retention rate and the reduced model dimension. Within this framework, we derive estimator-specific prediction theories for ridge and ridgeless regression, establishing explicit conditions under which feature extraction improves prediction.

Sections~\ref{sec:framework}--\ref{sec:measures} introduce the general subset-based feature transfer framework and define the key quantities used throughout the analysis. Section~\ref{sec:ridge} specializes the framework to ridge regression and establishes explicit conditions under which feature extraction improves prediction. Section~\ref{sec:ridgeless} develops the corresponding prediction theory for ridgeless regression. Finally, Section~\ref{sec:implication} discusses the implications of these theoretical results for designing feature extraction procedures that retain sufficient target signals while achieving substantial dimension reduction.

\subsection{Subset-Based Feature Transfer Framework} \label{sec:framework}

We consider a two-domain transfer learning setting consisting of a source domain used for feature extraction and a target domain used for model fitting and prediction.

Suppose the source domain provides feature-wise summary statistics
\begin{equation}
	\label{def:model_fnc}
	(Z_1,\ldots,Z_m)^T
	\sim
	N(\boldsymbol{\mu},\boldsymbol{\Sigma}),
\end{equation}
where $\boldsymbol{\mu}=(\mu_1,\ldots,\mu_m)^T$ is an unknown mean vector and $\boldsymbol{\Sigma}$ is an arbitrary correlation matrix. The summary statistics may arise from an arbitrary underlying source-domain model. This formulation accommodates applications in which only feature-wise summary statistics are available from the source domain, for example SNP-level summary statistics from genome-wide association studies (GWAS), whereas individual-level source data remain unavailable because of privacy or data-sharing restrictions \citep{zhao2023cross, jeng2023transfer}.

In the target domain, we consider the linear regression model
\begin{equation}
	\label{def:target-model}
	\mathbf y
	=
	\mathbf X\boldsymbol{\beta}
	+
	\boldsymbol{\xi},
	\qquad
	y_i
	=
	\mathbf x_i^T\boldsymbol{\beta}
	+
	\xi_i,
	\quad
	i=1,\ldots,n,
\end{equation}
where $\mathbf x_i\in\mathbb R^p$ are independent predictor vectors satisfying
\[
\mathrm E(\mathbf x_i)=0,
\qquad
\mathrm{Cov}(\mathbf x_i)=\boldsymbol{\Lambda}.
\]
Specifically, we assume
\[
\mathbf x_i
=
\boldsymbol{\Lambda}^{1/2}\mathbf z_i,
\]
where the components of
$\mathbf z_i=(z_{i1},\ldots,z_{ip})^T$
are mutually independent (but not necessarily identically distributed) with
\[
\mathrm E(z_{ij})=0,
\qquad
\mathrm{Var}(z_{ij})
=
\mathrm E(z_{ij}^2)
=
1.
\]
The regression errors satisfy
\[
\mathrm E(\xi_i)=0,
\qquad
\mathrm{Var}(\xi_i)=\sigma^2,
\]
and are independent of $\mathbf x_i$.
The regression coefficient vector $\boldsymbol{\beta}$ is treated as fixed, and the signal-to-noise ratio is defined as
\[
\mathrm{SNR}
=
\|\boldsymbol{\beta}\|_2^2/\sigma^2.
\]

\begin{figure}[!htbp]
	\centering
	\includegraphics[width=1\textwidth]{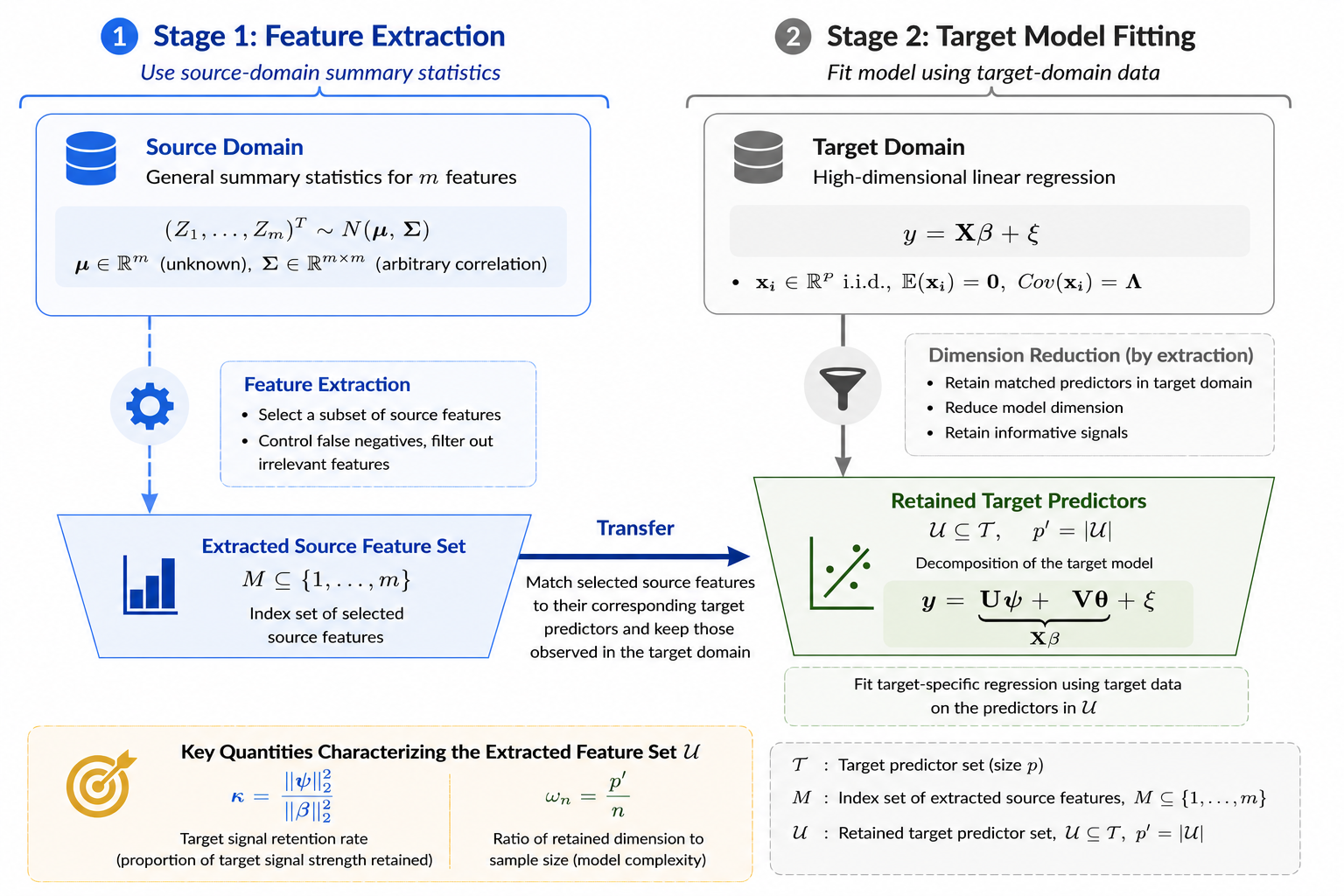}
	\caption{Workflow of the subset-based feature transfer framework and the two key quantities characterizing feature extraction quality.} \label{fig:workflow}
\end{figure}

A feature extraction procedure uses the source-domain summary statistics to select a subset of source features with index set
\[
M\subseteq\{1,\ldots,m\}.
\]
The selected source features are then transferred to the target domain by matching each selected feature to its corresponding target predictor. Let
$\mathcal U$ denote the resulting set of retained target predictors, and let
\[
p'
=
|\mathcal U|
\]
be the dimension of the reduced predictor set. The target prediction model is subsequently fitted using only the predictors in $\mathcal U$. The overall workflow is illustrated in Figure~\ref{fig:workflow}.

Throughout the paper, we do not assume that the source and target feature spaces are identical. We require only that each selected source feature has a unique corresponding predictor whenever that predictor is observed in the target domain.

\subsection{Characterizing Feature Extraction} \label{sec:measures}

The prediction performance of the reduced model depends on both the amount of predictive information retained after feature extraction and the complexity of the resulting model. To characterize these competing effects, we partition the target regression model according to the retained predictors.
Accordingly, the target model can be written as

\begin{eqnarray}\label{def:model}
	& \mathbf{y} = \underbrace{\mathbf{U}\bm{\psi}+\mathbf{V}\bm{\theta}}_{\mathbf{X}\bm{\beta}}+\bm{\xi},\nonumber\\
\end{eqnarray}
where $\mathbf U$ contains the $p'$ retained predictors and $\mathbf V$
contains the remaining target predictors.
Moreover, $\bm{\Lambda}$ can be partitioned by
\[
\bm{\Lambda}=
\begin{bmatrix}
	\bm{\Lambda_u} & \bm{\Lambda_{uv}} \\
	\bm{\Lambda_{vu}} & \bm{\Lambda_v}
\end{bmatrix}
\]
with {$\bm{\Lambda_{vu}}=\bm{\Lambda_{uv}}^T$}.

Now, we define two key characteristics. 
The amount of target signal preserved after feature extraction is measured by
{
\[
\kappa
=
\frac{\|\bm{\psi}\|_2^2}
{\|\bm{\beta}\|_2^2},
\]
}
which we refer to as the target signal retention rate.
The complexity of the reduced model is summarized by
\[
\omega_n
=
\frac{p'}{n},
\]
the ratio of the reduced model dimension to the target sample size.

The quantities $\kappa$ and $\omega_n$ capture two competing objectives of feature extraction. A larger value of $\kappa$ indicates that more predictive information is preserved, whereas a smaller value of $\omega_n$ corresponds to a more parsimonious regression model. 
Our theoretical development builds on the asymptotic prediction risk theory for misspecified ridge and ridgeless regression established by \citet{hastie2022surprises}. By adapting these results to the proposed subset-based feature transfer framework, we derive explicit conditions under which feature extraction improves prediction through the joint effects of the target signal retention rate and the reduced model dimension, and thereby provide guidance for designing effective feature extraction procedures.

\subsection{When feature extraction improves ridge prediction} \label{sec:ridge}

After feature extraction, the target model is fitted using only the retained predictors. Recall that
$\mathbf U\in\mathbb R^{n\times p'}$ denote the target design matrix restricted to the retained
predictor set $\mathcal U$. For a tuning parameter $\lambda\geq0$, the ridge estimator is
\begin{equation}\label{def:ridge_FNC}
	\hat{\bm\psi}_\lambda
	=
	\arg\min_{\mathbf b\in\mathbb R^{p'}}
	\left\{
	\frac{1}{n}\sum_{i=1}^{n}
	(y_i-\mathbf u_i^T\mathbf b)^2
	+
	\lambda\|\mathbf b\|_2^2
	\right\}.
\end{equation}

We evaluate prediction using the out-of-sample risk conditional on the retained target design matrix $\mathbf U$. Let
$\mathbf x_0=(\mathbf u_0,\mathbf v_0)$ be an independent test point generated from the same
target-domain distribution as the training data. The prediction risk of
$\hat{\bm\psi}_\lambda$ is
\begin{align}
	R_{\mathbf U}(\hat{\bm\psi}_\lambda;\bm\psi,\bm\theta)
	&=
	\mathrm E\left[
	\left\{
	\mathbf u_0^T\hat{\bm\psi}_\lambda
	-
	\mathrm E(y_0\mid \mathbf u_0,\mathbf v_0)
	\right\}^2
	\,\middle|\,\mathbf U
	\right] \nonumber\\
	&=
	\mathrm E\left[
	\left(
	\mathbf u_0^T\hat{\bm\psi}_\lambda
	-
	\mathbf u_0^T\bm\psi
	-
	\mathbf v_0^T\bm\theta
	\right)^2
	\,\middle|\,\mathbf U
	\right].
	\label{def:risk_FNC}
\end{align}

Because the model
is fitted only on the retained predictors, the omitted predictors act as a source of
misspecification. The risk admits the decomposition
\begin{align}
	R_{\mathbf U}(\hat{\bm\psi}_\lambda;\bm\psi,\bm\theta)
	&=
	\underbrace{
		\mathrm E\left[
		\left\{
		\mathbf u_0^T\hat{\bm\psi}_\lambda
		-
		\mathrm E(y_0\mid \mathbf u_0)
		\right\}^2
		\,\middle|\,\mathbf U
		\right]
	}_{R_{\mathbf U}^*(\hat{\bm\psi}_\lambda;\bm\psi,\bm\theta)}
	+
	\underbrace{
		\mathrm E\left[
		\left\{
		\mathrm E(y_0\mid \mathbf u_0)
		-
		\mathrm E(y_0\mid \mathbf u_0,\mathbf v_0)
		\right\}^2
		\right]
	}_{M(\bm\psi,\bm\theta)} .
	\label{risk_FNC_comp}
\end{align}
Here $R_{\mathbf U}^*$ is the prediction risk for the induced well-specified regression on
the retained predictors, and $M(\bm\psi,\bm\theta)$ is the misspecification bias caused by
discarded predictors.

We first characterize the asymptotic out-of-sample prediction risk of ridge regression after feature extraction. Building on the asymptotic risk characterization for misspecified ridge regression developed by \citet{hastie2022surprises}, we adapt their results to the subset-based feature transfer setting and express the prediction risk in terms of the extracted predictor set under arbitrary covariance dependence among the retained target predictors. The corresponding derivations are provided in {Appendix~\ref{appendix:risk}}.

Under general predictor dependence, the limiting risk depends on the spectral distribution of the covariance matrix of the retained predictors and does not generally admit a closed-form expression (see Proposition \ref{pp:ridge}). To obtain explicit insight into how feature extraction affects prediction, we therefore focus on the important special case of independent target predictors,
\[
\bm\Lambda=\mathbf I.
\]
Further, we introduce the following notations:
\[
r^2 = \|\bm{\beta}\|_2^2,  \qquad \text{signal strength}
\]
and
\[
m(z;\omega) = \dfrac{1-\omega-z-\sqrt{(1-\omega-z)^2-4\omega z}}{2\omega z};
\]
and provide the following assumption: 

\noindent \textbf{Condition 1:} $\text{E}(|z_{i,j}|^k)\leq C_k<\infty$ for all $j=1,\ldots,p$ and $k=2,3,\ldots$ for some constant $C_k$. Alternatively, $z_{i,1},\cdots,z_{i,p}$ are i.i.d. with $\text{E}(|z_{i,j}|^{4+\psi})\leq C<\infty$ for all $j=1,\ldots,p$ for some $C,\psi>0$.

The following proposition demonstrates the closed-form asymptotic ridge risk under independent predictors.

\begin{proposition} \label{pp:ridge_ind}
	Assume model (\ref{def:model}), $\bm{\Lambda}=\mathbf{I}$, Condition 1 holds, and $\omega_n = p'/n \to \omega \in [0,+\infty)$ as $n \to \infty$.  
	
	\begin{itemize}
		\item \textbf{Case 1 ($\omega = 0$):}  
		The limiting risk of $\hat{\bm{\psi}}_\lambda$ is minimized at $\lambda^* = 0$. Consequently, the risk of the optimal ridge estimator $\hat{\bm{\psi}}_{\lambda^*=0}$, which is essentially the OLS estimator, converges almost surely as
		\begin{equation}
			R_{\mathbf{U}}(\hat{\bm{\psi}}_{\lambda^*=0};\bm{\psi},\bm{\theta})\to r^2(1-\kappa).\nonumber
		\end{equation}
		
		\item \textbf{Case 2 ($\omega > 0$):}  
		The risk of $\hat{\bm{\psi}}_\lambda$ converges almost surely as
		{ 
		\begin{equation*}
			R_{\mathbf{U}}(\hat{\bm{\psi}}_\lambda;\bm{\psi},\bm{\theta})
			\;\to\; r^2(1-\kappa)
			+ r^2\kappa \lambda^2 m'(-\lambda;\omega)
			+ \{r^2(1-\kappa)+\sigma^2\}\,\omega\big\{m(-\lambda;\omega)-\lambda m'(-\lambda;\omega)\big\}.
		\end{equation*}
	}
		
		The limiting risk is minimized at  
		\[
		\lambda^* \;=\; \frac{\{r^2(1-\kappa)+\sigma^2\}\,\omega}{r^2\kappa}.
		\]
		
		Consequently, the limiting risk of the optimal ridge estimator $\hat{\bm{\psi}}_{\lambda^*}$ is
		{
		\footnotesize
		\begin{eqnarray}
			&&R_{\mathbf{U}}(\hat{\bm{\psi}}_{\lambda^*};\bm{\psi},\bm{\theta})\nonumber\\
			&\to& r^2(1-\kappa)+\{r^2(1-\kappa)+\sigma^2\}\omega m(-\lambda^*;\omega)\nonumber\\
			&=&r^2(1-\kappa)+\dfrac{r^2\kappa}{2}\left[\sqrt{\left\{\dfrac{1}{\omega}-1+\dfrac{\sigma^2+r^2(1-\kappa)}{r^2\kappa}\right\}^2+\dfrac{4\{\sigma^2+r^2(1-\kappa)\}}{r^2\kappa}}-\left\{\dfrac{1}{\omega}-1+\dfrac{\sigma^2+r^2(1-\kappa)}{r^2\kappa}\right\}\right].\nonumber
		\end{eqnarray}
		\normalsize
	}
	\end{itemize}
\end{proposition}
Proposition \ref{pp:ridge_ind} shows that, under independent predictors, the asymptotic prediction risk depends on feature extraction through two quantities: the target signal retention rate $\kappa$ and the reduced model complexity $\omega$.  This characterization enables an explicit comparison between prediction with and without feature extraction and provides the foundation for determining when feature extraction improves prediction.

We now compare ridge regression after feature extraction with ridge regression fitted on the full target predictor set. Specifically, we compare the optimal ridge estimator based on the reduced predictor set with the optimal ridge estimator based on all target predictors. The latter is obtained as follows: let
\begin{equation}\label{def:ridge}
	\hat{\bm{\beta}}_\lambda=\arg\min\limits_{\mathbf{b}\in\mathbb{R}^p}\left\{\dfrac{1}{n}\sum_{i=1}^{n}(y_i-\mathbf{x}_i^T\mathbf{b})^2+\lambda\|\mathbf{b}\|_2^2\right\}. 
\end{equation}
Let $\lambda^{**}$ denote the value of the tuning parameter that minimizes the asymptotic out-of-sample prediction risk of the full-model ridge estimator, and denote the corresponding optimal estimator by
$\hat{\bm{\beta}}_{\lambda^{**}}$.

The following theorem provides explicit conditions under which ridge regression after feature extraction achieves lower asymptotic prediction risk than ridge regression using all target predictors.

\begin{theorem}[When feature extraction improves ridge prediction]
	\label{thm:ridge}
	
	Assume model~(\ref{def:model}), $\bm{\Lambda}=\mathbf{I}$, Condition 1, and
	{
	\[
	\frac{p}{n}\rightarrow\omega_0\in(0,+\infty),
	\qquad
	\omega_n=\frac{p'}{n}\rightarrow\omega\in[0,\omega_0),
	\]}
	as $n\rightarrow\infty$.
	
	Then the limiting out-of-sample prediction risk of the optimal ridge estimator fitted on the reduced target model,
	$\hat{\bm{\psi}}_{\lambda^*}$,
	is strictly lower than that of the optimal ridge estimator
	fitted on the full target model,
	$\hat{\bm{\beta}}_{\lambda^{**}}$,
    as one of the following two conditions is satisfied: 
	\begin{enumerate}
		
		\item[(i)] \textbf{Vanishing reduced dimension ($\omega=0$),}
		
		\[
		\kappa>
		1-\frac12
		\left\{
		\sqrt{
			\left(
			\frac1{\omega_0}
			-1
			+\frac1{\mathrm{SNR}}
			\right)^2
			+\frac4{\mathrm{SNR}}
		}
		-
		\left(
		\frac1{\omega_0}
		-1
		+\frac1{\mathrm{SNR}}
		\right)
		\right\}.
		\]
		
		\item[(ii)] \textbf{Positive reduced dimension ($\omega>0$),}
		
		\[
		\kappa>\kappa_0,
		\]
		where $\kappa_0\in(0,1)$ is the unique solution to
		
		\footnotesize
		\begin{align*}
			&
			\left(
			\frac1{\omega_0}
			+1
			+\frac1{\mathrm{SNR}}
			\right)
			-
			\sqrt{
				\left(
				\frac1{\omega_0}
				+1
				+\frac1{\mathrm{SNR}}
				\right)^2
				-\frac4{\omega_0}
			}
			\\
			&\qquad=
			\kappa_0
			\left[
			\left(
			\frac1\omega
			+\frac1{\kappa_0}
			+\frac1{\kappa_0\mathrm{SNR}}
			\right)
			-
			\sqrt{
				\left(
				\frac1\omega
				+\frac1{\kappa_0}
				+\frac1{\kappa_0\mathrm{SNR}}
				\right)^2
				-\frac4\omega
			}
			\right].
		\end{align*}	
	\end{enumerate}
	
\end{theorem}

Theorem \ref{thm:ridge} provides an explicit characterization of the trade-off between target signal retention and dimension reduction in feature-based transfer learning. It identifies a critical threshold for the target signal retention rate $\kappa$, above which feature extraction improves prediction by reducing model complexity more than it sacrifices predictive information. The threshold depends jointly on the reduced dimension ratio $\omega$, the signal-to-noise ratio, and the complexity of the original prediction model. 

\begin{figure}[!h]
	\centering
	\includegraphics[width=1\textwidth]{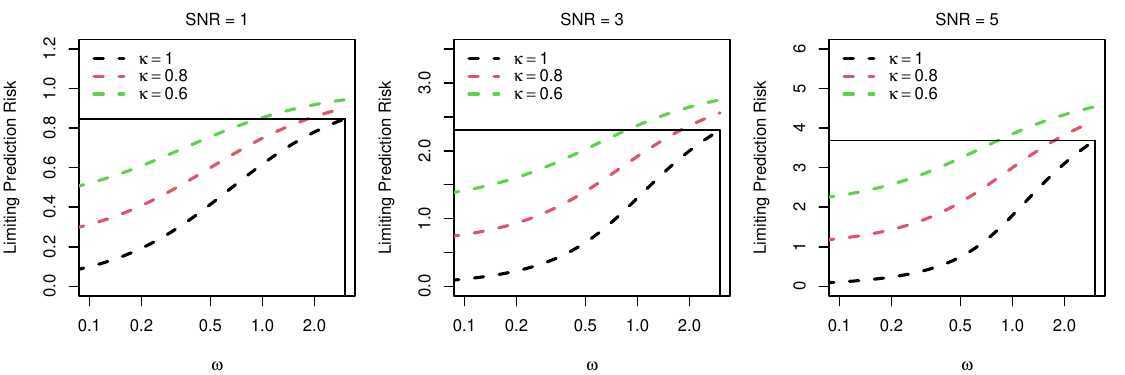}
	\caption{Asymptotic limits of the out-of-sample prediction risk as the {reduced} model size $p'/n\to\omega$ for the optimal-ridge regression under different signal {retention rate $\kappa$ and signal-to-noise ratio}. The vertical and horizontal lines illustrate the asymptotic prediction risk of the full {target} model as $p/n\to3$.} \label{fig:theory_optimal_ridge}
\end{figure}

Figure \ref{fig:theory_optimal_ridge} illustrates the limiting prediction risks in Proposition \ref{pp:ridge_ind} under the independent predictor setting with $\sigma^2=1$ and $\omega_0=3$. Each panel corresponds to a different signal-to-noise ratio (SNR). The horizontal axis represents the reduced dimension ratio $\omega$, while the three curves correspond to different values of the target signal retention rate $\kappa$. For each value of $\omega$, the curves give the limiting prediction risk of the optimal ridge estimator after feature extraction.

In Figure \ref{fig:theory_optimal_ridge}, the horizontal line in each panel represents the limiting prediction risk of the optimal ridge estimator fitted on the full target model. Curve segments lying below this line correspond to settings in which ridge regression after feature extraction achieves lower asymptotic prediction risk. These regions coincide with the condition $\kappa>\kappa_0$ established in Theorem~\ref{thm:ridge}.

The figure demonstrates that feature extraction can substantially improve prediction even when some target signal is lost during screening ($\kappa<1$). As long as the reduction in model complexity outweighs the loss of predictive information, the reduced model achieves lower prediction risk than fitting ridge regression to all target predictors.

\noindent {\bf Remark 2.1}: When $\kappa=1$, all target signal strength is preserved after feature extraction. In this case, the conditions of Theorem~\ref{thm:ridge} are automatically satisfied, implying that ridge regression on the reduced predictor set always achieves lower asymptotic prediction risk than ridge regression on the full target model. 

\noindent {\bf Remark 2.2}: Theorem \ref{thm:ridge} identifies two competing objectives of feature extraction: maximizing the target signal retention rate $\kappa$ while minimizing the reduced dimension ratio $\omega$. In practice, these objectives are often conflicting, since more aggressive feature reduction typically discards additional predictive signals. The theorem therefore provides explicit theoretical insight for designing feature extraction procedures that balance signal retention against dimension reduction.

\subsection{When feature extraction improves ridgeless prediction} \label{sec:ridgeless}

We next study ridgeless regression (minimum-norm least squares) after feature extraction. Similar to the ridge case, we first derive the asymptotic out-of-sample prediction risk under a general covariance structure and then specialize to independent target predictors to obtain explicit expressions that reveal the roles of the target signal retention rate and the reduced dimension ratio.

After feature extraction, the ridgeless estimator is defined as
\begin{equation}\label{def:ridgeless_FNC}
	\hat{\bm{\psi}}=\lim\limits_{\lambda\to0+}\arg\min\limits_{\mathbf{b}\in\mathbb{R}^{p'}}\left\{\dfrac{1}{n}\sum_{i=1}^{n}(y_i-\mathbf{u}_i^T\mathbf{b})^2+\lambda\|\mathbf{b}\|_2^2\right\}.
\end{equation}
When $p'<n$, the ridgeless estimator coincides with the ordinary least squares estimator. When $p'>n$, it is the minimum-norm interpolating solution.

As in the ridge setting, the general covariance results do not admit closed-form expressions (see Propositions \ref{pp:ridgeless_1} and \ref{pp:ridgeless_2} for details). To obtain explicit insight into the effect of feature extraction, we again consider independent target predictors, $\bm{\Lambda}=\mathbf I$.

\begin{proposition} \label{pp:ridgeless_ind}
	Assume model~(\ref{def:model}), $\bm{\Lambda}=\mathbf{I}$,
	Condition 1, and
	{
	\[
	\omega_n=\frac{p'}{n}\rightarrow
	\omega\in[0,1)\cup(1,+\infty)
	\]
    }
	as $n\rightarrow\infty$.
	
	\begin{enumerate}
		
		\item[(i)] In the underparameterized regime ($\omega<1$), almost surely, 
		\[
		R_{\mathbf U}(\hat{\bm{\psi}};\bm{\psi},\bm{\theta})
		\longrightarrow
		r^2(1-\kappa)
		+
		\{r^2(1-\kappa)+\sigma^2\}
		\frac{\omega}{1-\omega}.
		\]
		
		\item[(ii)] In the overparameterized regime ($\omega>1$), almost surely,
		\[
		R_{\mathbf U}(\hat{\bm{\psi}};\bm{\psi},\bm{\theta})
		\longrightarrow
		r^2(1-\kappa)
		+
		r^2\kappa\frac{\omega-1}{\omega}
		+
		\{r^2(1-\kappa)+\sigma^2\}
		\frac{1}{\omega-1}.
		\]
	\end{enumerate}	
\end{proposition}

We now compare the prediction performance of ridgeless regression after feature extraction with that of ridgeless regression fitted on the full target predictor set. Specifically, we compare the ridgeless estimator based on the reduced predictor set with the corresponding ridgeless estimator based on all target predictors. The latter is defined by

\begin{equation}\label{def:ridgeless}
	\hat{\bm{\beta}}=\lim\limits_{\lambda\to0+}\arg\min\limits_{\mathbf{b}\in\mathbb{R}^p}\left\{\dfrac{1}{n}\sum_{i=1}^{n}(y_i-\mathbf{x}_i^T\mathbf{b})^2+\lambda\|\mathbf{b}\|_2^2\right\}.
\end{equation}

Under independent target predictors, this comparison admits explicit conditions under which feature extraction improves asymptotic prediction performance.

\begin{theorem}[When feature extraction improves ridgeless prediction] \label{thm:ridgeless}
	Assume model (\ref{def:model}), $\bm{\Lambda}=\mathbf{I}$, Condition 1 holds, and as $n \to \infty$, 
	\[
	\frac{p}{n} \;\to\; \omega_0 \in (0,1)\cup(1,+\infty), 
	\qquad 
	\frac{p'}{n} \;\to\; \omega \in [0,\omega_0)\setminus\{1\}.
	\]
	Then the limiting out-of-sample prediction risk of the ridgeless estimator fitted on the reduced target model,
	$\hat{\bm\psi}$,
	is strictly lower than that of the ridgeless estimator
	fitted on the full target model, $\hat{\bm\beta}$,
	provided one of the following conditions holds:
	
	\medskip
	\noindent
	\textbf{Case 1 ($\omega < \omega_0 < 1$).}  
	\begin{equation*}
		\kappa>1-\dfrac{1}{\text{SNR}}\dfrac{\omega_0-\omega}{1-\omega_0}.
	\end{equation*}			
	
	\medskip
	\noindent
	\textbf{Case 2 ($\omega<1<\omega_0$).}  
	\begin{equation*}
		\kappa>1-\dfrac{1}{\text{SNR}}\dfrac{1-\omega_0\omega}{\omega_0-1}-\dfrac{(\omega_0-1)(1-\omega)}{\omega_0} 
	\end{equation*}	
	and
	\begin{equation*}
		\text{SNR}>\dfrac{\omega_0(\omega_0\omega-1)}{(\omega_0-1)^2(1-\omega)}.
	\end{equation*}	 
	
	\medskip
	\noindent
	\textbf{Case 3 ($1 < \omega <\omega_0$).}  
	\begin{equation*}
		\kappa>1-\dfrac{(\omega_0-\omega)(\omega-1)}{\omega_0(2\omega-1)}+\dfrac{1}{\text{SNR}}\dfrac{\omega(\omega_0-\omega)}{(\omega_0-1)(2\omega-1)}
	\end{equation*}
	and
	\begin{equation*}
		\text{SNR}>\dfrac{\omega_0\omega}{(\omega_0-1)(\omega-1)}.
	\end{equation*}	
\end{theorem}

Theorem \ref{thm:ridgeless} characterizes when feature extraction improves the prediction performance of ridgeless regression. Unlike ridge regression, the improvement conditions depend critically on whether the full target model is underparameterized or overparameterized. This distinction arises from the double-descent behavior of ridgeless regression and leads to three qualitatively different regimes determined by the relative locations of $\omega$ and $\omega_0$.

\begin{figure} [!h]
	\centering
	\includegraphics[width=1\textwidth]{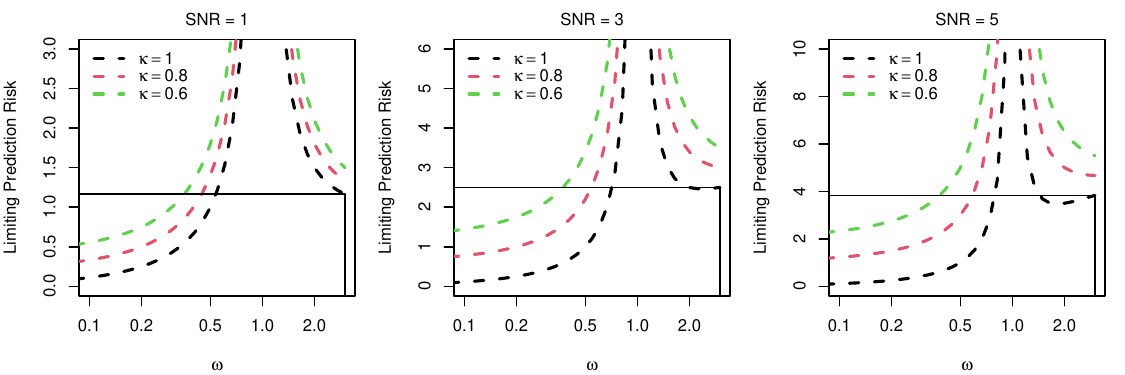}
	\caption{Asymptotic limits of the out-of-sample prediction risk as the {reduced} model size $p'/n\to\omega$ for the ridgeless regression under different signal {retention rate $\kappa$ and signal-to-noise ratio}. The vertical and horizontal lines illustrate the asymptotic prediction risk of the full {target} model as $p/n\to3$.} \label{fig:theory_ridgeless}
\end{figure}

Figure \ref{fig:theory_ridgeless} illustrates the limiting prediction risks in Proposition \ref{pp:ridgeless_ind} with $\sigma^2=1$ and $\omega_0=3$ for different values of $\kappa$ and $\omega$. Each panel corresponds to a different signal-to-noise ratio (SNR). 
Unlike ridge regression, ridgeless regression exhibits the double-descent phenomenon. Consequently, reducing the model dimension is not uniformly beneficial when the original model is overparameterized. Instead, the benefit of feature extraction depends critically on both the target signal retention rate and the location of the reduced model relative to the interpolation threshold $\omega=1$. 

In Figure \ref{fig:theory_ridgeless},
the horizontal line represents the limiting prediction risk of the ridgeless estimator fitted on the full target model. Curve segments below this line correspond to parameter settings under which feature extraction improves prediction, as characterized by Theorem \ref{thm:ridgeless}.
Unlike ridge regression, the benefit of feature extraction is governed not only by the target signal retention rate and the reduced model dimension, but also by the position of both the full and reduced models relative to the interpolation threshold $\omega=1$. Consequently, selecting an appropriate screening level is substantially more important in ridgeless regression.

\noindent\textbf{Remark 3.1.}
When all target signal is retained after feature extraction ($\kappa=1$), the prediction improvement conditions simplify considerably. If the full target model is underparameterized ($\omega_0<1$), feature extraction is always beneficial, as dimension reduction decreases estimation variance without sacrificing predictive information. In contrast, when the full target model is overparameterized ($\omega_0>1$), the effect of dimension reduction is more nuanced because of the double-descent phenomenon. As illustrated in Figure~\ref{fig:theory_ridgeless}, whether feature extraction improves prediction then depends on both the reduced model dimension and the signal-to-noise ratio.

\noindent\textbf{Remark 3.2.}
Compared with ridge regression, the effect of feature extraction on ridgeless regression is substantially more nuanced. Although retaining more target signal generally improves prediction, reducing the model dimension is not uniformly beneficial once the full target model is overparameterized. The optimal level of feature reduction therefore depends jointly on the interpolation regime, the signal-to-noise ratio, and the amount of target signal retained.

\subsection{Implications for Feature Extraction} \label{sec:implication}

Theorems~\ref{thm:ridge} and~\ref{thm:ridgeless} provide a unified perspective on subset-based feature transfer. Although the prediction improvement conditions differ between ridge and ridgeless regression, both show that transfer performance is fundamentally governed by two quantities: the target signal retention rate $\kappa$ and the reduced model dimension ratio $\omega_n$. Effective feature extraction should therefore balance these two objectives, retaining sufficient target predictive information while removing irrelevant predictors to achieve substantial dimension reduction. For ridgeless regression, the reduced model dimension requires additional consideration because of the double-descent phenomenon: feature extraction should, when possible, reduce the number of retained predictors below the sample size ($p'<n$) and away from the interpolation threshold $p'=n$, where prediction risk can become particularly large.

Importantly, the theory developed in this section is independent of the specific feature extraction algorithm. Instead, it provides a general principle for evaluating and designing subset-based feature extraction procedures according to their ability to balance signal retention against model complexity. This principle forms the foundation for the dependence-adjusted feature extraction method developed in the next section.

\section{Dependence-Adjusted Feature Extraction}
\label{sec:source}

Motivated by the theoretical principles established in Section~\ref{sec:general_theory}, we now develop a dependence-adjusted feature extraction procedure using only source-domain summary statistics. The proposed method builds upon the false negative control (FNC) framework, which constructs a reduced feature set by retaining signal features while removing as many irrelevant features as possible. We further incorporate covariance dependence among the source-domain summary statistics to improve the detection of weak signals, thereby producing feature subsets that better balance target signal retention and reduced model complexity.

Recall the source-domain model (\ref{def:model_fnc}). Define
\[
I_0^+=\{j:\mu_j=0\},\qquad
I_1^+=\{j:\mu_j\neq0\},
\]
as the sets of noise and signal features, respectively, and let
$s^+=|I_1^+|$.

\subsection{Feature Extraction via False Negative Control} \label{sec:fnc}

We begin by reviewing the false negative control (FNC) framework developed by \citet{jeng2024weak}, which serves as the foundation of the proposed feature extraction procedure. Within the subset-based transfer framework developed in Section~\ref{sec:general_theory}, the objective is to construct a reduced feature set that preserves as much target predictive information as possible while eliminating irrelevant features. FNC is particularly well suited for this task because it directly targets these two objectives.

Specifically, FNC controls the proportion of discarded signal features while, among all feature subsets satisfying the prescribed false negative constraint, selecting the smallest subset possible. Consequently, it provides a principled approach to feature extraction that is naturally aligned with the prediction theory established in Section \ref{sec:general_theory}.
We briefly review the original FNC procedure before introducing a dependence-adjusted extension in the next subsection.

Consider a feature extraction rule
\[
\mathcal{G}=\{g_1,\ldots,g_m\},
\]
where $g_j=1$ indicates that the $j$th feature is retained and $g_j=0$ indicates that it is discarded. Among the discarded features, the number of false negatives is
\[
\text{FN}_{\mathcal{G}}=\sum_{j\in I_1^+}\mathbb{I}\{g_j=0\},
\]
We can further define the False Negative Proportion as
\[
\text{FNP}_{\mathcal{G}}=\frac{\text{FN}_{\mathcal{G}}}{s^+},
\]
 For a given control level $\epsilon>0$, the False Negative Control (FNC) procedure constructs a selection rule $\mathcal{G}^*(\epsilon)=\{g_1^*(\epsilon),\ldots,g_m^*(\epsilon)\}$ that ensures 
\begin{equation}\label{def:fnc}
	\text{FNP}_{\mathcal{G}^*(\epsilon)}\leq\epsilon
\end{equation}
with high probability, and the set of selected variables $\{j\in\{1,\ldots,m\}:g_j^*(\epsilon)=1\}$ is as small as possible. Note that the first objective aims to preserve signal variables, while the second seeks to exclude noise variables.

\cite{jeng2024weak} considers a binary selection rule that thresholds the observed values $z_1,\cdots,z_m$ of the statistics $Z_1,\cdots,Z_m$ using a common cutoff as follows:
\[
\mathcal{G}(\mathbf{z},t)=\left\{\mathbb{I}{\{z_j>t\}}\Big|j=1,\ldots,m\right\}.
\] 
Then, the number of false negatives and the corresponding False Negative Proportion are 
\[
\text{FN}_{\mathcal{G}(\mathbf{z},t)}=\sum_{j\in I_1^+}\mathbb{I}{\{z_j\leq t\}} \quad\text{and}\quad\text{FNP}_{\mathcal{G}(\mathbf{z},t)}=\sum_{j\in I_1^+}\mathbb{I}{\{z_j\leq t\}}\Big/s^+.
\]
We assume one-sided signal effects in this section for simplicity of theoretical presentation.

In \cite{jeng2024weak}, a threshold is derived to ensure that the corresponding FNP is bounded by a user-specified control level with high probability. The feature extraction procedure proceeds as follows. 
\begin{enumerate}
	\item Estimate the FNP for a threshold $t$
	\begin{equation}\label{def:FNP.hat}
		\widehat{\text{FNP}}_{\mathcal{G}(\mathbf{z},t)}=\left\{1-\left(\sum_{j=1}^{m}\mathbb{I}{\{z_j>t\}}\right)\Big/\hat s^+(\mathbf{z})+(m-\hat s^+(\mathbf{z}))\bar{\Phi}(t)/\hat s^+(\mathbf{z})\right\}_+,
	\end{equation}
	where $\bar{\Phi}(t) = 1 - \Phi(t)$ and $\Phi$ is the c.d.f. of $N(0,1)$. Here the number of signals is estimated by $\hat{s}^+(\mathbf{z})=\hat{\pi}^+(\mathbf{z})\cdot m$, where $\hat{\pi}^+(\mathbf{z})$ is obtained using the signal proportion estimation method developed in \cite{jeng2023estimating}. 
	\item For a user-specified FNP control level $\epsilon>0$, determine the FNP threshold as
	\begin{equation}\label{def:t.hat}
		\hat{t}(\mathbf{z},\epsilon)=\sup\left\{t:\widehat{\text{FNP}}_{\mathcal{G}(\mathbf{z},t)}<\epsilon\right\}.
	\end{equation}  
	\item Select all the features satisfying $z_j > \hat t(\mathbf{z},\epsilon),   ~j=1,\ldots,m$.
\end{enumerate}

Heuristically, for a threshold $t$, the number of positives out of the $m$ features is $\sum_{j=1}^{m}\mathbb{I}{\{z_j>t\}}$, and the number of false positives out of the $(m-s^+)$ noise variables can be approximated by $(m-s^+)\bar{\Phi}(t)$ based on the noise distribution in (\ref{def:model_fnc}), so the number of true positives can be approximated by their difference, and FNP can be approximated by (\ref{def:FNP.hat}) due to the fact that the sum over the number of true positives and false negatives is $s^+$. Because the number of features selected is non-increasing in $t$ and FNP$(t)$ is non-decreasing in $t$, the selection rule given by (\ref{def:t.hat}) ensures the corresponding true FNP is no more than $\epsilon$ with high probability, and the set of features selected is as small as possible. In other words, we can achieve the efficiency in selecting the smallest subset of features in order to control FNP at a given level.

\subsection{Dependence-Adjusted Feature Extraction}

The original FNC feature extraction procedure treats the marginal summary statistics directly and does not explicitly exploit their covariance structure. When substantial dependence is present, however, accounting for the dependence structure can substantially improve the detection of weak signals. According to the theory developed in Section~\ref{sec:general_theory}, retaining more predictive signals while excluding irrelevant features leads to a more favorable balance between the target signal retention rate $\kappa$ and the reduced model dimension $\omega$. Motivated by this observation, we develop a dependence-adjusted feature extraction procedure by incorporating the Principal Factor Approximation (PFA) framework of \citet{fan2012estimating}.

We first obtain dependence-adjusted statistics using the Principal Factor Approximation (PFA) approach developed in \cite{fan2012estimating}. The procedure is outlined as follows.
\begin{enumerate}
	\item Perform a spectral decomposition of the observed correlation matrix $\bm{\Sigma}$. For an integer $k(=k_m)$ that may increase with $m$, separate the leading $k$ components from the remainder. Specifically,
	\[\bm{\Sigma}=\mathbf{LL}^T+\mathbf{A}=\underbrace{\sum_{j=1}^{k}\lambda_j\bm{\gamma}_j\bm{\gamma}_j^T}_{\mathbf{LL}^T}+\underbrace{\sum_{j=k+1}^{m}\lambda_j\bm{\gamma}_j\bm{\gamma}_j^T}_{\mathbf{A}},
	\]
	where $\lambda_1\geq\cdots\geq\lambda_m$ are the eigenvalues, $\bm{\gamma}_1,\cdots,\bm{\gamma}_m$ are corresponding orthogonal eigenvectors, and $\mathbf{L}=(\sqrt{\lambda_1}\bm{\gamma}_1,\cdots,\sqrt{\lambda_k}\bm{\gamma}_k)$ is an $m\times k$ matrix. Then the summary statistics $\mathbf{Z}=(Z_1,\cdots,Z_m)^T$ can be rewritten as
	\[
	\mathbf{Z}=\bm{\mu}+\mathbf{LW}+\mathbf{K}
	\]
	or
	\begin{equation}\label{def:Z}
		Z_j=\mu_j+\mathbf{b}_j^T\mathbf{W}+K_j,\quad j=1,\cdots,m,
	\end{equation}
	where $\mathbf{b}_j=(b_{j1},\cdots,b_{jk})^T$ is the $j$th row of $\mathbf{L}$. Here $\mathbf{W}=(W_1,\cdots,W_k)^T\sim N(\mathbf{0}_k,\mathbf{I}_k)$ are the principal factors, and $\mathbf{K}=(K_1,\cdots,K_m)^T\sim N(\mathbf{0}_m,\mathbf{A})$ are the random errors independent of $\mathbf{W}$. Note that the principal factors $\mathbf{W}=(W_1,\cdots,W_k)^T$ are realized but not directly observable.
	\item Estimate $\mathbf{w}=(w_1,\cdots,w_k)^T$, the realized values of the principal factors in (\ref{def:Z}), by $\widehat{\mathbf{w}}=(\hat{w}_1,\cdots,\hat{w}_k)^T$. Given $z_1,\cdots,z_m$, the observed values of the summary statistics, we can use the robust $L_1$-regression in \cite{fan2012estimating} to obtain the least-absolute deviation estimates
	\begin{equation}\label{L1:est.W}
		\widehat{\mathbf{w}}=\arg\min\limits_{\bm{\beta}\in\mathbb{R}^k}\sum_{j=1}^{m}|z_j-\mathbf{b}_j^T\bm{\beta}|,
	\end{equation}
	where $\mathbf{b}_j$ is defined as in (\ref{def:Z}).
	
	\item Obtain the dependence-adjusted statistics
	\begin{equation}\label{def:Z*}
		\hat{z}_j^*=a_j(z_j-\mathbf{b}_j^T\widehat{\mathbf{w}}),\quad j=1,\cdots,m,
	\end{equation}
	where $a_j=(1-\|\mathbf{b}_j\|_2^2)^{-1/2}$.
\end{enumerate}

The dependence-adjusted statistics $\hat z_1^*,\ldots,\hat z_m^*$ are then used in place of the original summary statistics for feature extraction. Specifically, for a prescribed FNP control level $\epsilon$, the proposed feature extraction procedure applies the FNC framework described in Section \ref{sec:fnc} to the dependence-adjusted statistics, yielding a threshold
\[
\hat t(\hat{\mathbf z}^*,\epsilon)
\]
and the corresponding decision rule 
\[
\mathcal{G}(\hat{\mathbf{z}}^*,\hat{t}(\hat{\mathbf{z}}^*,\epsilon)).
\]
In addition, we replace the original signal proportion estimator with the dependence-adjusted estimator developed by \citet{bai2025enhancing}. 

To establish theoretical guarantees for the proposed feature extraction procedure, we adopt the asymptotic calibrations used in \cite{jeng2024weak} and \cite{bai2025enhancing}. The calibration characterizes signal sparsity, signal strength, and covariance dependence on comparable asymptotic scales.
Let the signal proportion be $\pi^+=s^+/m$, and characterize signal sparsity through the parameter $\gamma$ via
\begin{equation}\label{def:gamma}
	\pi^+ = m^{-\gamma}, \quad \gamma \in (0, 1).
\end{equation}
Assuming $\mu_j = \mu \cdot \mathbb{I}{\{j\in I_1^+\}}$, the signal strength is parameterized by $h$ as
\begin{equation}\label{def:h}
	\mu = \sqrt{2 h \log m}, \quad h>0.
\end{equation}
We further quantify the overall covariance dependence in $\bm{\Sigma}$ using $\eta$, defined by
\begin{equation}\label{def:eta}
	{1\over m^2}\sum_{i=1}^{m}\sum_{j=1}^{m}|\Sigma_{ij}| = m^{-\eta}, \quad \eta \in [0, 1].
\end{equation}
Let $\tilde{\bm{\Sigma}}$ denote the residue correlation matrix corresponding to $\mathbf{A}$ after the dependence adjustment. The remaining dependence strength is similarly characterized by $\tilde{\eta}$, defined by
\begin{equation}\label{def:eta_tilde}
	{1\over m^2}\sum_{i=1}^{m}\sum_{j=1}^{m}|\tilde{\Sigma}_{ij}| = m^{-\tilde{\eta}}, \quad \tilde \eta \in [0, 1].
\end{equation}
Through the above asymptotic calibrations, the parameters
$\gamma$, $h$, $\eta$, and $\tilde{\eta}$ characterize signal sparsity,
signal strength, and covariance dependence on comparable asymptotic scales.
Specifically, $\gamma$ and $h$ quantify the sparsity and intensity of the
signals, respectively, while $\eta$ and $\tilde{\eta}$ measure the overall
strength of covariance dependence before and after dependence adjustment.
These calibrations facilitate theoretical characterization of how signal
properties and dependence jointly affect feature extraction. 

Furthermore, define 
\[
a_{\min}=\min\limits_{1\leq j\leq m}\{a_j\}\quad\text{and}\quad a_{\max}=\max\limits_{1\leq j\leq m}\{a_j\},
\]
where $a_j(>1), j=1,\cdots,m$ are defined in (\ref{def:Z*}).

The following theorem establishes that the proposed dependence-adjusted feature extraction procedure simultaneously achieves asymptotic false negative control and maximal feature reduction under the prescribed signal-retention constraint.

For theoretical analysis, we adopt a discretized version of the dependence-adjusted FNC threshold, which is defined as
\begin{equation}\label{def:t.hat.discrete}
	\hat t^*(\hat{\mathbf z}^*,\epsilon)=\max\left\{t\in\mathbb{T}:
		\widehat{\mathrm{FNP}}_{\mathcal{G}(\hat{\mathbf z}^*,t)}<\epsilon\right\},
\end{equation}
where the discretized set is defined as $\mathbb{T}=[\sqrt{\log\log m},\sqrt{5\log m}]\cap\mathbb{N}$.

\begin{theorem}\label{thm:adj_fnp_hat}
	Consider model (\ref{def:model_fnc}) for the source data, with principal factors estimated as in (\ref{L1:est.W}), along with the calibrations in (\ref{def:gamma})-(\ref{def:h}) and (\ref{def:eta_tilde}). Further assume that the following conditions hold:\\
	(C1)~ $C_1\sqrt{m^{1-\tilde \eta}}\leq a_{\min}\sqrt{k}\leq a_{\max}\sqrt{k} \leq C_2\sqrt{m^{1-2(\tilde \eta - \gamma)_+}/\log m}$ for some constant $C_1$ and $C_2$,\\
	(C2)~ For a constant $d>0$,
	\begin{equation*}
		\lim\limits_{m\rightarrow\infty}\sup\limits_{\|\mathbf{u}\|_2=1}m^{-1}\sum_{i=1}^{m}\mathbb{I}{\{|\mathbf{b}_i^T\mathbf{u}|\leq d\}}=0.
	\end{equation*}
	Set $\hat t\equiv\hat t^*(\hat{\mathbf{z}}^*,\epsilon)$, which is the discretized version of the FNC threshold defined in (\ref{def:t.hat.discrete}). Given an FNP control level $\epsilon>0$, and the condition
	\begin{equation}\label{condition:adj_fnp_hat}
		h>\dfrac{[\gamma-(\tilde \eta-\gamma)_+]_+}{a_{\min}^2},
	\end{equation}
	the dependence-adjusted decision rule {$\mathcal{G}(\hat{\mathbf{z}}^*,\hat{t})$} satisfies
	\begin{equation}\label{thm:adj_FNP_hat_1}
		\text{FNP}_{\mathcal{G}(\hat{\mathbf{z}}^*,\hat{t})}\leq\epsilon + o_p(1).
	\end{equation}
	Moreover, for any smaller set of variables associated with
	a threshold $\tilde{t}\in\mathbb{T}$ such that $\tilde{t}>\hat{t}$,
	\begin{equation}\label{thm:adj_FNP_hat_2}
		\text{FNP}_{\mathcal{G}(\hat{\mathbf{z}}^*,\tilde{t})}\ge \epsilon- o_p(1). 
	\end{equation}
\end{theorem}

Theorem~\ref{thm:adj_fnp_hat} establishes two fundamental properties of the proposed feature extraction procedure. First, (\ref{thm:adj_FNP_hat_1}) guarantees that the proportion of discarded signal features is asymptotically controlled at the prescribed level $\epsilon$, ensuring that the resulting feature subset retains the vast majority of source signals. Second, (\ref{thm:adj_FNP_hat_2}) shows that this guarantee is essentially optimal: any smaller feature subset obtained by using a more stringent threshold would asymptotically violate the prescribed FNP level. Consequently, among all feature subsets satisfying the desired signal-retention constraint, the proposed procedure asymptotically selects the smallest subset. 

Combined with the prediction theory in Section~\ref{sec:general_theory}, these results imply that the proposed feature extraction procedure explicitly seeks to maximize the target signal retention rate while minimizing the reduced model dimension, the two quantities governing transfer prediction performance.

Conditions (C1) and (C2) are technical assumptions required for consistent estimation of the latent principal factors via robust $L_1$ regression. Condition~(\ref{condition:adj_fnp_hat}) characterizes the joint roles of signal sparsity, signal strength, and residual covariance dependence after factor adjustment. In particular, for a given level of residual dependence $\tilde{\eta}$, the required signal strength becomes
\[
h>\frac{(2\gamma-\tilde{\eta})_+}{a_{\min}^2},
\qquad \text{when } \gamma<\tilde{\eta},
\]
and
\[
h>\frac{\gamma}{a_{\min}^2},
\qquad \text{when } \gamma\ge \tilde{\eta}.
\]

\subsection{Advantages of Dependence Adjustment}

We now compare the proposed dependence-adjusted feature extraction procedure with the original FNC procedure of \citet{jeng2024weak}, which operates directly on the marginal summary statistics without accounting for covariance dependence.
The following proposition restates the asymptotic FNP control and optimality results established by \cite{jeng2024weak} under the current setting and calibrations. Since the result follows directly from \cite{jeng2024weak}, its proof is omitted. Comparison with Theorem~\ref{thm:adj_fnp_hat} shows that dependence adjustment relaxes the sufficient conditions for asymptotic FNP control, thereby extending the theoretical guarantees to weaker signals and broader dependence structures.

\begin{proposition}\label{pp:fnp}
    Consider model (\ref{def:model_fnc}) for the source data, along with the calibrations in (\ref{def:gamma})-(\ref{def:eta}). Given an FNP control level $\epsilon>0$, let $\hat{t}_0=\hat{t}^*(\mathbf{z},\epsilon)$ denote the	discretized FNC threshold defined in
	(\ref{def:t.hat.discrete}) and evaluated at the
	unadjusted statistics $\mathbf{z}$. Given the condition
	\begin{equation}\label{condition:fnp}
		h>[\gamma-(\eta-\gamma)_+]_+,
	\end{equation}
	the decision rule $\mathcal{G}(\mathbf{z},\hat{t}_0)$ satisfies
	\begin{equation}\label{thm:FNP_1}
		\text{FNP}_{\mathcal{G}(\mathbf{z}, \hat{t}_0)}\leq\epsilon +o_p(1) \nonumber
	\end{equation}
	Moreover, for any smaller set of variables associated with
	a threshold $\tilde{t}\in\mathbb{T}$ such that $\tilde{t}>\hat{t}_0$,
	\begin{equation}\label{thm:FNP_2}
		\text{FNP}_{\mathcal{G}(\mathbf{z},\tilde{t})} \ge \epsilon-o_p(1) \nonumber. 
	\end{equation}
\end{proposition}

Comparing Proposition~\ref{pp:fnp} with Theorem~\ref{thm:adj_fnp_hat} shows that dependence adjustment relaxes the sufficient conditions under which asymptotic FNP control is guaranteed. First, because $a_{\min}>1$, the required signal strength in (\ref{condition:adj_fnp_hat}) is uniformly smaller than that in (\ref{condition:fnp}) when the dependence structure is otherwise unchanged. Second, replacing ${\eta}$ by the residual dependence level $\tilde{\eta}$ can further relax the condition when the principal factor approximation removes a portion of the dependence structure. Consequently, the proposed dependence-adjusted feature extraction procedure enjoys theoretical guarantees over a broader range of signal strengths and dependence structures.

%Whether dependence adjustment is beneficial can be assessed using the known covariance matrix $\bm{\Sigma}$. Specifically, $\eta$, $\tilde{\eta}$, and $a_{\min}$ can be determined from $\bm{\Sigma}$, allowing a direct comparison of the signal strength conditions in (\ref{condition:fnp}) and (\ref{condition:adj_fnp_hat}) for certain cases, regardless of the value of $\gamma$. Additional discussion and illustrative examples are provided in Section 3.3 of \citet{bai2025enhancing}.

Taken together, the theoretical results in this section show that dependence adjustment improves feature extraction by enabling the recovery of weaker predictive signals while maintaining parsimonious feature subsets. 
Combined with the prediction theory developed in Section \ref{sec:general_theory}, these improvements 
translates directly into a more favorable balance between the target signal retention rate and the reduced model dimension. Consequently, it is expected to provide superior transfer prediction performance for both ridge and ridgeless regression.

\section{Performance of the Proposed Transfer Learning Framework}
\label{sec:FNC_TL}

This section integrates the prediction theory developed in
Section~\ref{sec:general_theory} with the dependence-adjusted feature
extraction procedure proposed in Section~\ref{sec:source}. We establish
conditions under which the resulting transfer learning procedure achieves
lower prediction risk than ridge or ridgeless regression fitted directly
to the full target model.

The proposed transfer learning framework consists of two stages:
\begin{itemize}
	\item \textit{Stage 1}: Apply the dependence-adjusted False Negative
	Control (FNC) procedure to the source domain to extract relevant
	features. The FNP control level $\epsilon$ serves as a tuning parameter
	that governs the trade-off between signal retention $\kappa(\epsilon)$
	and dimension reduction $\omega_n(\epsilon)$.
	
	\item \textit{Stage 2}: Fit ridge or ridgeless regression using the
	corresponding retained predictors in the target domain. The FNP control
	level $\epsilon$ is selected using target-domain validation data to
	optimize prediction performance.
\end{itemize}

Thus, the proposed framework uses source-domain information to determine
which features are transferred, while target-domain data determine their
predictive contribution through model refitting and the selection of
$\epsilon$. This connects the signal-retention and dimension-reduction
trade-off characterized in Section~\ref{sec:general_theory} with a
data-driven feature extraction procedure.

The framework allows the source and target domains to have
different signal sets. Recall that $I_1^+$ denotes the set of signal
features in the source domain, and let $I_1$ denote the set of signal
predictors in the target domain. To accommodate domain heterogeneity, we
do not require $I_1^+=I_1$. We quantify the
similarity between two sets by
\begin{equation}\label{def:D}
	D(I_1^+,I_1)
	=
	\frac{|I_1^+\cap I_1|}
	{\sqrt{|I_1^+||I_1|}}.
\end{equation}
The measure takes values in $[0,1]$, with larger values indicating
greater similarity between the source and target signal sets, as
reflected by their overlap. Similar normalized overlap measures have
been used by \cite{arias2005near} and \cite{jeng2010optimal} to quantify the
similarity between two intervals.  

Now we have the following end-to-end prediction guarantee for the proposed transfer learning framework. The theorem provides sufficient conditions under which dependence-adjusted FNC followed by ridge or ridgeless regression asymptotically outperforms fitting the corresponding regression method directly to the full target predictor set.  

\begin{theorem}[End-to-end prediction guarantee]
	\label{thm:fnc_int}
	For the source domain, assume the setting and conditions of Theorem \ref{thm:adj_fnp_hat}. Further assume that $m/p=O(1)$.
	
	For the target domain, assume model (\ref{def:model}), $\bm{\Lambda}=\mathbf{I}$, Condition~1, {$p/n\rightarrow\omega_0\in(0,+\infty)$}, and equal signal strengths among the target predictors. 
	
	Then, with probability tending to one, the following hold.
	\begin{enumerate}
	\item[(i)] The dependence-adjusted FNC+Ridge estimator
	$\hat{\bm{\psi}}_{\lambda^*}(\epsilon)$
	achieves lower asymptotic out-of-sample prediction risk than the target-only optimal ridge estimator
	$\hat{\bm{\beta}}_{\lambda^{**}}$
	whenever
	\begin{equation}
		\epsilon<\sqrt{\dfrac{|I_1|}{|I_1^+|}}D(I_1^+,I_1)-\dfrac{|I_1|}{2|I_1^+|}\left\{\left(\dfrac{1}{\omega_0}+1+\dfrac{1}{\text{SNR}}\right)-\sqrt{\left(\dfrac{1}{\omega_0}+1+\dfrac{1}{\text{SNR}}\right)^2-\dfrac{4}{\omega_0}}\right\}.\nonumber
	\end{equation}  
    \item[(ii)] The dependence-adjusted FNC+Ridgeless estimator
    $\hat{\bm{\psi}}(\epsilon)$
    achieves lower asymptotic out-of-sample prediction risk than the target-only ridgeless estimator
    $\hat{\bm{\beta}}$
    whenever
    \begin{eqnarray}
    	&\epsilon<\sqrt{\dfrac{|I_1|}{|I_1^+|}}D(I_1^+,I_1)-\dfrac{|I_1|}{|I_1^+|}\left(1-\dfrac{1}{\text{SNR}}\dfrac{\omega_0}{1-\omega_0}\right)&\text{ when } 0<\omega_0<1;\nonumber\\
    	&\epsilon<\sqrt{\dfrac{|I_1|}{|I_1^+|}}D(I_1^+,I_1)-\dfrac{|I_1|}{|I_1^+|}\left(\dfrac{1}{\omega_0}-\dfrac{1}{\text{SNR}}\dfrac{1}{\omega_0-1}\right)&\text{ when }\omega_0>1.\nonumber
    \end{eqnarray}
\end{enumerate}
\end{theorem}
Theorem \ref{thm:fnc_int} completes the theoretical development of the proposed transfer learning framework by explicitly connecting source-domain feature extraction with target-domain prediction. While the prediction theory in Section \ref{sec:general_theory} is expressed in terms of the abstract quantities $\kappa$ and $\omega_n$, the theorem translates these conditions into directly interpretable requirements on the source-target similarity $D$ and the FNP control level $\epsilon$, which are determined by the proposed feature extraction procedure.

First, the theorem provides explicit upper bounds on the allowable FNP control level $\epsilon$. Since $\epsilon>0$, these bounds are attainable whenever the corresponding right-hand side is positive. Consequently, the theorem identifies the minimum source-target similarity required for transfer learning to improve prediction. Greater similarity between the source and target signal sets permits larger values of $\epsilon$, enabling more aggressive feature screening while still guaranteeing improved prediction. 
For optimal ridge regression, the required minimum source-target similarity is 
\[
D(I_1^+,I_1)>\dfrac{1}{2}\sqrt{\dfrac{|I_1|}{|I_1^+|}}\left\{\left(\dfrac{1}{\omega_0}+1+\dfrac{1}{\text{SNR}}\right)-\sqrt{\left(\dfrac{1}{\omega_0}+1+\dfrac{1}{\text{SNR}}\right)^2-\dfrac{4}{\omega_0}}\right\}.
\]
For ridgeless regression, it is
\begin{eqnarray}
	&D(I_1^+,I_1)>\sqrt{\dfrac{|I_1|}{|I_1^+|}}\left(1-\dfrac{1}{\text{SNR}}\dfrac{\omega_0}{1-\omega_0}\right)&\text{ when } 0<\omega_0<1;\nonumber\\
	&D(I_1^+,I_1)>\sqrt{\dfrac{|I_1|}{|I_1^+|}}\left(\dfrac{1}{\omega_0}-\dfrac{1}{\text{SNR}}\dfrac{1}{\omega_0-1}\right)&\text{ when }\omega_0>1.\nonumber
\end{eqnarray}
This result formalizes the intuition that transfer learning becomes more effective as the two domains share increasingly similar predictive mechanisms.

Finally, for ridgeless regression, when $\omega_0=1$ the full target model lies at the interpolation threshold, where the asymptotic prediction risk diverges because of the double-descent phenomenon. Consequently, any feature extraction procedure that reduces the target model below the interpolation threshold asymptotically improves prediction.

Algorithm~\ref{Alg:two_stage} provides a practical implementation of the
theoretical framework developed in the preceding sections. By selecting
$\epsilon$ according to target-domain predictive performance, the proposed
procedure adaptively balances signal retention and model complexity,
thereby translating the theoretical
insights established in Section~\ref{sec:general_theory} into
a practical feature extraction strategy. In this sense, the FNP control level
$\epsilon$ serves as the key tuning parameter linking source-domain feature
extraction to target-domain prediction.

Theorem~\ref{thm:fnc_int} assumes equal signal strengths among the
target-domain signal predictors to simplify the technical analysis
and provide interpretable theoretical results.
This assumption may be relaxed by imposing appropriate conditions
on the distribution of signal strengths, albeit at the cost of a
more involved theoretical characterization. The proposed procedure,
	however, does not rely on this assumption in practice, as the FNC
	threshold is adaptively selected to optimize target-domain predictive
	performance. Indeed, our simulation studies consider heterogeneous
	signal strengths that are randomly generated in the target domain.

\begin{algorithm}[!h]
	\small
	\caption{Dependence-Adjusted FNC+Ridge and FNC+Ridgeless}
	\label{Alg:two_stage}
	\textbf{Input}: $m$ observed statistics from the source data, $z_j$ for $j=1,\cdots,m$; the $m\times m$ correlation matrix of the source data, $\bm{\Sigma}$; a target training sample of size $n$, $(\mathbf{x}_i,y_i)$ for $i=1,\cdots,n$; and a target testing sample of size $n_t$, $\mathbf{x}_i^t$ for $i=1,\cdots,n_t$.
	
	\begin{enumerate}
		\item Obtain the dependence-adjusted statistics $\hat{\mathbf{z}}^*=(\hat{z}_1^*,\cdots,\hat{z}_m^*)^T$ based on $\mathbf{z}=(z_1,\cdots,z_m)^T$ and $\bm{\Sigma}$.
		
		\item Estimate the number of signals, $\hat{s}^+(\hat{\mathbf{z}}^*)$, using the dependence-adjusted statistics.
		
		\item Given $\hat{s}^+(\hat{\mathbf{z}}^*)$ and a prespecified grid of control levels $(\epsilon_1,\cdots,\epsilon_K)$, apply FNC screening to the dependence-adjusted statistics to obtain $K$ candidate reduced models, with corresponding numbers of selected features $m(\epsilon_1),\cdots,m(\epsilon_K)$.
		
		\item For each reduced model, fit ridge regression (with tuning parameter $\lambda$ selected via cross-validation) for FNC+Ridge, or fit ridgeless regression for FNC+Ridgeless, using the target training data. 		
		The control level $\epsilon^*$ is selected by cross-validation on the target training data using a predictive performance criterion (e.g., mean squared prediction error or $R^2$).

		\item Using the selected model and the corresponding parameter estimates obtained from the training data, generate predictions for the target testing data.
	\end{enumerate}
	
	\textbf{Output}: Predicted responses $\hat{y}_i^t$ for $i=1,\cdots,n_t$.
\end{algorithm}

\section{Simulation Study}
\label{sec:simulation}

In this section, we evaluate the proposed dependence-adjusted FNC+Ridge and FNC+Ridgeless procedures through comprehensive simulation studies. We compare their prediction performance with that of target-only ridge and ridgeless regression fitted to the full predictor set, the original FNC+Ridge and FNC+Ridgeless procedures without dependence adjustment, and the FNC+{LASSO} procedure of \citet{jeng2023transfer}, together with target-only {LASSO} fitted to the full predictor set.
The simulations investigate the effects of signal sparsity, predictor dependence, and source-target similarity.

\subsection{Simulation Settings}

The source-domain summary statistics are generated from
\[
(Z_1,\ldots,Z_m)^T\sim N(\boldsymbol{\mu},\boldsymbol{\Sigma}),
\]
where $\boldsymbol{\mu}$ is the mean vector and $\boldsymbol{\Sigma}$ is the correlation matrix. The source contains $m=1200$ features, among which $s^+$ are signals. Signal locations are selected uniformly at random, and signal strengths satisfy
\[
\mu_j\sim\mathrm{Unif}(3,7),\qquad j\in I_1^+.
\]
Dependence-adjusted FNC is applied over the grid of FNP control levels
\[
\epsilon\in\{0.02,0.04,\ldots,0.40\},
\]
and the optimal control level is selected using the target training data.

The target-domain data are generated from the linear regression model
\[
y_i=\mathbf{x}_i^T\boldsymbol{\beta}+\xi_i,\qquad i=1,\ldots,n,
\]
where $\xi_i\overset{\mathrm{i.i.d.}}{\sim}N(0,\sigma^2)$ and $\mathbf{x}_i$ has mean $\mathbf{0}$ and covariance matrix $\boldsymbol{\Sigma}$. Both the training and testing sample sizes are fixed at $n=n_t=400$. Target signal locations are selected uniformly at random. For $j\in I_1$, the nonzero regression coefficients are independently generated from $\mathrm{Unif}(3,7)$ and then rescaled to satisfy $\|\boldsymbol{\beta}\|_2^2=r^2$, where $r^2$ is chosen to achieve the specified signal-to-noise ratio $\mathrm{SNR}=r^2/\sigma^2$. Throughout the simulations, we fix $\sigma^2=1$ and $p=m$. 

The predictor matrix is generated as
\[
\mathbf X=\mathbf Z\boldsymbol{\Sigma}^{1/2},
\]
followed by column standardization. The entries of $\mathbf Z$ are independently generated from $N(0,1)$. 

The simulation studies investigate the effects of three factors: signal sparsity, predictor dependence, and source-target similarity.

We consider two signal sparsity levels:

\begin{itemize}
	\item \textbf{Sparse:} $s=24$ ($\pi=0.02$).
	
	\item \textbf{Dense:} $s=120$ ($\pi=0.10$).
\end{itemize}

Two predictor covariance structures are considered.

\begin{itemize}
	
	\item \textbf{Independent:}
	$\boldsymbol{\Sigma}=\mathbf I$ with $\mathrm{SNR}=5$.
	
	\item \textbf{Gene-expression dependence:}
	$\boldsymbol{\Sigma}$ is the sample correlation matrix computed from the riboflavin gene-expression data analyzed in \citet{jeng2023estimating}. Gaussian predictors are generated with $\mathrm{SNR}=1$.
	
\end{itemize}

To investigate the impact of source-target similarity, we consider both nested and non-nested signal configurations.

\begin{itemize}
	
	\item \textbf{Nested configuration:}
	$I_1\subseteq I_1^+$. The target signal set is nested within the source signal set. For the sparse setting, the number of source signals $s^+$ varies from $24$ to $96$, corresponding to a decrease in the source--target similarity measure $D(I_1^+,I_1)$ from $1$ to $0.5$. For the dense setting, $s^+$ varies from $120$ to $480$, producing the same range of similarity values.
	
	\item \textbf{Non-nested configuration:}
	$I_1\nsubseteq I_1^+$. The target signal set is not completely contained in the source signal set. The number of source signals is fixed at $s^+=24$ (sparse) or $120$ (dense). The number of shared source and target signals decreases from $24$ to $12$ in the sparse setting and from $120$ to $60$ in the dense setting, yielding a corresponding decrease in the source--target similarity measure $D(I_1^+,I_1)$ from $1$ to $0.5$.
	
\end{itemize}

The competing methods vary across the three simulation objectives. (i) Under independent Gaussian predictors, we compare the proposed FNC+Ridge and FNC+Ridgeless procedures with target-only ridge and ridgeless regression to isolate the effect of feature extraction. (ii) Under the gene-expression dependence setting, we compare the proposed dependence-adjusted FNC+Ridge and FNC+Ridgeless procedures with their original FNC counterparts to quantify the benefit of dependence adjustment. 
(iii) Finally, under the same gene-expression dependence setting, we present a comprehensive comparison of competing methods, including target-only ridge, ridgeless, and LASSO regression, the existing FNC+LASSO procedures, and the proposed dependence-adjusted FNC+Ridge and FNC+Ridgeless procedures. In this comparison, prediction risk is used as the primary performance measure.

Regularization parameters for ridge regression and LASSO are selected by cross-validation. For the FNC-based transfer learning procedures, the FNP control level is jointly optimized with the downstream model tuning parameter (when applicable) using cross-validation on the target training data. For FNC+Ridgeless, only the FNP control level is optimized.

Prediction performance is evaluated by the empirical out-of-sample prediction risk,
\[
\frac{1}{n_t}\sum_{i=1}^{n_t}
\left(\hat y_i^t-\mathbf x_i^{tT}\boldsymbol{\beta}\right)^2,
\]
computed on an independently generated target testing set.

\subsection{Effect of Feature Extraction}

The theoretical developments in Sections~\ref{sec:general_theory}--\ref{sec:FNC_TL} identify target signal retention and reduced model complexity as the two key quantities governing prediction improvement, and establish sufficient conditions under which FNC-based feature extraction improves downstream prediction. This subsection empirically examines these theoretical predictions by evaluating the proposed feature extraction procedures under varying signal sparsity, source--target similarity, and predictor dependence.

Prediction performance is summarized by the log prediction risk ratio between the target-only estimator and the corresponding FNC-based estimator, where positive values indicate that feature extraction improves prediction. We also report the target signal retention rate $\kappa(\epsilon^*)$ and the feature-to-sample ratio $\omega(\epsilon^*)$ of the selected reduced model, enabling the observed prediction gains to be interpreted in terms of the signal retention--model complexity trade-off established in Sections \ref{sec:general_theory}--\ref{sec:FNC_TL}. We investigate this trade-off under varying levels of source--target similarity, signal sparsity, and predictor dependence. Throughout the experiments, we fix $m/n=3$, and all results are based on 100 simulation replicates.

\begin{figure}[!htbp]
	\centering
	\includegraphics[width=0.8\textwidth]{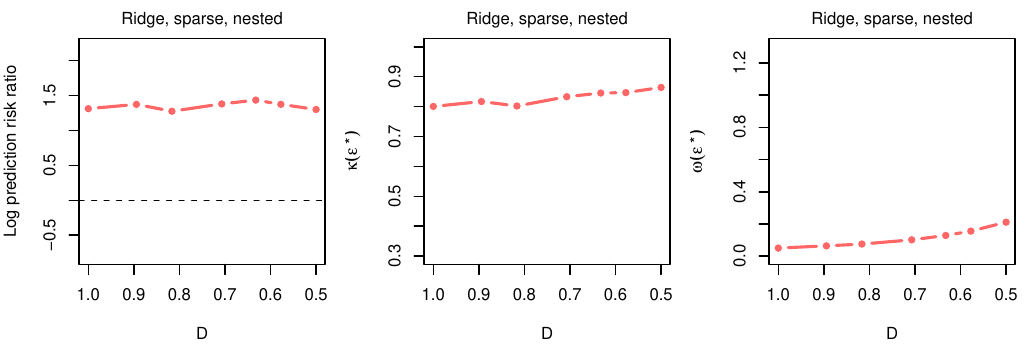}
	\includegraphics[width=0.8\textwidth]{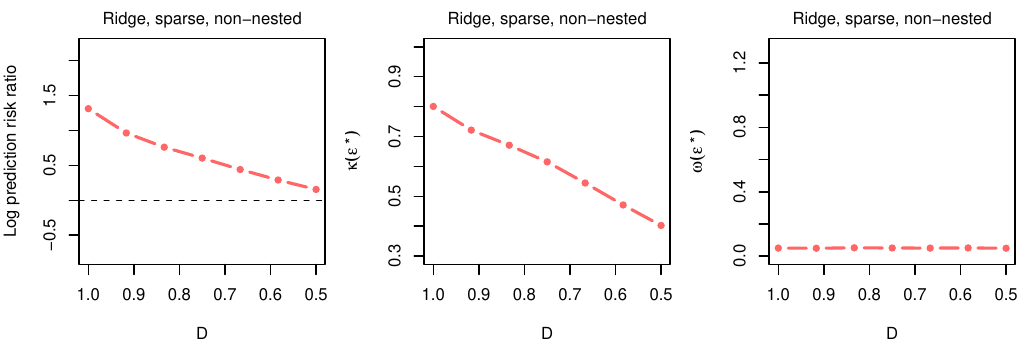}
	\includegraphics[width=0.8\textwidth]{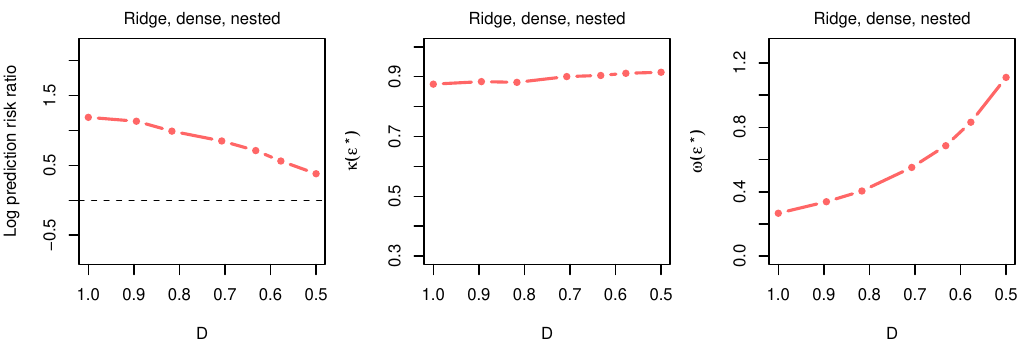}
	\includegraphics[width=0.8\textwidth]{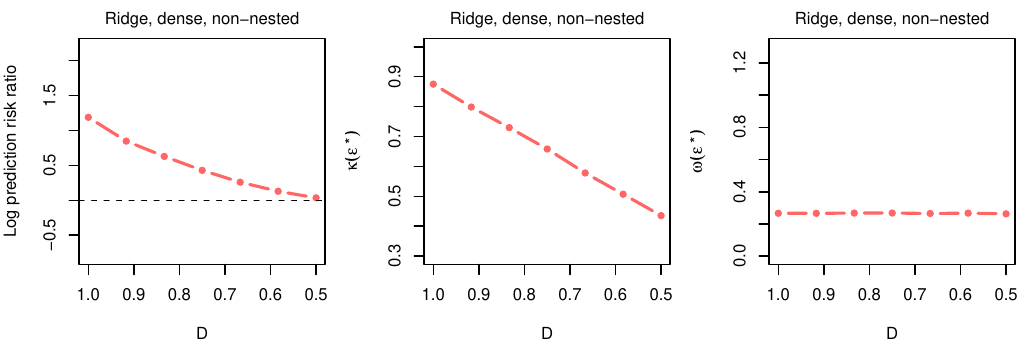}
	\caption{
		Simulation results comparing target-only ridge regression and FNC+Ridge under independent Gaussian predictors. The left, middle, and right columns display the log prediction risk ratio relative to target-only ridge regression, the signal retention rate $\kappa(\epsilon^*)$, and the feature-to-sample ratio $\omega(\epsilon^*)$ of the selected reduced model, respectively. Positive values of the log prediction risk ratio indicate that FNC+Ridge achieves lower prediction risk than target-only ridge regression. From top to bottom, the four rows correspond to sparse signals with a nested source--target configuration, sparse signals with a non-nested source--target configuration, dense signals with a nested source--target configuration, and dense signals with a non-nested source--target configuration.
	} \label{fig:rg_ind}
\end{figure}

\begin{figure}[!htbp]
	\centering
	\includegraphics[width=0.8\textwidth]{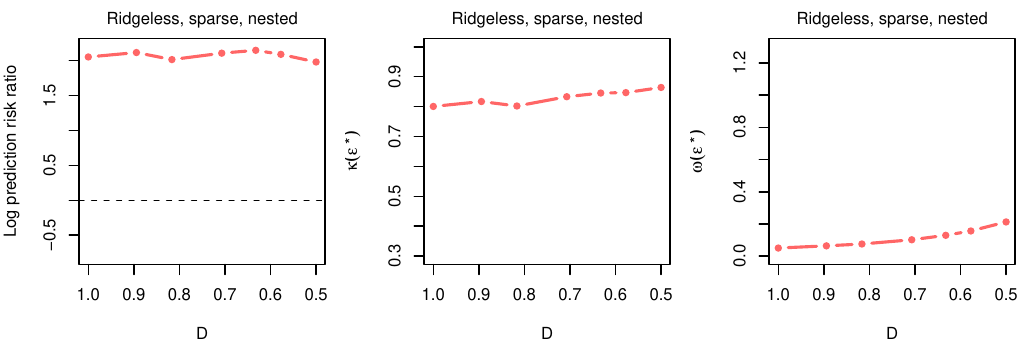}
	\includegraphics[width=0.8\textwidth]{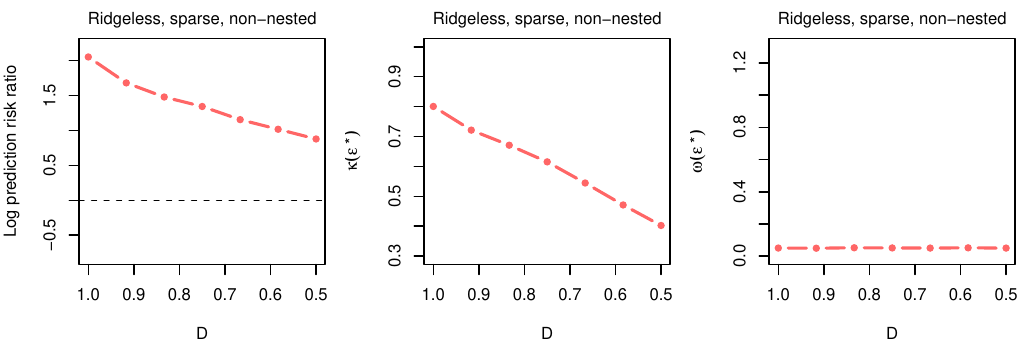}
	\includegraphics[width=0.8\textwidth]{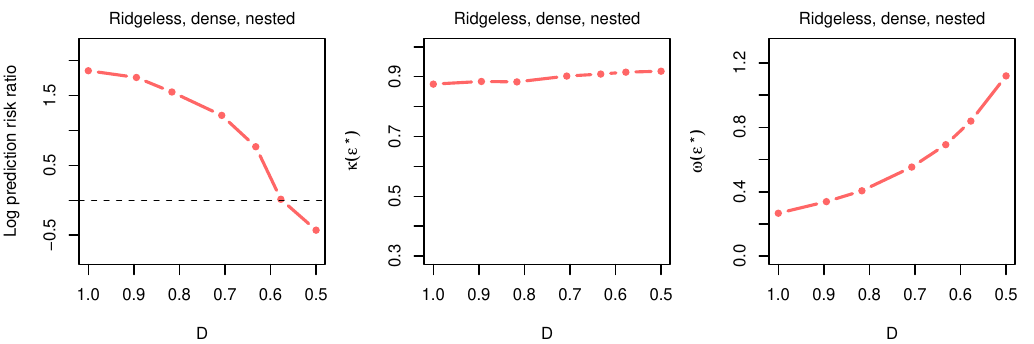}
	\includegraphics[width=0.8\textwidth]{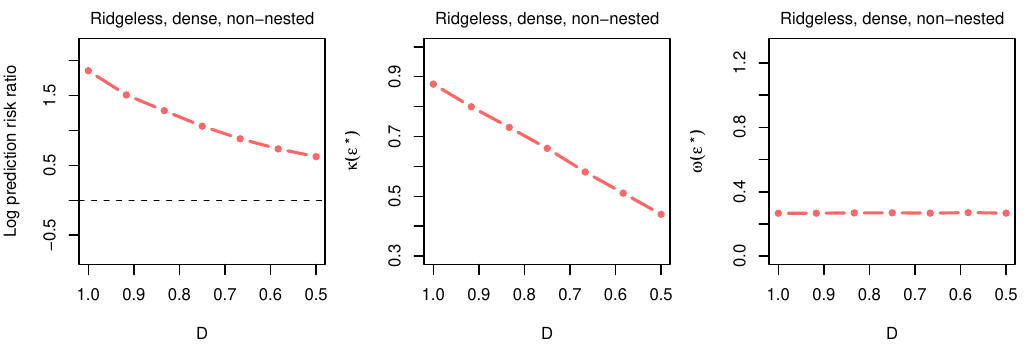}
	\caption{
		Simulation results comparing target-only ridgeless regression and FNC+Ridgeless under independent Gaussian predictors. The left, middle, and right columns display the log prediction risk ratio relative to target-only ridgeless regression, the signal retention rate $\kappa(\epsilon^*)$, and the feature-to-sample ratio $\omega(\epsilon^*)$ of the selected reduced model, respectively. Positive values of the log prediction risk ratio indicate that FNC+Ridgeless achieves lower prediction risk than target-only ridgeless regression. From top to bottom, the four rows correspond to sparse signals with a nested source--target configuration, sparse signals with a non-nested source--target configuration, dense signals with a nested source--target configuration, and dense signals with a non-nested source--target configuration.
	} \label{fig:rgls_ind}
\end{figure}

The simulations under independent predictors (Figures~\ref{fig:rg_ind} and \ref{fig:rgls_ind}) provide direct empirical support for the prediction theory developed in Section \ref{sec:general_theory}--\ref{sec:FNC_TL}. Overall, feature extraction substantially improves the prediction performance of both ridge and ridgeless regression whenever the source and target domains exhibit sufficient similarity. Consistent with the theoretical results, larger prediction gains are associated with simultaneously achieving higher target signal retention and greater dimension reduction, corresponding to larger $\kappa(\epsilon^*)$ and smaller $\omega(\epsilon^*)$, respectively.

Source--target similarity primarily affects prediction through signal retention. Under the nested configuration, where all target signals are contained in the source signal set, the selected feature subsets consistently retain nearly all target signals, resulting in stable prediction gains over a wide range of similarity levels, even when the source contains substantially more signals than the target. In contrast, under the non-nested configuration, decreasing $D$ reduces the overlap between the source and target signal sets, leading to a gradual decline in $\kappa(\epsilon^*)$ and correspondingly smaller prediction improvements. Nevertheless, both FNC+Ridge and FNC+Ridgeless remain competitive with, and often outperform, their target-only counterparts even when only half of the target signals are shared with the source domain, demonstrating considerable robustness to moderate source--target mismatch.

Signal sparsity primarily affects prediction through model complexity. In the sparse settings, the proposed feature extraction procedure retains most target signals while selecting only a small subset of predictors, yielding both high $\kappa(\epsilon^*)$ and low $\omega(\epsilon^*)$, and consequently substantial prediction improvements. In contrast, dense signals require considerably larger reduced models to preserve a comparable level of signal retention. The resulting increase in $\omega(\epsilon^*)$ reduces the benefit of feature extraction, particularly under the nested configuration where the reduced model size grows rapidly as additional source signals are retained. This behavior closely agrees with the theoretical prediction risk curves in Figures~\ref{fig:theory_optimal_ridge} and \ref{fig:theory_ridgeless}, which show that prediction performance becomes increasingly sensitive to model complexity as $\omega(\epsilon^*)$ increases.

\begin{figure}[!htbp]
	\centering
	\includegraphics[width=0.8\textwidth]{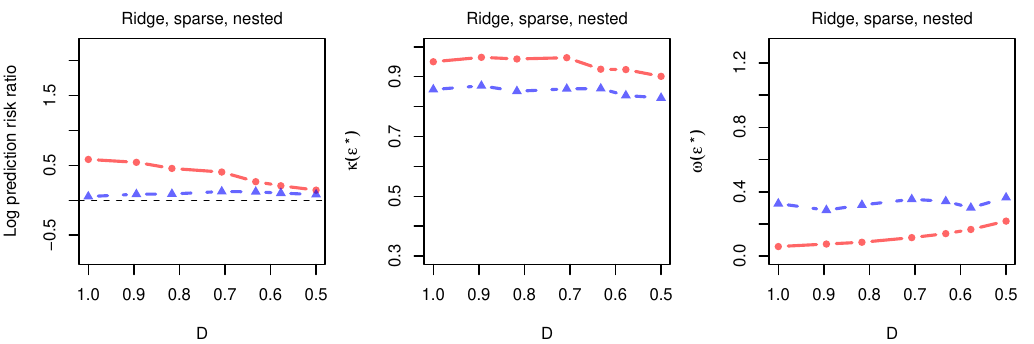}
	\includegraphics[width=0.8\textwidth]{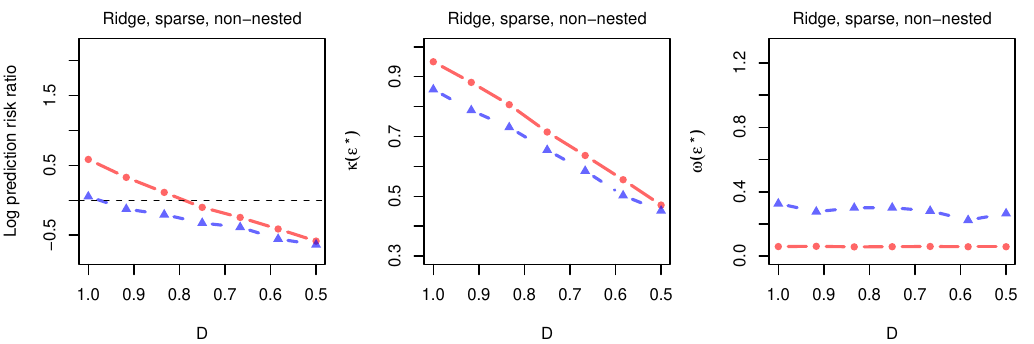}
	\includegraphics[width=0.8\textwidth]{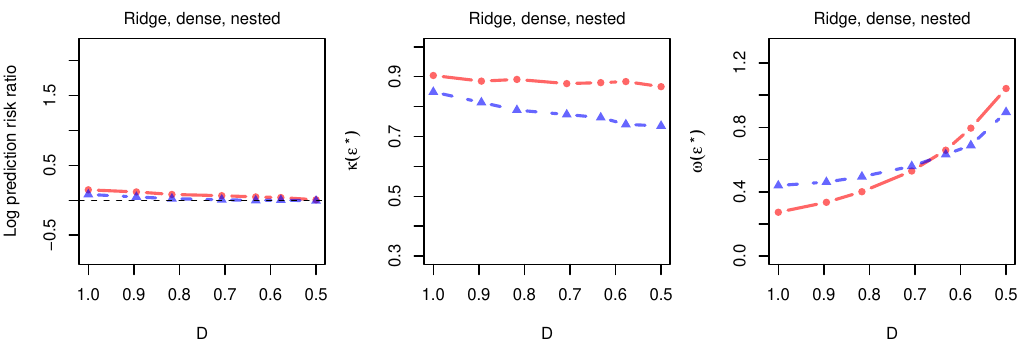}
	\includegraphics[width=0.8\textwidth]{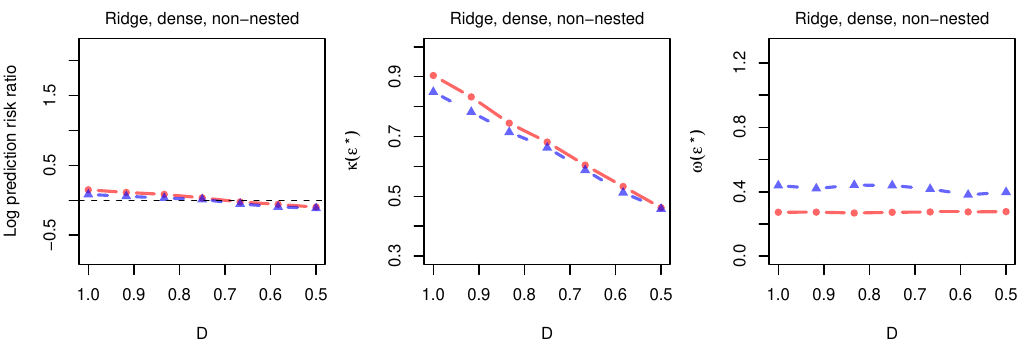}
	\caption{\small
		Simulation results comparing target-only ridge regression, the original FNC+Ridge, and the proposed dependence-adjusted FNC+Ridge under gene-expression dependence. The left, middle, and right columns display the log prediction risk ratio relative to target-only ridge regression, the signal retention rate $\kappa(\epsilon^*)$, and the feature-to-sample ratio $\omega(\epsilon^*)$ of the selected reduced model, respectively. In each panel, the blue dashed curves correspond to the original FNC+Ridge procedure, while the red solid curves correspond to the dependence-adjusted FNC+Ridge procedure. Larger values of the log prediction risk ratio indicate greater prediction improvement over target-only ridge regression; consequently, the vertical separation between the red and blue curves quantifies the gain achieved by dependence adjustment. From top to bottom, the four rows correspond to sparse signals with a nested source--target configuration, sparse signals with a non-nested source--target configuration, dense signals with a nested source--target configuration, and dense signals with a non-nested source--target configuration.
	} \label{fig:rg_gene}
\end{figure}

\begin{figure}[!htbp]
	\centering
	\includegraphics[width=0.8\textwidth]{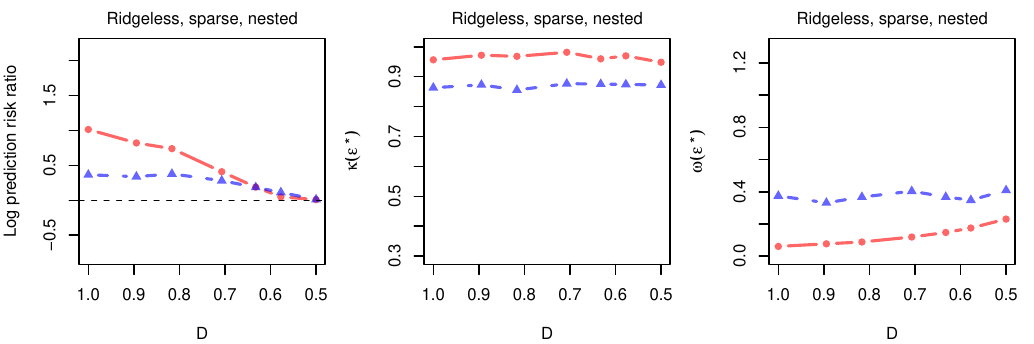}
	\includegraphics[width=0.8\textwidth]{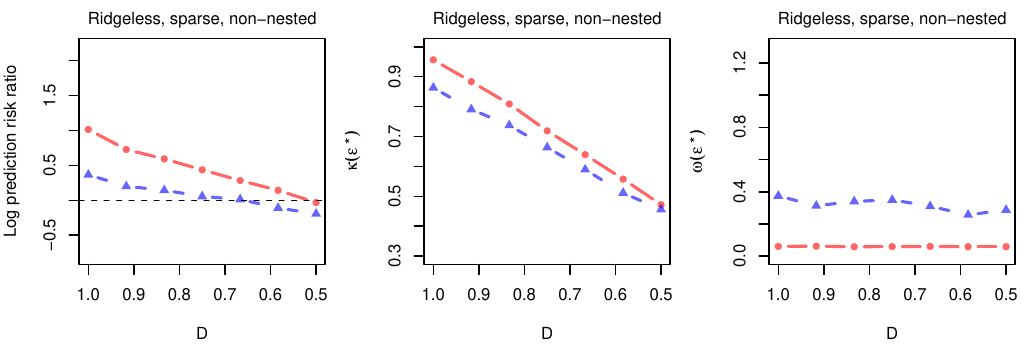}
	\includegraphics[width=0.8\textwidth]{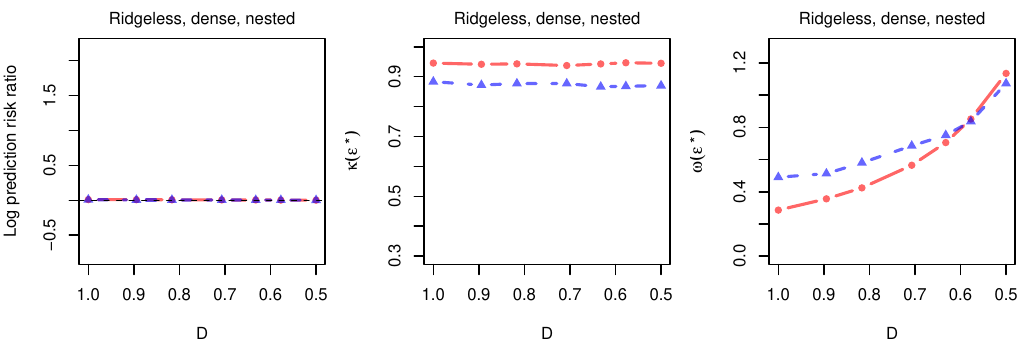}
	\includegraphics[width=0.8\textwidth]{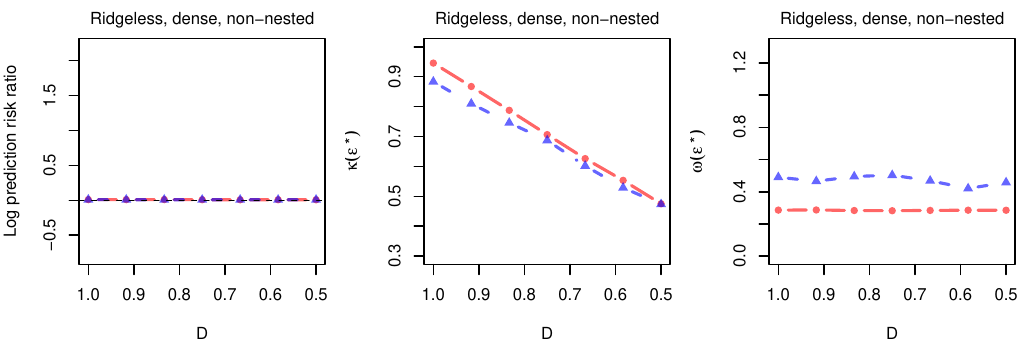}
	\caption{\small Simulation results comparing target-only ridgeless regression, the original FNC+Ridgeless, and the proposed dependence-adjusted FNC+Ridgeless under gene-expression dependence. The left, middle, and right columns display the log prediction risk ratio relative to target-only ridgeless regression, the signal retention rate $\kappa(\epsilon^*)$, and the feature-to-sample ratio $\omega(\epsilon^*)$ of the selected reduced model, respectively. In each panel, the blue dashed curves correspond to the original FNC+Ridgeless procedure, while the red solid curves correspond to the dependence-adjusted FNC+Ridgeless procedure. Larger values of the log prediction risk ratio indicate greater prediction improvement over target-only ridgeless regression; consequently, the vertical separation between the red and blue curves quantifies the gain achieved by dependence adjustment. From top to bottom, the four rows correspond to sparse signals with a nested source--target configuration, sparse signals with a non-nested source--target configuration, dense signals with a nested source--target configuration, and dense signals with a non-nested source--target configuration.} \label{fig:rgls_gene}
\end{figure}

The simulations under gene-expression dependence (Figures~\ref{fig:rg_gene} and \ref{fig:rgls_gene}) further validate the proposed dependence-adjusted feature extraction procedure. Compared with independent predictors, the overall benefit of feature extraction is smaller because ridge and ridgeless regression already exploit predictor dependence, leaving less room for improvement through feature screening. Nevertheless, across nearly all settings, the dependence-adjusted FNC procedure consistently achieves higher signal retention than the original FNC procedure while maintaining a favorable trade-off between signal retention and model complexity, resulting in uniformly better prediction performance. The improvement is most pronounced for sparse signals, where dependence adjustment substantially enhances weak-signal recovery, whereas for dense signals the gain becomes more moderate. 

Taken together, these results closely match the theoretical developments in Sections~\ref{sec:general_theory}--\ref{sec:FNC_TL}. They demonstrate that successful feature transfer depends on simultaneously achieving high target signal retention and substantial dimension reduction, and that dependence adjustment provides an effective mechanism for improving both objectives when predictors are correlated.

\subsection{Comparison with competing methods}

\begin{figure}[!htbp]
	\centering
	\includegraphics[width=0.24\textwidth]{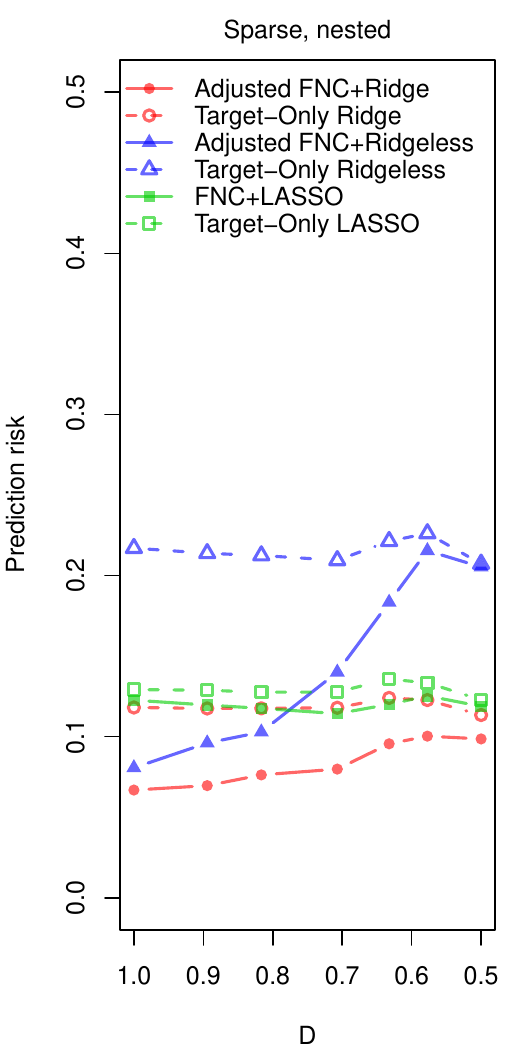}
	\includegraphics[width=0.24\textwidth]{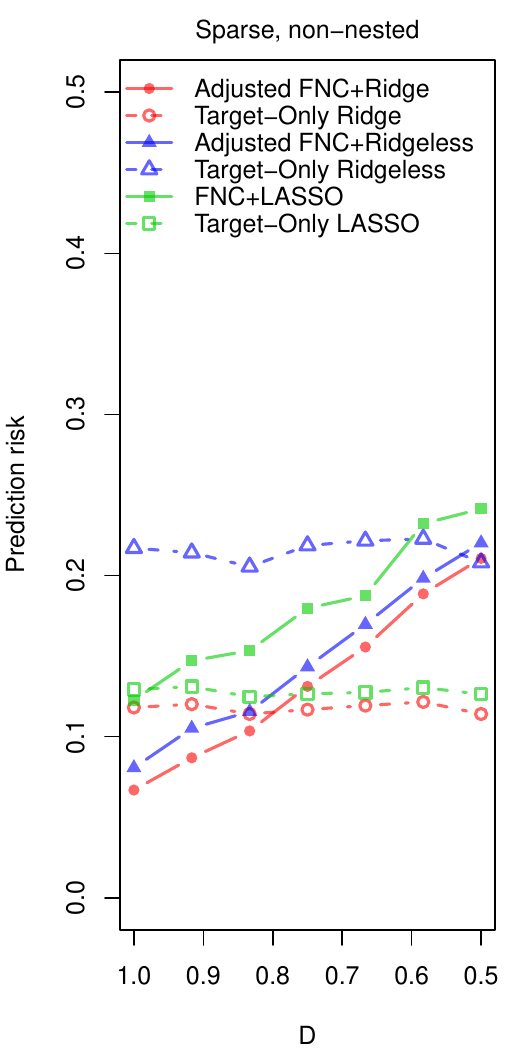}
	\includegraphics[width=0.24\textwidth]{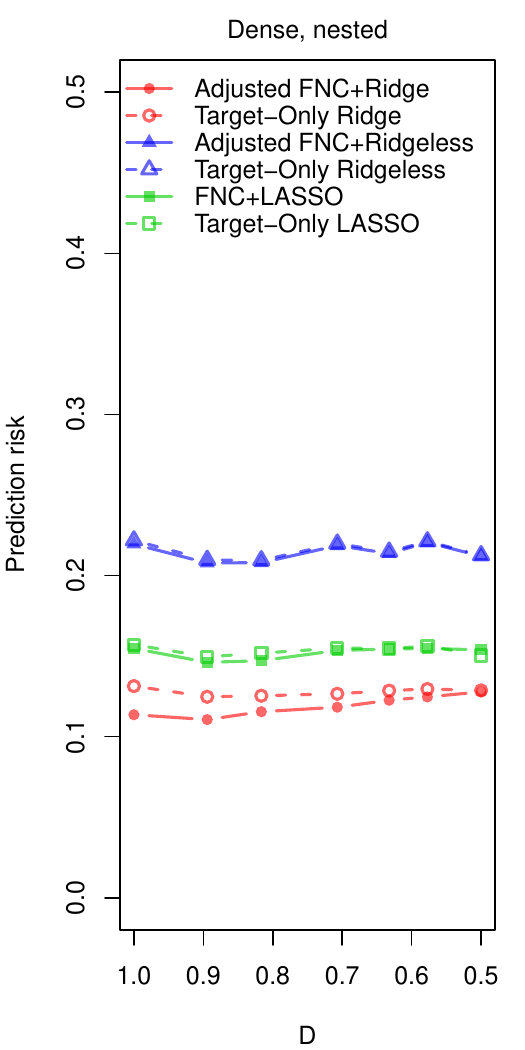}
	\includegraphics[width=0.24\textwidth]{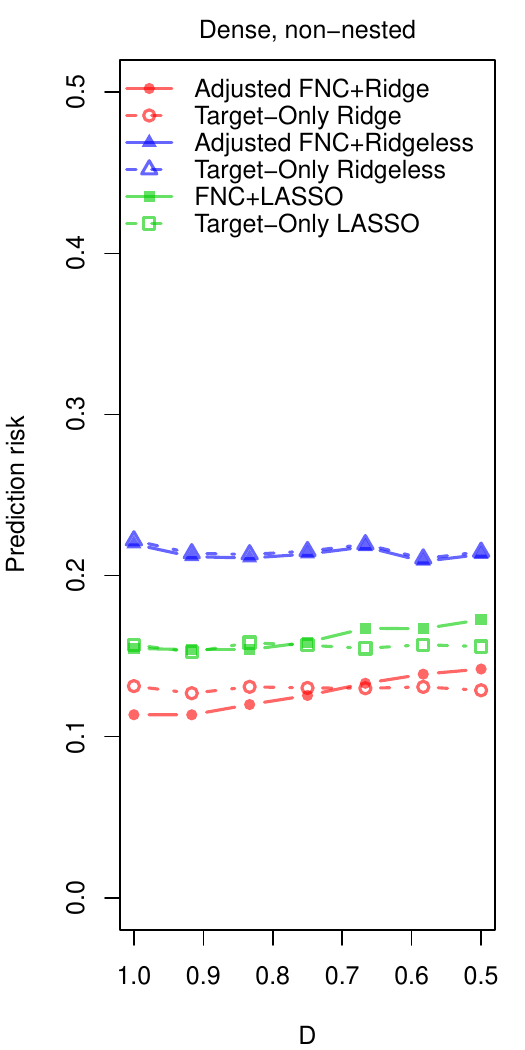}
	\caption{
		Simulation results comparing target-only prediction methods, the existing FNC-based transfer learning method, and the proposed dependence-adjusted FNC-based transfer learning methods under gene-expression dependence. Target-only methods include ridge, ridgeless, and LASSO regression, while transfer learning methods include FNC+LASSO, dependence-adjusted FNC+Ridge, and dependence-adjusted FNC+Ridgeless. Prediction risk is reported for all methods, with lower values indicating better performance. Red, blue, and green curves represent ridge-based, ridgeless-based, and LASSO-based methods, respectively. From left to right, the four panels correspond to sparse signals with nested source--target configurations, sparse signals with non-nested configurations, dense signals with nested configurations, and dense signals with non-nested configurations.
	} \label{fig:gene_all}
\end{figure}

While the previous subsection isolates the effects of feature extraction and dependence adjustment, practitioners are ultimately interested in the overall predictive performance relative to existing transfer learning methods. Figure~\ref{fig:gene_all} therefore compares competing methods under the gene-expression dependence setting.

Overall, the proposed dependence-adjusted FNC+Ridge and FNC+Ridgeless procedures achieve the lowest or nearly lowest prediction risks across most simulation settings. 
The advantage of transfer learning is greatest under sparse nested configurations, where the source and target domains share highly similar signal structures. As the source--target similarity decreases, the benefit of all transfer learning procedures gradually diminishes because fewer transferred signals remain relevant for prediction. Under severe signal mismatch, particularly in the sparse non-nested settings, the target-only methods eventually become preferable, consistent with the theoretical similarity conditions established in Section~\ref{sec:FNC_TL}.

Among the transfer learning procedures, dependence-adjusted FNC+Ridge and FNC+Ridgeless generally outperform their target-only counterparts and dependence-adjusted FNC+Ridge generally outperforms FNC+LASSO. These results demonstrate that improved weak-signal recovery through dependence adjustment translates into improved downstream prediction.

\section{Conclusion}

Transfer learning seeks to improve prediction in a target domain by
leveraging information from related source domains, but its success
depends critically on two challenges: identifying source-domain
information that remains relevant to the target task and accommodating
heterogeneity between the source and target domains. This paper addresses
both challenges through a subset-based feature transfer framework that
combines dependence-adjusted feature extraction with target-specific
model estimation.

Rather than focusing on a particular feature extraction algorithm or
evaluating feature screening solely in terms of variable selection
accuracy, we first developed a general theoretical foundation for
understanding when subset-based feature transfer improves downstream
prediction. Our analysis identifies two fundamental quantities governing
its effectiveness: the target signal retention rate and the complexity of
the reduced target model. Together, these quantities characterize the
trade-off between preserving predictive information and reducing
estimation variability, and provide a unified perspective on feature
transfer for both ridge and ridgeless regression.

Guided by this characterization, we proposed a dependence-adjusted false
negative control (FNC) procedure that extracts features using only
source-domain summary statistics while accounting for arbitrary predictor
dependence. The resulting transfer learning procedure addresses
source--target heterogeneity in two complementary ways. Dependence-adjusted
FNC is designed to retain weak source signals while removing irrelevant
features, thereby preserving potentially transferable predictive
information. The retained predictors are then refitted using target-domain
data, allowing their effects, as well as the effective predictive signal
set, to adapt to the target population.

We further established end-to-end theoretical guarantees that connect the
general prediction theory to explicit conditions involving source--target
signal similarity and the FNP control level. These results characterize
when the proposed feature transfer procedure can improve target-domain
prediction and clarify how greater source--target similarity permits more
aggressive feature reduction. In practice, the FNP control level serves as
a tuning parameter: varying it generates a sequence of candidate reduced
models, from which the model with the best target-domain predictive
performance is selected. Thus, the procedure uses source information to
guide feature extraction while allowing target data to determine the
appropriate degree of transfer.

Extensive simulation studies support the theoretical findings, showing
consistent prediction gains across sparse and dense models and under both
independent and correlated predictors. In particular, accounting for
predictor dependence improves the recovery of weak signals and can
translate into substantial gains in downstream prediction, highlighting
the importance of dependence-aware feature extraction in high-dimensional
transfer learning.

Although the theoretical analysis in this paper focuses on ridge and
ridgeless regression, the proposed dependence-adjusted feature transfer
strategy is largely agnostic to the downstream prediction method. An
important direction for future work is to develop analogous theory for
generalized linear models, sparse regression, kernel methods, and other
modern prediction procedures. It is also of interest to develop
dependence-adjustment methods that remain effective when the source-domain
covariance structure must itself be estimated. Finally, extending the
framework to multiple heterogeneous source domains, potentially with
different degrees of relevance to the target domain, could substantially
broaden its scope.

More broadly, the results of this paper highlight a prediction-oriented
perspective on feature transfer: successful feature extraction need not
recover the source signal set exactly, but should retain sufficient
target-relevant signal while reducing the complexity of the target
prediction problem. We hope this perspective provides a useful foundation
for the development of future feature transfer and high-dimensional
screening methods.

\bibliographystyle{chicago}
\bibliography{tl_fnc_ref_revised}

\newpage

\appendix

\section{Preliminaries for Full-Model Ridge and Ridgeless Regression}\label{appendix:full}

In this section, we summarize several theoretical results for full-model ridge and ridgeless regression from \citet{hastie2022surprises}, reformulated in our notation for use in the subsequent analysis. Proofs are omitted, as these results are direct reformulations of results established in \citet{hastie2022surprises}.

Given the training data $(\mathbf{x}_i,y_i)\in\mathbb{R}^p\times\mathbb{R}, i=1,\cdots,n$, or $(\mathbf{X},\mathbf{y})\in\mathbb{R}^{n\times p}\times\mathbb{R}^n$ from model (\ref{def:model}), consider a test point $\mathbf{x}_0\in\mathbb{R}^p$ which follows the same distribution as $\mathbf{x}_i$ and independent of the training data. Given an arbitrary estimator $\hat{\bm{\beta}}$ of $\bm{\beta}$, the out-of-sample prediction risk for the full model is obtained by
{
\begin{equation}\label{def:risk}
	R_{\mathbf{X}}(\hat{\bm{\beta}};\bm{\beta})=\text{E}\left[\{\mathbf{x}_0^T\hat{\bm{\beta}}-\text{E}(y_0|\mathbf{x}_0)\}^2|\mathbf{X}\right]=\text{E}\left\{(\mathbf{x}_0^T\hat{\bm{\beta}}-\mathbf{x}_0^T\bm{\beta})^2|\mathbf{X}\right\}.\nonumber
\end{equation}
}
We can also rewrite it as $R_{\mathbf{X}}(\hat{\bm{\beta}};\bm{\beta})=\text{E}\left(\|\hat{\bm{\beta}}-\bm{\beta}\|_{\bm{\Lambda}}^2|\mathbf{X}\right)$, where $\|\mathbf{x}\|_{\bm{\Lambda}}^2=\mathbf{x}^T\bm{\Lambda}\mathbf{x}$. As in Section 2.1 of \cite{hastie2022surprises}, we can perform a bias-variance decomposition
\begin{equation}\label{risk_comp}
	R_{\mathbf{X}}(\hat{\bm{\beta}};\bm{\beta})=\underbrace{\left\|\text{E}(\hat{\bm{\beta}}|\mathbf{X})-\bm{\beta}\right\|_{\bm{\Lambda}}^2}_{B_{\mathbf{X}}(\hat{\bm{\beta}};\bm{\beta})}+\underbrace{\text{Tr}\left\{\text{Cov}(\hat{\bm{\beta}}|\mathbf{X})\bm{\Lambda}\right\}}_{V_{\mathbf{X}}(\hat{\bm{\beta}};\bm{\beta})}.\nonumber
\end{equation}

\subsection{Full-Model Ridge}

Now, consider the ridge estimator $\hat{\bm{\beta}}_\lambda$ for the full model as in (\ref{def:ridge}). 

For the {$p\times p$ covariance matrix $\bm{\Lambda}$}, we perform  eigenvalue decomposition {$\bm{\Lambda}=\sum_{i=1}^{p}d_i\bm{\pi}_i\bm{\pi}_i^T$ with eigenvalues $d_1\geq d_2\geq\cdots\geq d_{p}\geq0$ and corresponding eigenvectors $\bm{\pi}_1,\cdots,\bm{\pi}_{p}$. Along with a parameter vector $\bm{\phi}$ of length $p$}, we define
{
\begin{equation}\label{prob_dist}
	\widehat{H}_n(d;\bm{\Lambda})=\dfrac{1}{p}\sum_{i=1}^{p}\mathbb{I}\{d\geq d_i\};\quad \widehat{G}_n(d;\bm{\Lambda},\bm{\phi})=\dfrac{1}{\|\bm{\phi}\|^2_2}\sum_{i=1}^{p}\langle\bm{\phi},\bm{\pi}_i\rangle^2\mathbb{I}\{d\geq d_i\}.\nonumber
\end{equation}
}
Using these empirical distributions, define the corresponding Stieltjes transform through the fixed-point equation.
For $\omega>0$ and $z\in\mathbb{C}$ with Im$(z)>0$, define $m_n(z)=m(z;\widehat{H}_n,\omega)$ to be the unique solution of
{
\begin{equation}\label{m_equation}
	m_n(z)=\int\dfrac{1}{d\{1-\omega-\omega zm_n(z)\}-z}d\widehat{H}_n(d;\bm{\Lambda}).\nonumber
\end{equation}
Further define $m_{n,1}(z)=m_{n,1}(z;\widehat{H}_n,\omega)$ by
\begin{equation}\label{m_1_equation}
	m_{n,1}(z)=\dfrac{\int\dfrac{d^2\{1-\omega-\omega zm_n(z)\}}{[d\{1-\omega-\omega zm_n(z)\}-z]^2}d\widehat{H}_n(d;\bm{\Lambda})}{1-\omega\int\dfrac{zd}{[d\{1-\omega-\omega zm_n(z)\}-z]^2}d\widehat{H}_n(d;\bm{\Lambda})}.\nonumber
\end{equation}
}
These definitions can be extended analytically to Im$(z)=0$ whenever possible. 

The asymptotic prediction risk can be expressed through separate bias and variance components. Define the following asymptotic bias and variance functionals:
{
\begin{equation}\label{pred_bias_ridge}
	\mathcal{B}(\lambda;\widehat{H}_n,\widehat{G}_n,\omega,\bm{\phi},\bm{\Lambda})=\lambda^2\|\bm{\phi}\|_2^2(1+\omega m_{n,1}(-\lambda))\int\dfrac{d}{\{\lambda+d(1-\omega+\omega\lambda m_n(-\lambda))\}^2}d\widehat{G}_n(d;\bm{\Lambda},\bm{\phi}).\nonumber
\end{equation}
With $\|\bm{\phi}\|_2^2$ replaced by 1, we define
\begin{equation}\label{pred_bias1_ridge}
	\mathcal{B}_1(\lambda;\widehat{H}_n,\widehat{G}_n,\omega,\bm{\phi},\bm{\Lambda})=\lambda^2(1+\omega m_{n,1}(-\lambda))\int\dfrac{d}{\{\lambda+d(1-\omega+\omega\lambda m_n(-\lambda))\}^2}d\widehat{G}_n(d;\bm{\Lambda},\bm{\phi}).\nonumber
\end{equation}
The predicted variance is defined by
\begin{equation}\label{pred_var_ridge}
	\mathcal{V}(\lambda;\widehat{H}_n,\omega,\sigma^2,\bm{\Lambda})=\sigma^2\omega\int\dfrac{d^2(1-\omega+\omega\lambda^2 m'_n(-\lambda))}{\{\lambda+d(1-\omega+\omega\lambda m_n(-\lambda))\}^2}d\widehat{H}_n(d;\bm{\Lambda}).\nonumber
\end{equation}
}

Furthermore, we provide the following assumption.

\noindent \textbf{Condition 2:} \\
\indent(a) $1/M\leq p/n\leq M$.\\
\indent(b) $\mathbf{x}_i=(\mathbf{u}_i,\mathbf{v}_i)$ is jointly Gaussian. \\
\indent(c) $d_1=\|\bm{\Lambda}\|_{op}\leq M$, $\max\{\lambda,d_{p}=\lambda_{\min}(\bm{\Lambda})\}>1/M$, $n^{-2/3+1/M}<\lambda<M$, and $\int d^{-1}d\widehat{H}_n(d;\bm{\Lambda})<M$.

The following result is adapted from Theorem 5-6 in \cite{hastie2022surprises}. 

\begin{lemma} \label{lemma:ridge_full}
	Assume model (\ref{def:model}) and Conditions 1 and 2 are satisfied. As $n,p\to\infty$, such that $p/n\to\omega\in(0,+\infty)$, assume further that $\widehat{H}_n(\cdot;\bm{\Lambda})\Rightarrow H(\cdot;\bm{\Lambda})$, and $\widehat{G}_n(\cdot;\bm{\Lambda},\bm{\beta})\Rightarrow G(\cdot;\bm{\Lambda},\bm{\beta})$. Then, for any $\lambda>0$, the risk of the estimator in (\ref{def:ridge}) almost surely satisfies
	\begin{equation}
		R_{\mathbf{X}}(\hat{\bm{\beta}}_\lambda;\bm{\beta})\to r^2\mathcal{B}_1(\lambda;H,G,\omega,\bm{\beta},\bm{\Lambda})+\mathcal{V}(\lambda;H,\omega,\sigma^2,\bm{\Lambda}).\nonumber
	\end{equation}
\end{lemma}

Under independence, following Corollary 6 in \cite{hastie2022surprises}, we have the next lemma for the full-model ridge estimator. 
\begin{lemma} \label{lemma:ridge_ind}
	Assume model (\ref{def:model}), $\bm{\Lambda}=\mathbf{I}$, and Condition 1 is satisfied. Then as $n,p\to\infty$, such that $p/n\to\omega\in(0,+\infty)$, the risk of the estimator in (\ref{def:ridge}) almost surely satisfies
	{
	\begin{equation}
		R_{\mathbf{X}}(\hat{\bm{\beta}}_\lambda;\bm{\beta})\to r^2\lambda^2m'(-\lambda;\omega)+\sigma^2\omega\{m(-\lambda;\omega)-\lambda m'(-\lambda;\omega)\},\nonumber
	\end{equation}
    }
	where
	\begin{equation}
		m(z;\omega)=\dfrac{1-\omega-z-\sqrt{(1-\omega-z)^2-4\omega z}}{2\omega z}.\nonumber
	\end{equation}
	Here the limiting risk is minimized at $\lambda^*=\sigma^2\omega/r^2$, and the corresponding
	\begin{eqnarray}
		R_{\mathbf{X}}(\hat{\bm{\beta}}_{\lambda^*};\bm{\beta})&\to& \sigma^2\omega m(-\lambda^*;\omega)\nonumber\\
		&=&\dfrac{r^2}{2}\left\{\sqrt{\left(\dfrac{1}{\omega}-1+\dfrac{\sigma^2}{r^2}\right)^2+\dfrac{4\sigma^2}{r^2}}-\left(\dfrac{1}{\omega}-1+\dfrac{\sigma^2}{r^2}\right)\right\}.\nonumber
	\end{eqnarray}
\end{lemma}

\subsection{Full-Model Ridgeless}

Next, consider the ridgeless estimator $\hat{\bm{\beta}}$ for the full model as in (\ref{def:ridgeless}). 

Recall the empirical spectral distributions $\widehat H_n$ and $\widehat G_n$. For $\omega>0$, define $c_0=c_0(\omega,\widehat H_n)$ to be the unique nonnegative solution of  
{
\begin{equation}\label{c0_equation}
	1-\dfrac{1}{\omega}=\int\dfrac{1}{1+c_0\omega d}d\widehat{H}_n(d;\bm{\Lambda}).\nonumber
\end{equation}
}
Using $c_0$, the asymptotic prediction risk can again be decomposed into bias and variance components. Define
{
\begin{equation}\label{pred_bias}
	\mathcal{B}(\widehat{H}_n,\widehat{G}_n,\omega,\bm{\phi},\bm{\Lambda})=\|\bm{\phi}\|_2^2\left\{1+\omega c_0\dfrac{\int\dfrac{d^2}{(1+c_0\omega d)^2}d\widehat{H}_n(d;\bm{\Lambda})}{\int\dfrac{d}{(1+c_0\omega d)^2}d\widehat{H}_n(d;\bm{\Lambda})}\right\}\int\dfrac{d}{(1+c_0\omega d)^2}d\widehat{G}_n(d;\bm{\Lambda},\bm{\phi}).\nonumber
\end{equation}
With $\|\bm{\phi}\|_2^2$ replaced by 1, define
\begin{equation}\label{pred_bias1}
	\mathcal{B}_1(\widehat{H}_n,\widehat{G}_n,\omega,\bm{\phi},\bm{\Lambda})=\left\{1+\omega c_0\dfrac{\int\dfrac{d^2}{(1+c_0\omega d)^2}d\widehat{H}_n(d;\bm{\Lambda})}{\int\dfrac{d}{(1+c_0\omega d)^2}d\widehat{H}_n(d;\bm{\Lambda})}\right\}\int\dfrac{d}{(1+c_0\omega d)^2}d\widehat{G}_n(d;\bm{\Lambda},\bm{\phi}).\nonumber
\end{equation}
The predicted variance is defined as
\begin{equation}\label{pred_var}
	\mathcal{V}(\widehat{H}_n,\omega,\sigma^2,\bm{\Lambda})=\sigma^2\omega c_0\dfrac{\int\dfrac{d^2}{(1+c_0\omega d)^2}d\widehat{H}_n(d;\bm{\Lambda})}{\int\dfrac{d}{(1+c_0\omega d)^2}d\widehat{H}_n(d;\bm{\Lambda})}.\nonumber
\end{equation}
}

We provide the following assumptions.

\noindent \textbf{Condition 3:}\\
\indent(a) $z_{i,1},\cdots,z_{i,p}$ are i.i.d. with $\text{E}(|z_{i,j}|^{4})<\infty$ for all $j=1,\cdots,p$.\\
\indent(b) $\mathbf{x}_i=(\mathbf{u}_i,\mathbf{v}_i)$ is jointly Gaussian.\\
\indent(c) $\bm{\Lambda}$ is deterministic positive definite such that $d_{p}=\lambda_{\min}(\bm{\Lambda})\geq c>0$.

{When $p<n$, following directly from Proposition 2 in \cite{hastie2022surprises}, we have the following lemma for the full model.}

\begin{lemma}\label{lemma:ridgeless_full_1}
	Assume model (\ref{def:model}) and Condition 3 is satisfied. Then as $n,p\to\infty$, such that $p/n\to\omega<1$, the risk of the estimator in (\ref{def:ridgeless}), which is essentially the OLS estimator, almost surely satisfies
	\begin{equation}
		R_{\mathbf{X}}(\hat{\bm{\beta}};\bm{\beta})\to\sigma^2\dfrac{\omega}{1-\omega}.\nonumber
	\end{equation}
\end{lemma}

Moreover, when $p>n$, following Theorem 2-3 in \cite{hastie2022surprises}, we have the next lemma for the ridgeless estimator for the full model.  

\begin{lemma}\label{lemma:ridgeless_full_2}
	Assume model (\ref{def:model}), Condition 1, Condition 2(a)-(b), and $|1-(p/n)|\geq1/M$, $d_1=\|\bm{\Lambda}\|_{op}\leq M$, $d_{p}=\lambda_{\min}(\bm{\Lambda})>1/M$, $\int d^{-1}d\widehat{H}_n(d;\bm{\Lambda})<M$. As $n,p\to\infty$, such that $p/n\to\omega\in(1,+\infty)$, assume further that $\widehat{H}_n(\cdot;\bm{\Lambda})\Rightarrow H(\cdot;\bm{\Lambda})$, and $\widehat{G}_n(\cdot;\bm{\Lambda},\bm{\beta})\Rightarrow G(\cdot;\bm{\Lambda},\bm{\beta})$. Then the risk of the estimator in (\ref{def:ridgeless}) almost surely satisfies
	\begin{equation}
		R_{\mathbf{X}}(\hat{\bm{\beta}};\bm{\beta})\to r^2\mathcal{B}_1(H,G,\omega,\bm{\beta},\bm{\Lambda})+\mathcal{V}(H,\omega,\sigma^2,\bm{\Lambda}),\nonumber
	\end{equation}
	with $\mathcal{B}_1(H,G,\omega,\bm{\beta},\bm{\Lambda}), \mathcal{V}(H,\omega,\sigma^2,\bm{\Lambda})>0$ strictly.
\end{lemma}

Under independence, following Theorem 1 of \cite{hastie2022surprises}, we have the next lemma for the full-model ridgeless estimator. 

\begin{lemma} \label{lemma:ridgeless_ind}
	Assume model (\ref{def:model}), $\bm{\Lambda}=\mathbf{I}$, Condition 1 holds, and $p/n \to \omega \in [0,1)\cup(1,+\infty)$ as $n \to \infty$.  
	
	\begin{itemize}
		\item \textbf{Case 1 ($\omega<1$):}  
		The risk of the estimator in (\ref{def:ridgeless}), which is essentially the OLS estimator, almost surely satisfies
		\begin{equation}
			R_{\mathbf{X}}(\hat{\bm{\beta}};\bm{\beta})\to\sigma^2\dfrac{\omega}{1-\omega}.\nonumber
		\end{equation}
		
		\item \textbf{Case 2 ($\omega>1$):}  
		The risk of the estimator in (\ref{def:ridgeless}) almost surely satisfies
		\begin{equation}
			R_{\mathbf{X}}(\hat{\bm{\beta}};\bm{\beta})\to r^2\dfrac{\omega-1}{\omega}+\sigma^2\dfrac{1}{\omega-1}.\nonumber
		\end{equation}
	\end{itemize}
\end{lemma}

\section{Asymptotic Prediction Risk after Feature Extraction}\label{appendix:risk}

For the model after feature extraction, given an estimator $\hat{\bm{\psi}}$ of $\bm{\psi}$, the out-of-sample prediction risk is obtained by
{
\begin{equation}\label{def:risk_red}
	R_{\mathbf{U}}(\hat{\bm{\psi}};\bm{\psi},\bm{\theta})=\text{E}\left[\left\{\mathbf{u}_0^T\hat{\bm{\psi}}-\text{E}(y_0|\mathbf{u}_0,\mathbf{v}_0)\right\}^2\Big|\mathbf{U}\right]=\text{E}\left\{(\mathbf{u}_0^T\hat{\bm{\psi}}-\mathbf{u}_0^T\bm{\psi}-\mathbf{v}_0^T\bm{\theta})^2|\mathbf{U}\right\}.\nonumber
\end{equation}
}
Directly following from Lemma 2 in \cite{hastie2022surprises}, we can perform bias-variance decomposition
{
\begin{equation}\label{risk_red_comp}
	R_{\mathbf{U}}(\hat{\bm{\psi}};\bm{\psi},\bm{\theta})=\underbrace{\text{E}\left[\left\{\mathbf{u}_0^T\hat{\bm{\psi}}-\text{E}(y_0|\mathbf{u}_0)\right\}^2\Big|\mathbf{U}\right]}_{R_{\mathbf{U}}^*(\hat{\bm{\psi}};\bm{\psi},\bm{\theta})}+\underbrace{\text{E}\left[\left\{\text{E}(y_0|\mathbf{u}_0)-\text{E}(y_0|\mathbf{u}_0,\mathbf{v}_0)\right\}^2\right]}_{M(\bm{\psi},\bm{\theta})},\nonumber
\end{equation}
}
where $M(\bm{\psi},\bm{\theta})$ is the misspecification bias. Details can be found in Section 5.1.1 of \cite{hastie2022surprises}.

The following proposition is instrumental in deriving the out-of-sample prediction risk for the reduced model from that of the full model.

\begin{proposition}[Risk decomposition after feature extraction] \label{lemma:risk_FNC_gaussian}
	Assume model~(\ref{def:model}) and suppose that
	$\mathbf{x}_i=(\mathbf{u}_i^T,\mathbf{v}_i^T)^T$ is jointly Gaussian. Then
	\begin{equation}\label{risk_FNC_gaussian}
		R_{\mathbf{U}}(\hat{\bm{\psi}};\bm{\psi},\bm{\theta})
		=
		R_{\mathbf{U}}
		\left(
		\hat{\bm{\psi}};
		\bm{\psi}^*,
		\bm{0}
		\right)
		+
		\bm{\theta}^T\bm{\Lambda_{v|u}}\bm{\theta}.
	\end{equation}
	The first term $R_{\mathbf{U}} \left(\hat{\bm{\psi}}; \bm{\psi}^*, \bm{0}\right)$
	corresponds to the prediction
	risk under the induced reduced model with effective coefficient vector
	\[
	\bm{\psi}^*
	=
	\bm{\psi}
	+
	\bm{\Lambda_u}^{-1}\bm{\Lambda_{uv}}\bm{\theta}
	\]
	and effective error variance
	\[
	\sigma_*^2
	=
	\sigma^2
	+
	\bm{\theta}^T\bm{\Lambda_{v|u}}\bm{\theta}.
	\]
	The second term $\bm{\theta}^T\bm{\Lambda_{v|u}}\bm{\theta}$,
	represents the misspecified bias due to the omitted predictors
	after conditioning on the retained predictors with 
	\[
	\bm{\Lambda_{v|u}}
	=
	\bm{\Lambda_v}
	-
	\bm{\Lambda_{vu}}\bm{\Lambda_u}^{-1}\bm{\Lambda_{uv}}.
	\]	
\end{proposition}

We define $\widehat{H}_n(d;\bm{\Lambda_u})$, 
$\widehat{G}_n(d;\bm{\Lambda_u},\bm{\phi})$, 
$\mathcal{B}_1(\lambda_u;\widehat{H}_n,\widehat{G}_n,\omega,\bm{\phi},\bm{\Lambda_u})$, 
and $\mathcal{V}(\lambda_u;\widehat{H}_n,\omega,\sigma^2,\bm{\Lambda_u})$ 
analogously to their full-model counterparts in Section~\ref{appendix:full}, 
with $p$ and $\bm{\Lambda}$ replaced by $p'$ and $\bm{\Lambda_u}$, respectively.

\subsection{Ridge After Feature Extraction}

For ridge regression after feature extraction, we impose the following reduced-model analogue of Condition~2 under the same substitutions.

\medskip
\noindent\textbf{Condition 2':} \\
\indent(a) $1/M\leq p'/n\leq M$.\\
\indent(b) $\mathbf{x}_i=(\mathbf{u}_i,\mathbf{v}_i)$ is jointly Gaussian. \\
\indent(c) $d_1=\|\bm{\Lambda_u}\|_{op}\leq M$, $\max\{\lambda,d_{p'}=\lambda_{\min}(\bm{\Lambda_u})\}>1/M$, $n^{-2/3+1/M}<\lambda<M$, and $\int d^{-1}d\widehat{H}_n(d;\bm{\Lambda_u})<M$.

\begin{proposition}[Asymptotic ridge risk under general covariance] \label{pp:ridge} 
	Assume model (\ref{def:model}) and Condition 1 and 2' are satisfied. As $n,p'\to\infty$, such that $\omega_n = p'/n\to\omega\in(0,+\infty)$, assume further that $\widehat{H}_n(\cdot;\bm{\Lambda_u})\Rightarrow H(\cdot;\bm{\Lambda_u})$, and $\widehat{G}_n(\cdot;\bm{\Lambda_u},\bm{\psi}+\bm{\Lambda_u}^{-1}\bm{\Lambda_{uv}}\bm{\theta})\Rightarrow G(\cdot;\bm{\Lambda_u},\bm{\psi}+\bm{\Lambda_u}^{-1}\bm{\Lambda_{uv}}\bm{\theta})$. Then, for any $\lambda>0$, the risk of the ridge estimator in (\ref{def:ridge_FNC}) almost surely satisfies
	\begin{eqnarray}
		R_{\mathbf{U}}(\hat{\bm{\psi}}_\lambda;\bm{\psi},\bm{\theta})&\to& \|\bm{\psi}+\bm{\Lambda_u}^{-1}\bm{\Lambda_{uv}}\bm{\theta}\|_2^2\mathcal{B}_1(\lambda;H,G,\omega,\bm{\psi}\nonumber+\bm{\Lambda_u}^{-1}\bm{\Lambda_{uv}}\bm{\theta},\bm{\Lambda_u})\\&&+\mathcal{V}(\lambda;H,\omega,\sigma^2+\bm{\theta}^T\bm{\Lambda_{v|u}}\bm{\theta},\bm{\Lambda_u})+\bm{\theta}^T\bm{\Lambda_{v|u}}\bm{\theta}.\nonumber
	\end{eqnarray}
\end{proposition}

\subsection{Ridgeless After Feature Extraction}

We now consider ridgeless regression after feature extraction. We impose the following condition, analogous to Condition~3 in Appendix \ref{appendix:full}, with the full predictor dimension $p$ and covariance matrix $\bm{\Lambda}$ replaced by their reduced-model counterparts $p'$ and $\bm{\Lambda_u}$.

\noindent \textbf{Condition 3':}\\
\indent(a) $z_{i,1},\cdots,z_{i,p}$ are i.i.d. with $\text{E}(|z_{i,j}|^{4})<\infty$ for all $j=1,\cdots,p$.\\
\indent(b) $\mathbf{x}_i=(\mathbf{u}_i,\mathbf{v}_i)$ is jointly Gaussian.\\
\indent(c) $\bm{\Lambda_u}$ is deterministic positive definite such that $d_{p'}=\lambda_{\min}(\bm{\Lambda_u})\geq c>0$.

\begin{proposition}[Asymptotic ridgeless prediction risk under general covariance ($\omega<1$)]
	\label{pp:ridgeless_1}
	
	Assume model~(\ref{def:model}) and Condition 3'. As
	{
	\[
	\omega_n=\frac{p'}{n}\rightarrow\omega\in[0,1),
	\]
    }
	the risk of the ridgeless estimator in (\ref{def:ridgeless_FNC}) almost surely satisfies
	\[
	R_{\mathbf U}(\hat{\bm{\psi}};\bm{\psi},\bm{\theta})
	\rightarrow
	\left(\sigma^2+\bm{\theta}^T\bm{\Lambda_{v|u}}\bm{\theta}\right)
	\frac{\omega}{1-\omega}
	+
	\bm{\theta}^T\bm{\Lambda_{v|u}}\bm{\theta}.
	\]
\end{proposition}

\begin{proposition}[Asymptotic ridgeless prediction risk under general covariance ($\omega>1$)]
	\label{pp:ridgeless_2}
	Assume model (\ref{def:model}), Condition 1 and Condition 2' (a)--(b), $|1-(p'/n)|\geq1/M$, $\|\bm{\Lambda_u}\|_{op}\leq M$, $\lambda_{\min}(\bm{\Lambda_u})>1/M$, and $\int d^{-1}d\widehat{H}_n(d;\bm{\Lambda_u})<M$. Further, assume that
	$\widehat H_n(\cdot;\bm{\Lambda_u})
	\Rightarrow
	H(\cdot;\bm{\Lambda_u})$ and $
	\widehat G_n\!\left(
	\cdot;
	\bm{\Lambda_u},
	\bm{\psi}
	+\bm{\Lambda_u}^{-1}\bm{\Lambda_{uv}}\bm{\theta}
	\right)
	\Rightarrow
	G\!\left(
	\cdot;
	\bm{\Lambda_u},
	\bm{\psi}
	+\bm{\Lambda_u}^{-1}\bm{\Lambda_{uv}}\bm{\theta}
	\right)$. 
	As
	{
	\[
	\omega_n=\frac{p'}{n}\rightarrow\omega\in(1,+\infty),
	\]
    }
	the risk of the ridgeless estimator in (\ref{def:ridgeless_FNC}) almost surely satisfies
	\begin{align*}
		R_{\mathbf U}(\hat{\bm{\psi}};\bm{\psi},\bm{\theta})
		\rightarrow\;&
		\|
		\bm{\psi}
		+
		\bm{\Lambda_u}^{-1}
		\bm{\Lambda_{uv}}
		\bm{\theta}
		\|_2^2
		\,
		\mathcal B_1
		\!\left(
		H,G,\omega,
		\bm{\psi}
		+\bm{\Lambda_u}^{-1}\bm{\Lambda_{uv}}\bm{\theta},
		\bm{\Lambda_u}
		\right)
		\\
		&
		+
		\mathcal V
		\!\left(
		H,\omega,
		\sigma^2
		+
		\bm{\theta}^T
		\bm{\Lambda_{v|u}}
		\bm{\theta},
		\bm{\Lambda_u}
		\right)
		+
		\bm{\theta}^T
		\bm{\Lambda_{v|u}}
		\bm{\theta}.
	\end{align*}
	with $\mathcal{B}_1(H,G,\omega,\bm{\psi}\nonumber+\bm{\Lambda_u}^{-1}\bm{\Lambda_{uv}}\bm{\theta},\bm{\Lambda_u}), \mathcal{V}(H,\omega,\sigma^2+\bm{\theta}^T\bm{\Lambda_{v|u}}\bm{\theta},\bm{\Lambda_u})>0$ strictly.
\end{proposition}

\section{Proof of the propositions in Appendix \ref{appendix:risk}}

\subsection{Proof of Proposition~\ref{lemma:risk_FNC_gaussian}}

Under joint Gaussianity,
\[
\mathbf v_i\mid \mathbf u_i
\sim
N\!\left(
\bm{\Lambda_{vu}}\bm{\Lambda_u}^{-1}\mathbf u_i,
\bm{\Lambda_{v|u}}
\right),
\qquad i=0,\ldots,n,
\]
where
\[
\bm{\Lambda_{v|u}}
=
\bm{\Lambda_v}
-
\bm{\Lambda_{vu}}\bm{\Lambda_u}^{-1}\bm{\Lambda_{uv}}.
\]
Hence we may write
\[
\mathbf v_i
=
\bm{\Lambda_{vu}}\bm{\Lambda_u}^{-1}\mathbf u_i
+
\mathbf e_i,
\]
where
\[
\mathbf e_i\sim N(\mathbf 0,\bm{\Lambda_{v|u}})
\]
and $\mathbf e_i$ is independent of $\mathbf u_i$.

Substituting this representation into the target model gives
\begin{align*}
	y_i
	&=
	\mathbf u_i^T\bm\psi
	+
	\mathbf v_i^T\bm\theta
	+
	\xi_i\\
	&=
	\mathbf u_i^T
	\left(
	\bm\psi+
	\bm{\Lambda_u}^{-1}\bm{\Lambda_{uv}}\bm\theta
	\right)
	+
	\mathbf e_i^T\bm\theta
	+
	\xi_i.
\end{align*}
Define
\[
\bm\psi^*
=
\bm\psi+
\bm{\Lambda_u}^{-1}\bm{\Lambda_{uv}}\bm\theta
\]
and
\[
\xi_i^*
=
\mathbf e_i^T\bm\theta+\xi_i.
\]
Then the model induced by conditioning on the retained predictors is
\[
y_i=\mathbf u_i^T\bm\psi^*+\xi_i^*,
\]
where $\xi_i^*$ is independent of $\mathbf u_i$ and
\[
\mathrm{Var}(\xi_i^*)
=
\sigma^2+
\bm\theta^T\bm{\Lambda_{v|u}}\bm\theta.
\]
Therefore,
\[
\mathrm E(y_i\mid\mathbf u_i)
=
\mathbf u_i^T\bm\psi^*,
\]
and the well-specified component of the prediction risk can be written as
\[
R_{\mathbf U}^*(\hat{\bm\psi};\bm\psi,\bm\theta)
=
R_{\mathbf U}
\left(
\hat{\bm\psi};
\bm\psi^*,\bm 0
\right),
\]
where the latter risk is evaluated under the induced reduced model with
effective error variance
\[
\sigma_*^2
=
\sigma^2+
\bm\theta^T\bm{\Lambda_{v|u}}\bm\theta.
\]

It remains to evaluate the misspecification component. Since
\begin{align*}
	\mathrm E(y_0\mid\mathbf u_0)
	-
	\mathrm E(y_0\mid\mathbf u_0,\mathbf v_0)
	&=
	\mathbf u_0^T\bm\psi^*
	-
	\left(
	\mathbf u_0^T\bm\psi+\mathbf v_0^T\bm\theta
	\right)\\
	&=
	-\mathbf e_0^T\bm\theta,
\end{align*}
we have
\[
M(\bm\psi,\bm\theta)
=
\mathrm E\left[
(\mathbf e_0^T\bm\theta)^2
\right]
=
\bm\theta^T\bm{\Lambda_{v|u}}\bm\theta.
\]
Combining this with the risk decomposition in~(\ref{risk_FNC_comp}) yields
\[
R_{\mathbf U}(\hat{\bm\psi};\bm\psi,\bm\theta)
=
R_{\mathbf U}
\left(
\hat{\bm\psi};
\bm\psi+\bm{\Lambda_u}^{-1}\bm{\Lambda_{uv}}\bm\theta,
\bm 0
\right)
+
\bm\theta^T\bm{\Lambda_{v|u}}\bm\theta,
\]
which proves the result.
\qed

\subsection{Proof of Proposition~\ref{pp:ridge}}

By Proposition~\ref{lemma:risk_FNC_gaussian}, the prediction risk after feature extraction admits the decomposition
\[
R_{\mathbf U}(\hat{\bm\psi}_\lambda;\bm\psi,\bm\theta)
=
R_{\mathbf U}(\hat{\bm\psi}_\lambda;\bm\psi^*,\bm 0)
+
\bm\theta^T\bm{\Lambda_{v|u}}\bm\theta,
\]
where $R_{\mathbf U}(\hat{\bm\psi}_\lambda;\bm\psi^*,\bm 0)$
is the prediction risk under the induced reduced model, with effective coefficient vector
\[
\bm\psi^*
=
\bm\psi+\bm{\Lambda_u}^{-1}\bm{\Lambda_{uv}}\bm\theta
\]
and effective error variance
\[
\sigma_*^2
=
\sigma^2+\bm\theta^T\bm{\Lambda_{v|u}}\bm\theta.
\]
Applying Lemma~\ref{lemma:ridge_full} to this induced reduced model with the substitutions
\[
\mathbf X\mapsto\mathbf U,\qquad
\bm\beta\mapsto\bm\psi^*,\qquad
\sigma^2\mapsto\sigma_*^2,
\]
and then adding the misspecification bias
\[
\bm\theta^T\bm{\Lambda_{v|u}}\bm\theta
\]
yields the asymptotic out-of-sample prediction risk stated in Proposition~\ref{pp:ridge}.
\qed

\subsection{Proof of Proposition~\ref{pp:ridgeless_1}}

By the same risk decomposition as in Proposition~\ref{lemma:risk_FNC_gaussian},
when $p'<n$, applying Lemma~\ref{lemma:ridgeless_full_1} to the induced reduced model with
\[
\mathbf X\mapsto\mathbf U,\qquad
\bm\beta\mapsto\bm\psi^*,\qquad
\sigma^2\mapsto\sigma_*^2,
\]
and adding the misspecification bias
$\bm\theta^T\bm{\Lambda_{v|u}}\bm\theta$
yields Proposition~\ref{pp:ridgeless_1}.
\qed

\subsection{Proof of Proposition~\ref{pp:ridgeless_2}}

By the same risk decomposition as in Proposition~\ref{lemma:risk_FNC_gaussian}, when $p'>n$, applying
Lemma~\ref{lemma:ridgeless_full_2} to the induced reduced model with
\[
\mathbf X\mapsto\mathbf U,\qquad
\bm\beta\mapsto\bm\psi^*,\qquad
\sigma^2\mapsto\sigma_*^2,
\]
and then adding the misspecification bias
$\bm\theta^T\bm{\Lambda_{v|u}}\bm\theta$
yields Proposition~\ref{pp:ridgeless_2}.
\qed

\section{Proof of the results in Section \ref{sec:general_theory}}

\subsection{Proof of Proposition~\ref{pp:ridge_ind}}

Under independent target predictors, $\bm\Lambda=\mathbf I$, so
$\bm{\Lambda_{uv}}=\mathbf 0$ and $\bm{\Lambda_{v|u}}=\mathbf I$. By
Proposition~\ref{lemma:risk_FNC_gaussian},
\[
R_{\mathbf U}(\hat{\bm\psi}_\lambda;\bm\psi,\bm\theta)
=
R_{\mathbf U}(\hat{\bm\psi}_\lambda;\bm\psi^*,\bm0)
+
\|\bm\theta\|_2^2.
\]
By the definition of the target signal retention rate,
\[
\|\bm\psi\|_2^2=r^2\kappa,
\qquad
\|\bm\theta\|_2^2=r^2(1-\kappa).
\]
Hence the induced reduced model has signal strength $r^2\kappa$, effective
error variance
\[
\sigma_*^2=\sigma^2+r^2(1-\kappa),
\]
and misspecification bias $r^2(1-\kappa)$.

For Case 2, where {$p'/n\to\omega\in(0,+\infty)$}, applying
Lemma~\ref{lemma:ridge_ind} to the induced reduced model with
\[
r^2\mapsto r^2\kappa,\qquad
\sigma^2\mapsto\sigma^2+r^2(1-\kappa),\qquad
\omega_0\mapsto\omega,
\]
and then adding the misspecification bias $r^2(1-\kappa)$ yields the
asymptotic prediction risk stated in Case 2.

For Case 1, where $p'/n\to0$, the prediction risk is bounded below by the
misspecification bias:
\[
R_{\mathbf U}(\hat{\bm\psi}_\lambda;\bm\psi,\bm\theta)
\geq r^2(1-\kappa).
\]
On the other hand, the
out-of-sample prediction risk of OLS for the induced reduced model satisfies
\[
R_{\mathbf U}(\hat{\bm\psi}_{0};\bm\psi^*,\bm0)\to0
\qquad\text{as }p'/n\to0,
\]
which is also a special case of Lemma \ref{lemma:ridgeless_ind} when $\omega=0$.
Therefore,
\[
R_{\mathbf U}(\hat{\bm\psi}_{0};\bm\psi,\bm\theta)
\to r^2(1-\kappa),
\]
which attains the lower bound. Thus, OLS ($\lambda=0$) minimizes the
limiting prediction risk in Case 1.
\qed

\subsection{Proof of Theorem~\ref{thm:ridge}}

Let
\[
R_\infty(\kappa,\omega)
\]
denote the asymptotic prediction risk of optimally tuned ridge regression
after feature extraction, as given in Proposition~\ref{pp:ridge_ind}.
We first establish that $R_\infty(\kappa,\omega)$ is decreasing in the
target signal retention rate $\kappa$ and increasing in the reduced model
dimension ratio $\omega$.

\paragraph{Monotonicity in $\omega$.}
{When $\omega>0$, b}y Proposition~\ref{pp:ridge_ind},
\begin{align}
	R_\infty(\kappa,\omega)
	={}&r^2(1-\kappa)
	+\frac{r^2\kappa}{2}
	\left[
	\sqrt{
		\left\{
		\frac{1}{\omega}-1+
		\frac{\sigma^2+r^2(1-\kappa)}{r^2\kappa}
		\right\}^2
		+
		\frac{4\{\sigma^2+r^2(1-\kappa)\}}{r^2\kappa}
	}
	\right. \notag\\
	&\left.
	-
	\left\{
	\frac{1}{\omega}-1+
	\frac{\sigma^2+r^2(1-\kappa)}{r^2\kappa}
	\right\}
	\right].
	\label{eq:ridge-risk-monotone}
\end{align}
For fixed $\kappa$, let
\[
g(t)=\sqrt{(t-a)^2+b}-(t-a),
\]
where
\[
a=1-\frac{\sigma^2+r^2(1-\kappa)}{r^2\kappa},
\qquad
b=\frac{4\{\sigma^2+r^2(1-\kappa)\}}{r^2\kappa}>0.
\]
Since
\[
g'(t)
=
\frac{t-a}{\sqrt{(t-a)^2+b}}-1<0,
\]
$g(t)$ is decreasing in $t$. Taking $t=1/\omega$ therefore shows that
$R_\infty(\kappa,\omega)$ is increasing in $\omega$. 

When $\omega=0$, by Proposition~\ref{pp:ridge_ind}, $R_\infty(\kappa,0)=r^2(1-\kappa)$. Using algebraic operations, we can verify that $R_\infty(\kappa,\omega)>R_\infty(\kappa,0)$ for all $\omega>0$.

\paragraph{Monotonicity in $\kappa$.}
{When $\omega>0$, a}n equivalent representation of the limiting risk is
\begin{align}
	R_\infty(\kappa,\omega)
	=
	r^2
	+
	\frac{r^2\kappa}{2}
	\left[
	\sqrt{
		\left\{
		\frac{1}{\omega}+1+
		\frac{\sigma^2+r^2(1-\kappa)}{r^2\kappa}
		\right\}^2
		-\frac{4}{\omega}
	}
	-
	\left\{
	\frac{1}{\omega}+1+
	\frac{\sigma^2+r^2(1-\kappa)}{r^2\kappa}
	\right\}
	\right].
	\label{eq:ridge-risk-kappa}
\end{align}
Let
\[
\lambda
=
\frac{\sigma^2+r^2(1-\kappa)}{r^2\kappa}
=
\frac{\sigma^2+r^2}{r^2\kappa}-1.
\]
Then
\[
r^2\kappa=\frac{\sigma^2+r^2}{1+\lambda},
\]
and hence
\begin{align}
	R_\infty(\kappa,\omega)
	&=
	r^2-
	\frac{2(\sigma^2+r^2)}
	{\omega(1+\lambda)
		\left[
		\sqrt{
			\left(\frac{1}{\omega}+1+\lambda\right)^2-\frac{4}{\omega}
		}
		+
		\left(\frac{1}{\omega}+1+\lambda\right)
		\right]}.
	\label{eq:ridge-risk-lambda}
\end{align}
The denominator of the second term in
\eqref{eq:ridge-risk-lambda} is increasing in $\lambda$, so the limiting
risk is increasing in $\lambda$. Since $\lambda$ is decreasing in $\kappa$,
$R_\infty(\kappa,\omega)$ is decreasing in $\kappa$. 

{When $\omega=0$, by Proposition~\ref{pp:ridge_ind}, $R_\infty(\kappa,0)=r^2(1-\kappa)$, which is decreasing in $\kappa$.}

\paragraph{Comparison with the full model.}
We now compare $R_\infty(\kappa,\omega)$ with the asymptotic prediction
risk of optimally tuned ridge regression fitted to the full target model,
given in Lemma~\ref{lemma:ridge_ind}. 

{
When $\omega=0$, the asymptotic prediction risk of optimally tuned ridge regression after feature extraction is $R_\infty(\kappa,0)=r^2(1-\kappa)$ followed by Proposition~\ref{pp:ridge_ind}, while the asymptotic prediction risk of the full-model ridge estimator is
\[
R_\infty(1,\omega_0)=\dfrac{r^2}{2}\left\{\sqrt{\left(\dfrac{1}{\omega_0}-1+\dfrac{\sigma^2}{r^2}\right)^2+\dfrac{4\sigma^2}{r^2}}-\left(\dfrac{1}{\omega_0}-1+\dfrac{\sigma^2}{r^2}\right)\right\}
\]
followed by Lemma~\ref{lemma:ridge_ind}. Then, the result holds when $R_\infty(1,\omega_0)>R_\infty(\kappa,0)$, which gives
\[
\kappa>1-\dfrac{1}{2}\left\{\sqrt{\left(\dfrac{1}{\omega_0}-1+\dfrac{1}{\text{SNR}}\right)^2+\dfrac{4}{\text{SNR}}}-\left(\dfrac{1}{\omega_0}-1+\dfrac{1}{\text{SNR}}\right)\right\},
\]
where SNR$=r^2/\sigma^2$.

When $\omega>0$, the asymptotic prediction risk of optimally tuned ridge regression after feature extraction can be represented as $R_\infty(\kappa,\omega)$ as in (\ref{eq:ridge-risk-kappa}) followed by Proposition~\ref{pp:ridge_ind}, while the asymptotic prediction risk of the full-model ridge estimator can be represented as
\[
R_\infty(1,\omega_0)=r^2+\dfrac{r^2}{2}\left\{\sqrt{\left(\dfrac{1}{\omega_0}+1+\dfrac{\sigma^2}{r^2}\right)^2-\dfrac{4}{\omega_0}}-\left(\dfrac{1}{\omega_0}+1+\dfrac{\sigma^2}{r^2}\right)\right\}
\]
followed by Lemma~\ref{lemma:ridge_ind}. Then, the result holds when $R_\infty(\kappa,\omega)<R_\infty(1,\omega_0)$. On the one hand, note that as $\omega\to\infty$, we have $R_\infty(\kappa,\omega)\to r^2$. Since $R_\infty(\kappa,\omega)$ is increasing in $\omega$ and $\omega<\omega_0<\infty$, we have $R_\infty(1,\omega)<R_\infty(1,\omega_0)<r^2$. On the other hand, note that as $\kappa\to0$, we have $R_\infty(\kappa,\omega)\to r^2>R_\infty(1,\omega_0)$, and when $\kappa=1$, we have $R_\infty(1,\omega)<R_\infty(1,\omega_0)$. Furthermore, since $R_\infty(\kappa,\omega)$ is decreasing in $\kappa$, there exists a unique solution $\kappa_0\in(0,1)$ such that $R_\infty(\kappa_0,\omega)=R_\infty(1,\omega_0)$, and $R_\infty(\kappa,\omega)<R_\infty(1,\omega_0)$ when $\kappa>\kappa_0$. Since 
\[
R_\infty(\kappa_0,\omega)=r^2+\dfrac{r^2\kappa_0}{2}\left[\sqrt{\left\{\dfrac{1}{\omega}+1+\dfrac{\sigma^2+r^2(1-\kappa_0)}{r^2\kappa_0}\right\}^2-\dfrac{4}{\omega_0}}-\left\{\dfrac{1}{\omega}+1+\dfrac{\sigma^2+r^2(1-\kappa_0)}{r^2\kappa_0}\right\}\right],
\]
$R_\infty(\kappa_0,\omega)=R_\infty(1,\omega_0)$ is equivalent to
\footnotesize
\[
\left(\frac{1}{\omega_0} + 1 + \frac{1}{\text{SNR}}\right)
- \sqrt{\left(\frac{1}{\omega_0}+1+\frac{1}{\text{SNR}}\right)^2 - \tfrac{4}{\omega_0}}
\;=\; 
\kappa_0 \left\{
\left(\frac{1}{\omega} + \frac{1}{\kappa_0} + \frac{1}{\kappa_0 \,\text{SNR}}\right) 
- \sqrt{\left(\frac{1}{\omega} + \frac{1}{\kappa_0} + \frac{1}{\kappa_0 \,\text{SNR}}\right)^2 - \tfrac{4}{\omega}}
\right\},
\]
\normalsize
where SNR$=r^2/\sigma^2$.
}

These yield the prediction improvement conditions stated in
Theorem~\ref{thm:ridge}.
\qed

\subsection{Proof of Proposition \ref{pp:ridgeless_ind}}

The result follows directly from Theorem 4 in \cite{hastie2022surprises}.

\subsection{Proof of Theorem \ref{thm:ridgeless}}

The result follows by comparing the results in Proposition \ref{pp:ridgeless_ind} with those in Lemma \ref{lemma:ridgeless_ind}.

\section{Proofs of results in Section \ref{sec:source}}\label{proof:source}

For notation simplicity, throughout the proof for results in Section \ref{sec:source}, let $I_0$ and $I_1$ denote the sets of noise and signal features in the source domain, respectively, let $s=|I_1|$, and let $\pi=s/m$. 

The notation ``$C$" is used to represent a generic constant, the value of which may vary depending on the context.

The lowercase letters $z_i$, $z_i^*$, and $\hat{z}_i^*$ used in this section  denote random variables, provided there is no ambiguity in meaning.

\subsection{Proof of Theorem \ref{thm:adj_fnp_hat}}

Define
\begin{equation}\label{def:mu_min}
	\mu_{\min}=\min\{\underline{\mu}_1,\underline{\mu}_2\},
\end{equation}
where
\[
\underline{\mu}_1=\sqrt{2\gamma\log m}
\quad\text{and}\quad
\underline{\mu}_2
=
\sqrt{(4\gamma-2\tilde{\eta})_+\log m+4\log\log m}.
\]
Then condition (\ref{condition:adj_fnp_hat}) implies
\[
a_{\min}\mu-\mu_{\min}\to\infty.
\]

Let
\begin{equation}\label{mu_star}
	\mu_*
	=\left\lceil
	\mu_{\min}
	+
	\frac{1}{2}\left(\min\{a_{\min}\mu,~\sqrt{4\log m}\}-\mu_{\min}\right)
	\right\rceil,
\end{equation}
where $\lceil\cdot\rceil$ denotes the ceiling function. Note that $\mu_*\in\mathbb{T}$. Then, by condition (\ref{condition:adj_fnp_hat}),
\begin{equation}\label{2.8}
	\mu_*-\mu_{\min}\to\infty
\end{equation}
and
\begin{equation}\label{2.9}
	a_{\min}\mu-\mu_*\to\infty.
\end{equation}

We first establish the following lemma, which shows that the FNP
estimator constructed from the second source subsample approximates the
true FNP of the decision rule applied to the first source subsample.
Its proof is provided in Section~\ref{proof:fnp_approx}.

\begin{lemma}\label{lemma:fnp_approx}
	Under the setting and conditions of
	Theorem~\ref{thm:adj_fnp_hat}, let $t\in\mathbb{T}$ be a possibly random threshold satisfying
	\[
	\mathrm{P}(t\geq\mu_*)\to1,
	\]
	where $\mu_*$ is defined in (\ref{mu_star}). Then
	{
	\begin{equation}\label{eq:1}
		\left|
		\widehat{\mathrm{FNP}}_{\mathcal{G}(\hat{\mathbf z}^{*},t)}
		-
		\mathrm{FNP}_{\mathcal{G}(\hat{\mathbf z}^{*},t)}
		\right|
		=o_p(1).
	\end{equation}
    }
\end{lemma}

The next lemma provides a result on the estimation of the principal
factors. Its proof is presented in Section~\ref{proof:hatW}.

\begin{lemma}\label{lemma:hatW}
	Under the setting and conditions of
	Theorem~\ref{thm:adj_fnp_hat}, we have
	\[
	\max_{1\leq j\leq m}
	\left|
	a_j\mathbf b_j^T
	(\widehat{\mathbf w}-\mathbf w)
	\right|
	=
	O_p\left(
	\frac{m^{-(\tilde{\eta}-\gamma)_+}}{\sqrt{\log m}}
	\right)
	=o_p(1).
	\]
\end{lemma}

Equipped with the above lemmas, we now proceed with the remainder of
the proof. 

We first show that the FNP of the decision rule at the fixed threshold $\mu_*$ is asymptotically negligible. 
Define the oracle statistics with known principle factors as 
\[
z_i^*=a_i\left(z_i-\mathbf{b}_i^T\mathbf{w}\right),
\qquad i=1,\ldots,m.
\]
Under model (\ref{def:model_fnc}), after dependence adjustment,
\[
\mathbf{z}^*=(z_1^*,\ldots,z_m^*)^T
\sim
N\left(
(a_1\mu_1,\ldots,a_m\mu_m)^T,
\tilde{\bm{\Sigma}}
\right).
\]
In particular, $z_i^*\sim N(0,1)$ for $i\in I_0$.

For any
fixed constant $a>0$, Markov's inequality gives
\begin{eqnarray}\label{2.7}
	&&
	\mathrm{P}\left(
	\mathrm{FNP}_{\mathcal{G}(\hat{\mathbf z}^{*} ,\mu_*)}>a
	\right)
	\nonumber\\
	&=&
	\mathrm{P}\left(
	s^{-1}\sum_{i\in I_1}
	\mathbb{I}\{\hat z_i^{*} \leq\mu_*\}>a
	\right)
	\nonumber\\
	&\leq&
	\frac{1}{as}\sum_{i\in I_1}
	\mathrm{P}\left(\hat z_i^{*} \leq\mu_*\right)
	\nonumber\\
	&=&
	\frac{1}{as}\sum_{i\in I_1}
	\mathrm{P}\left(
	z_i^{*} 
	\leq
	\mu_*
	+
	a_i\mathbf b_i^T
	(\widehat{\mathbf w}-\mathbf w)
	\right)
	\nonumber\\
	&\leq&
	\frac{1}{a}\max_{i\in I_1}
	\mathrm{P}\left(
	N(0,1)
	\leq
	\mu_*
	+
	a_i\mathbf b_i^T
	(\widehat{\mathbf w}-\mathbf w)
	-a_i\mu_i
	\right)
	\nonumber\\
	&\leq&
	\frac{1}{a}
	\mathrm{P}\left(
	N(0,1)
	\leq
	\mu_*+C-a_{\min}\mu
	\right)
	+o(1)
	\nonumber\\
	&=&o(1),
\end{eqnarray}
where the last two steps follow from Lemma~\ref{lemma:hatW} and
(\ref{2.9}), respectively. Therefore,
\begin{equation}\label{eq:fnp_mu_star}
	\mathrm{FNP}_{\mathcal{G}(\hat{\mathbf z}^{*} ,\mu_*)}
	=o_p(1).
\end{equation}

Applying Lemma~\ref{lemma:fnp_approx} at the fixed threshold $\mu_*$,
together with (\ref{eq:fnp_mu_star}), gives
\[
\widehat{\mathrm{FNP}}_{\mathcal{G}(\hat{\mathbf z}^{*} ,\mu_*)} =o_p(1).
\]
Since $\epsilon>0$ is fixed,
\[
\mathrm{P}\left(
\widehat{\mathrm{FNP}}_{\mathcal{G}(\hat{\mathbf z}^{*} ,\mu_*)}<\epsilon
\right)\to1.
\]
By the construction of $\hat t$ as the largest threshold controlling $\widehat{\mathrm{FNP}}$ at $\epsilon$, we have
\begin{equation}\label{eq:hatT}
\mathrm{P}(\hat t\geq\mu_*)\to1.
\end{equation}

Applying Lemma~\ref{lemma:fnp_approx} at $t=\hat t$ gives 
\[
\left|
\widehat{\mathrm{FNP}}_{\mathcal{G}(\hat{\mathbf z}^{*} ,\hat t)}
-
\mathrm{FNP}_{\mathcal{G}(\hat{\mathbf z}^{*} ,\hat t)}
\right|
=o_p(1).
\]
By the construction of $\hat t$,
it follows that
\[
\widehat{\mathrm{FNP}}_{\mathcal{G}(\hat{\mathbf z}^{*} ,\hat t)} \leq
\epsilon+o_p(1)
\]
and, therefore,
\[
\mathrm{FNP}_{\mathcal{G}(\hat{\mathbf z}^{*} ,\hat t)}
\leq
\epsilon+o_p(1),
\]
which establishes (\ref{thm:adj_FNP_hat_1}).

Finally, consider any threshold $\tilde t\in\mathbb{T}$ such that $\tilde t>\hat t$. By the construction of $\hat t$,
it follows
\[
\widehat{\mathrm{FNP}}_{\mathcal{G}(\hat{\mathbf z}^{*} ,\tilde t)} \ge
\epsilon - o_p(1)
\]
Moreover, (\ref{eq:hatT}) and $\tilde t>\hat t$ imply
\[
\mathrm{P}(\tilde t\geq\mu_*)\to1.
\]
Applying Lemma~\ref{lemma:fnp_approx} at $t=\tilde t$ therefore gives
\[
\left|
\widehat{\mathrm{FNP}}_{\mathcal{G}(\hat{\mathbf z}^{*} ,\tilde t)}
-
\mathrm{FNP}_{\mathcal{G}(\hat{\mathbf z}^{*} ,\tilde t)}
\right|
=o_p(1).
\]
Consequently,
\[
\mathrm{FNP}_{\mathcal{G}(\hat{\mathbf z}^{*} ,\tilde t)}
\geq
\epsilon-o_p(1),
\]
which establishes (\ref{thm:adj_FNP_hat_2}).

\subsection{Proof of Lemma \ref{lemma:fnp_approx}}
\label{proof:fnp_approx}

The following lemma on signal proportion estimation will be useful.
Let $\hat{\pi}$ denote the signal proportion
estimator constructed from the dependence-adjusted statistics. The result follows directly from Theorem 4.1
of \cite{bai2025enhancing}, and its proof is therefore omitted.

\begin{lemma}\label{lemma:proportion}
	Under the setting and conditions of
	Theorem~\ref{thm:adj_fnp_hat}, we have
	\[
	\mathrm{P}\left(
	(1-\delta)\pi
	<
	\hat{\pi}
	<
	\pi
	\right)\to1
	\]
	for any constant $\delta>0$.
\end{lemma}

Let
\[
\hat s=m\hat{\pi}.
\]
Lemma~\ref{lemma:proportion} implies
\begin{equation}\label{eq:s_consistency}
	\frac{\hat s}{s}\xrightarrow{p}1.
\end{equation}

For notational simplicity, define
\[
R_1(t)
=
\sum_{i\in I_1}
\mathbb{I}\{\hat z_i^{*}>t\},
\qquad
R_0 (t)
=
\sum_{i\in I_0}
\mathbb{I}\{\hat z_i^{*}>t\}.
\]
Then
\[
\mathrm{FNP}_{\mathcal{G}(\hat{\mathbf z}^{*},t)}
=
1-\frac{R_1 (t)}{s}.
\]

Define
\[
B (t)
=
1-
\frac{R_1 (t)+R_0 (t)}{\hat s}
+
\frac{(m-\hat s)\bar\Phi(t)}{\hat s},
\]
so that
\[
\widehat{\mathrm{FNP}}_{\mathcal{G}(\hat{\mathbf z}^{*},t)}
=
\max\{B (t),0\}.
\]

We next use the following null-count approximation result, whose proof
is provided in Section~\ref{proof:null_approx}.

\begin{lemma}\label{lemma:null_approx}
	Under the setting and conditions of
	Theorem~\ref{thm:adj_fnp_hat}, for any possibly random threshold $t\in\mathbb{T}$ satisfying
	\[
	\mathrm{P}(t\geq\mu_*)\to1,
	\]
	we have
	\begin{equation}\label{eq:null_approx}
		\frac{1}{s}
		\left|
		R_0 (t)-(m-s)\bar{\Phi}(t)
		\right|
		=o_p(1).
	\end{equation}
\end{lemma}

Suppose first that $B (t)\geq0$. Then
\begin{eqnarray}
	&&
	\left|
	\widehat{\mathrm{FNP}}_{\mathcal{G}(\hat{\mathbf z}^{*},t)}
	-
	\mathrm{FNP}_{\mathcal{G}(\hat{\mathbf z}^{*},t)}
	\right|
	\nonumber\\
	&=&
	\left|
	R_1 (t)
	\left(\frac{1}{s}-\frac{1}{\hat s}\right)
	-
	\frac{
		R_0 (t)-(m-s)\bar\Phi(t)
	}{\hat s}
	+
	\frac{(s-\hat s)\bar\Phi(t)}{\hat s}
	\right|
	\nonumber\\
	&\leq&
	\frac{R_1 (t)|\hat s-s|}{s\hat s}
	+
	\frac{1}{\hat s}
	\left|
	R_0 (t)-(m-s)\bar\Phi(t)
	\right|
	+
	\frac{|\hat s-s|}{\hat s}\bar\Phi(t)
	\nonumber\\
	&\leq&
	\frac{|\hat s-s|}{\hat s}
	+
	\frac{s}{\hat s}
	\frac{1}{s}
	\left|
	R_0 (t)-(m-s)\bar\Phi(t)
	\right|
	+
	\frac{|\hat s-s|}{\hat s}.
	\label{eq:B_positive}
\end{eqnarray}
By (\ref{eq:s_consistency}) and (\ref{eq:null_approx}), the
right-hand side of (\ref{eq:B_positive}) is $o_p(1)$.

Next, suppose that $B (t)<0$. Since
$\widehat{\mathrm{FNP}}_{\mathcal{G}(\hat{\mathbf z}^{*},t)}=0$,
\[
\left|
\widehat{\mathrm{FNP}}_{\mathcal{G}(\hat{\mathbf z}^{*},t)}
-
\mathrm{FNP}_{\mathcal{G}(\hat{\mathbf z}^{*},t)}
\right|
=
\mathrm{FNP}_{\mathcal{G}(\hat{\mathbf z}^{*},t)}.
\]
Moreover, $B (t)<0$ implies
\[
1-\frac{R_1 (t)}{\hat s}
<
\frac{
	R_0 (t)-(m-\hat s)\bar\Phi(t)
}{\hat s}.
\]
Therefore,
\begin{eqnarray*}
	\mathrm{FNP}_{\mathcal{G}(\hat{\mathbf z}^{*},t)}
	&=&
	1-\frac{R_1 (t)}{s}
	\\
	&=&
	1-\frac{R_1 (t)}{\hat s}
	+
	R_1 (t)
	\left(\frac{1}{\hat s}-\frac{1}{s}\right)
	\\
	&\leq&
	\frac{1}{\hat s}
	\left|
	R_0 (t)-(m-s)\bar\Phi(t)
	\right|
	+
	\frac{|\hat s-s|}{\hat s}\bar\Phi(t)
	+
	\frac{R_1 (t)|\hat s-s|}{s\hat s}
	\\
	&\leq&
	\frac{s}{\hat s}
	\frac{1}{s}
	\left|
	R_0 (t)-(m-s)\bar\Phi(t)
	\right|
	+
	2\frac{|\hat s-s|}{\hat s}
	\\
	&=&o_p(1),
\end{eqnarray*}
where the last equality follows from
(\ref{eq:s_consistency}) and (\ref{eq:null_approx}).

Combining the two cases yields
\begin{equation}\label{eq:fnp_within_sample}
	\left|
	\widehat{\mathrm{FNP}}_{\mathcal{G}(\hat{\mathbf z}^{*},t)}
	-
	\mathrm{FNP}_{\mathcal{G}(\hat{\mathbf z}^{*},t)}
	\right|
	=o_p(1).
\end{equation}

\subsection{Proof of Lemma \ref{lemma:hatW}} \label{proof:hatW}

By Cauchy-Schwartz inequality and the fact that $\sum_{h=1}^{k} b_{ih}^2 \le 1$ for $i=1, \ldots, m$,
\begin{equation} \label{2.3}
	|\mathbf{b}_i^T(\widehat{\mathbf{w}} - \mathbf{w})| \le \sqrt{\sum_{h=1}^{k} b_{ih}^2} \sqrt{\sum_{h=1}^k |\hat w_h - w_h|^2} \le \|\widehat{\mathbf{w}} - \mathbf{w}\|_2
\end{equation}
almost surely. Moreover, it follows directly from Lemma 4.1 of \cite{bai2025enhancing} that 
{
\[
\|\widehat{\mathbf{w}}-\mathbf{w}\|_2 = O_p\left(\sqrt{k/m}\right). 
\]
}
Therefore, 
\[
\left|a_i\mathbf{b}_i^T(\widehat{\mathbf{w}}-\mathbf{w})\right|
=O_p\left(a_i\sqrt{k/m}\right) = O_p\left(a_{\max}\sqrt{k/m}\right).
\]
By condition (C1), the result follows.

\subsection{Proof of Lemma \ref{lemma:null_approx}}
\label{proof:null_approx}

Firstly, we have for any fixed $a>0$,
\begin{equation}\label{1:mu2}
	\begin{split}
		&\mathrm{P}\left(
		s^{-1}\left|
		R_0^*(t)-(m-s)\bar{\Phi}(t)
		\right|>a
		\right)\\
		&\quad\leq
		\mathrm{P}(t<\mu_*)
		+\mathrm{P}\left(\sup\limits_{u\geq\mu_{*}}
		s^{-1}\left|
		R_0^*(u)-(m-s)\bar{\Phi}(u)
		\right|>a
		\right).
	\end{split}
\end{equation}
Recall that
\[
\mathrm{P}(t\geq\mu_*)\to1,
\]
which implies $\mathrm{P}(t<\mu_*)=o(1)$. 
In order to show
\[
\frac{1}{s}
\left|
R_0^*(t)
-(m-s)\bar{\Phi}(t)
\right|
=o_p(1),
\]
it suffices to establish
\[
\sup\limits_{u\geq\mu_{*}}
s^{-1}\left|
R_0^*(u)-(m-s)\bar{\Phi}(u)
\right| = o_p(1).
\]
Given that $t\in\mathbb{T}$, it suffices to show that
\[
\max\limits_{u\in\mathbb{T},u\geq\mu_{*}}
s^{-1}\left|
R_0^*(u)-(m-s)\bar{\Phi}(u)
\right| = o_p(1).
\]

We first establish the result for the oracle statistics
$\{z_i^*:i\in I_0\}$ with known principal factors. Recall that
$z_i^*=a_i(z_i-\mathbf{b}_i^T\mathbf{w})$, $i=1,\ldots,m$,
and that $z_i^*\sim N(0,1)$ for $i\in I_0$.

Let
\[
R_0^*(u)=\sum_{i\in I_0}\mathbb{I}\{z_i^*>u\}.
\]
Then, for any fixed $u\in\mathbb{T}$,
\[
\mathrm{E}\left(R_0^*(u)\right)
=(m-s)\bar{\Phi}(u).
\]

Recall that
\[
\mu_{\min}=\min\{\underline{\mu}_1,\underline{\mu}_2\},
\]
where
\[
\underline{\mu}_1=\sqrt{2\gamma\log m}
\quad\text{and}\quad
\underline{\mu}_2
=\sqrt{(4\gamma-2\tilde{\eta})_+\log m
	+4\log\log m}.
\]
We consider the two cases corresponding to
$\underline{\mu}_1$ and $\underline{\mu}_2$.

First,
for any fixed constant $a>0$, Markov's
inequality gives
\begin{equation}\label{1.2}
	\begin{split}
		&\mathrm{P}\left(
		s^{-1}R_0^*(\underline{\mu}_1)>a
		\right)\\
		&\qquad\leq
		\frac{1}{as}\mathrm{E}\left(R_0^*(\underline{\mu}_1)\right)\\
		&\qquad=
		\frac{(m-s)\bar{\Phi}(\underline{\mu}_1)}{as}
		\leq
		\frac{1}{a}\pi^{-1}\bar{\Phi}(\underline{\mu}_1).
	\end{split}
\end{equation}
By Mills' ratio,
\begin{equation}\label{1.3}
	\pi^{-1}\bar{\Phi}(\underline{\mu}_1)
	\leq
	\frac{Ce^{-\underline{\mu}_1^2/2}}{\pi \underline{\mu}_1}.
\end{equation}
Since $\underline{\mu}_1=\sqrt{2\gamma\log m}$,
we have
\begin{equation}\label{1.4}
	\pi^{-1}\bar{\Phi}(\underline{\mu}_1)
	\leq
	\frac{Cm^{-\gamma}}{\pi\sqrt{\log m}}
	=
	\frac{C}{\sqrt{\log m}}
	=o(1),
\end{equation}
where we use $\pi\asymp m^{-\gamma}$.

Therefore, since both $s^{-1}R_0^*(u)$ and $s^{-1}(m-s)\bar{\Phi}(u)$ decreases with $u$, we have
\begin{equation}
	\begin{split}
		&\mathrm{P}\left(\sup_{u\geq\underline{\mu}_1}
		s^{-1}\left|
		R_0^*(u)-(m-s)\bar{\Phi}(u)
		\right|>a
		\right)\\
		&\qquad\leq
		\mathrm{P}\left(\sup_{u\geq\underline{\mu}_1}
		s^{-1}R_0^*(u)>a/2
		\right)
		+
		\mathbb{I}\left\{\sup_{u\geq\underline{\mu}_1}
		s^{-1}(m-s)\bar{\Phi}(u)>a/2
		\right\}\\
		&\qquad=\mathrm{P}\left(
		s^{-1}R_0^*(\underline{\mu}_1)>a/2
		\right)
		+
		\mathbb{I}\left\{
		s^{-1}(m-s)\bar{\Phi}(\underline{\mu}_1)>a/2
		\right\}\\
		&\qquad=o(1).\nonumber
	\end{split}
\end{equation}
Consequently, we have
\begin{equation}\label{bound.1}
	\begin{split}
		&\mathrm{P}\left(\max_{u\in\mathbb{T},u\geq\underline{\mu}_1}
		s^{-1}\left|
		R_0^*(u)-(m-s)\bar{\Phi}(u)
		\right|>a
		\right)\\
		&\qquad\leq
		\mathrm{P}\left(\sup_{u\geq\underline{\mu}_1}
		s^{-1}\left|
		R_0^*(u)-(m-s)\bar{\Phi}(u)
		\right|>a
		\right)\\
		&\qquad=o(1).
	\end{split}
\end{equation}

Next, for any fixed $u\geq\underline{\mu}_2$, Chebyshev's inequality gives
\begin{equation}\label{1.6}
	\begin{split}
		&\mathrm{P}\left(
		s^{-1}\left|
		R_0^*(u)-(m-s)\bar{\Phi}(u)
		\right|>a
		\right)\\
		&\qquad\leq
		(as)^{-2}
		\mathrm{Var}\left(R_0^*(u)\right).
	\end{split}
\end{equation}
The following lemma, which is essentially
Lemma A.2 of \cite{jeng2023estimating},
provides a variance bound for the null
exceedance count.

\begin{lemma}\label{lemma:VarFP}
	Let $\tilde{\bm{\Sigma}}_0$ denote the
	correlation matrix of
	$\{z_i^*:i\in I_0\}$. Then, for some
	constant $C>0$ and any fixed threshold $u$,
	\[
	\mathrm{Var}\left(
	\sum_{i\in I_0}\mathbb{I}\{z_i^*>u\}
	\right)
	\leq
	Ce^{-u^2/2}\|\tilde{\bm{\Sigma}}_0\|_1.
	\]
\end{lemma}

Thus, for any fixed $u\geq\underline{\mu}_2(=\sqrt{(4\gamma-2\tilde{\eta})_+\log m+4\log\log m})$,
\begin{equation}\label{1.7}
	\begin{split}
		\mathrm{Var}\left(R_0^*(u)\right)
		&\leq
		Ce^{-u^2/2}\|\tilde{\bm{\Sigma}}_0\|_1\\
		&\leq
		\frac{Cm^{2-2\gamma}}{(\log m)^2},
	\end{split}
\end{equation}
where we use $\|\tilde{\bm{\Sigma}}\|_1\asymp m^{2-\tilde{\eta}}$. Combining (\ref{1.6}) and (\ref{1.7})
and using $s\asymp m^{1-\gamma}$ gives
\[
\mathrm{P}\left(
s^{-1}\left|
R_0^*(u)-(m-s)\bar{\Phi}(u)
\right|>a
\right)
\leq
\frac{C}{(\log m)^2}=o\left(\frac{1}{\sqrt{\log m}}\right),
\]
uniformly over $u\geq\underline{\mu}_2$.

Consequently, given that $\mathbb{T}=[\sqrt{\log\log m}, \sqrt{5\log m}] \cap \mathbb{N}$, we have
\begin{equation}\label{bound.2}
	\begin{split}
		&\mathrm{P}\left(\max\limits_{u\in\mathbb{T},u\geq\underline{\mu}_2}
		s^{-1}\left|
		R_0^*(u)-(m-s)\bar{\Phi}(u)
		\right|>a
		\right)\\
		&\quad\leq
		\sum_{u\in\mathbb{T},u\geq\underline{\mu}_2}\mathrm{P}\left(
		s^{-1}\left|
		R_0^*(u)-(m-s)\bar{\Phi}(u)
		\right|>a
		\right)\\
		&\quad=C\sqrt{\log m}\cdot o\left(\frac{1}{\sqrt{\log m}}\right)=o(1).
	\end{split}
\end{equation} 

    Since
	$\mu_{\min}=\min\{\underline{\mu}_1,
	\underline{\mu}_2\}$,
	at least one of the two preceding bounds (\ref{bound.1}) or (\ref{bound.2})
	applies if we take the maximum over $u\geq\mu_{\min}$. Therefore, for any fixed $a>0$,
	\begin{equation}
		\begin{split}
			&\mathrm{P}\left(\max_{u\in\mathbb{T},u\geq\mu_*}
			s^{-1}\left|
			R_0^*(u)-(m-s)\bar{\Phi}(u)
			\right|>a
			\right)\\
			&\quad\leq\mathrm{P}\left(\max_{u\in\mathbb{T},u\geq\mu_{\min}}
			s^{-1}\left|
			R_0^*(u)-(m-s)\bar{\Phi}(u)
			\right|>a
			\right)\\
			&\quad=
			o\left(1\right)
			+o(1)
			=o\left(1\right),\nonumber
		\end{split}
	\end{equation}
	which implies
	\[
	\max_{u\in\mathbb{T},u\geq\mu_*}
	s^{-1}\left|
	R_0^*(u)-(m-s)\bar{\Phi}(u)
	\right|=o_p(1).
	\]

It remains to show that replacing $z_i^*$ by $\hat z_i^*$ has a
negligible effect. By the triangle inequality, it suffices to establish 
\begin{equation}\label{2.0}
	\max_{u\in\mathbb{T},u\geq\mu_{*}}s^{-1}
	\left|
	R_0(u)
	-
	R_0^*(u)
	\right|
	=o_p(1).
\end{equation}

Recall that
\[
\hat z_i^*
=
z_i^*-a_i\mathbf b_i^T(\widehat{\mathbf w}-\mathbf w).
\]
Therefore,
\[
\left|
\mathbb{I}\{\hat z_i^*>u\}
-
\mathbb{I}\{z_i^*>u\}
\right|
\leq
\mathbb{I}\left\{
|z_i^*-u|
\leq
\left|
a_i\mathbf b_i^T(\widehat{\mathbf w}-\mathbf w)
\right|
\right\}.
\]
Consequently,
\begin{equation}\label{2.1}
	\frac{1}{s}
	\left|
	\sum_{i\in I_0}\mathbb{I}\{\hat z_i^*>u\}
	-
	\sum_{i\in I_0}\mathbb{I}\{z_i^*>u\}
	\right|
	\leq
	\frac{1}{s}
	\sum_{i\in I_0}
	\mathbb{I}\left\{
	|z_i^*-u|\leq\Delta_m
	\right\},
\end{equation}
where
\[
\Delta_m
=
\max_{1\leq i\leq m}
\left|
a_i\mathbf b_i^T(\widehat{\mathbf w}-\mathbf w)
\right|.
\]
By Lemma \ref{lemma:hatW},
\[
\Delta_m
=
O_p\left(
\frac{m^{-(\tilde{\eta}-\gamma)_+}}{\sqrt{\log m}}
\right).
\]
Let
\[
r_m=\frac{m^{-(\tilde{\eta}-\gamma)_+}}{\sqrt{\log m}}.
\]
Then there exists a sequence $C_m\to\infty$, which may be chosen
sufficiently slowly such that $C_m = o(\sqrt{\log m})$, $C_mr_m=o(1)$ and
\[
\mathrm{P}(\Delta_m>C_mr_m)\to0.
\]
Thus, for any fixed $a>0$,
\begin{eqnarray}\label{2.2}
	&&
	\mathrm{P}\left(
	\max_{u\in\mathbb{T},u\geq\mu_{*}}\frac{1}{s}
	\sum_{i\in I_0}
	\mathbb{I}\{|z_i^*-u|\leq\Delta_m\}>a
	\right)
	\nonumber\\
	&\leq&
	\mathrm{P}\left(
	\max_{u\in\mathbb{T},u\geq\mu_{*}}\frac{1}{s}
	\sum_{i\in I_0}
	\mathbb{I}\{|z_i^*-u|\leq C_mr_m\}>a
	\right)
	+
	\mathrm{P}(\Delta_m>C_mr_m).
\end{eqnarray}
The second term is $o(1)$. For any fixed $u\geq\mu_{*}$, by Markov's inequality and the fact that
$z_i^*\sim N(0,1)$ for $i\in I_0$,
\begin{eqnarray}\label{2.3}
	&&
	\mathrm{P}\left(
	\frac{1}{s}
	\sum_{i\in I_0}
	\mathbb{I}\{|z_i^*-u|\leq C_mr_m\}>a
	\right)
	\nonumber\\
	&\leq&
	\frac{m-s}{as}
	\mathrm{P}\left(
	|N(0,1)-u|\leq C_mr_m
	\right)
	\nonumber\\
	&\leq&
	C\frac{m-s}{s}C_mr_m
	\phi(u-C_mr_m)
	\nonumber\\
	&\leq&
	\frac{CC_m}{\sqrt{\log m}}
	m^{\gamma-(\tilde{\eta}-\gamma)_+}
	\phi(u-C_mr_m).
\end{eqnarray}
Let
\[
A=\left[\gamma-(\tilde{\eta}-\gamma)_+\right]_+.
\]
Recall that
	\begin{equation}
		\mu_*
		\geq
		\mu_{\min}
		+
		\frac{1}{2}\left(\min\{a_{\min}\mu,~\sqrt{4\log m}\}-\mu_{\min}\right),\nonumber
	\end{equation}
	where
	\[
	a_{\min}\mu = \sqrt{2a^2_{\min}\cdot h\log m}.
	\]
Given $u\geq\mu_{*}$, since
\[
\mu_{\min}\geq\sqrt{2A\log m},
\]
and 
\[
\min\{a^2_{\min}\cdot h,~2\}>A,
\] 
while $C_mr_m=o(1)$, we have 
\[
u-C_mr_m-\sqrt{2A\log m}-\sqrt{\log\log m}\rightarrow\infty,
\]
so
\[
\exp\left\{\dfrac{\log\log m}{2}+A\log m-\dfrac{(u-C_mr_m)^2}{2}\right\}\to0.
\]
Consequently,
\[
\frac{CC_m}{\sqrt{\log m}}
\exp\left\{
A\log m-\frac{(u-C_mr_m)^2}{2}
\right\}
=o\left(\dfrac{1}{\sqrt{\log m}}\right).
\]
Thus, given that $\mathbb{T}=[\sqrt{\log\log m}, \sqrt{5\log m}] \cap \mathbb{N}$, (\ref{2.3}) implies
\begin{equation}
	\begin{split}
		&\mathrm{P}\left(\max_{u\in\mathbb{T},u\geq\mu_{*}}
		\frac{1}{s}
		\sum_{i\in I_0}
		\mathbb{I}\{|z_i^*-u|\leq C_mr_m\}>a
		\right)\\
		&\quad\leq
		\sum_{u\in\mathbb{T},u\geq\mu_{*}}\mathrm{P}\left(
		\frac{1}{s}
		\sum_{i\in I_0}
		\mathbb{I}\{|z_i^*-u|\leq C_mr_m\}>a
		\right)\\
		&\quad\leq C\sqrt{\log m}\cdot o\left(\frac{1}{\sqrt{\log m}}\right)=o(1).\nonumber
	\end{split}
	\end{equation}

Together with (\ref{2.1}) and (\ref{2.2}), we have
	\[\mathrm{P}\left(
	\max_{u\in\mathbb{T},u\geq\mu_{*}}s^{-1}
	\left|
	R_0(u)
	-
	R_0^*(u)
	\right|>a
	\right)=o(1).
	\]
	This establishes (\ref{2.0}), which
	concludes the proof.

\section{Proofs of results in Section \ref{sec:FNC_TL}}
\label{proof:fnctl}

The notation ``$C$" is used to represent a generic constant, the value of which may vary depending on the context.

For simplicity of notation, the lowercase letters $z_j$, $z_j^*$, and $\hat{z}_j^*$ are used to denote random variables, provided there is no ambiguity in meaning.

\subsection{Proof of Theorem \ref{thm:fnc_int}}

We first characterize the reduced model produced by dependence-adjusted FNC. For a prescribed FNP control level $\epsilon$, let $m(\epsilon)$ denote the number of features extracted from the source domain. Since each extracted source feature corresponds to at most one target predictor, the resulting reduced target model contains
\[
p'(\epsilon)=|\mathcal{U}(\epsilon)| \leq m(\epsilon)
\]
predictors. Accordingly, define the reduced dimension ratio as
\[
\omega_n(\epsilon) = \frac{p'(\epsilon)}{n} \leq \frac{m(\epsilon)}{n},
\]
and let $\kappa(\epsilon)$ denote the corresponding target signal retention rate.

The following lemma characterizes these two quantities. It shows that, under suitable conditions, dependence-adjusted feature extraction yields an asymptotically low-dimensional target model while retaining a guaranteed fraction of the target signal. The signal-retention bound depends explicitly on the similarity between the source and target signal sets and the prescribed FNP control level.

\begin{lemma}[Properties of the reduced model after feature extraction] 		\label{lemma:fnc_int}
	For the source domain, assume the setting and conditions of Theorem \ref{thm:adj_fnp_hat}. Further assume that $m/p=O(1)$.

For the target domain, assume model (\ref{def:model}), $p/n\rightarrow\omega_0\in(0,+\infty)$, and equal signal strengths among the target predictors.

For any fixed FNP control level $\epsilon$, we have
	\[
	\omega_n(\epsilon)\xrightarrow{p}0
	\]

	and
	\[
	\kappa(\epsilon) \geq \sqrt{\frac{|I_1^+|}{|I_1|}}\, D(I_1^+,I_1)
	-
	\frac{|I_1^+|}{|I_1|}\epsilon -o_p(1).
	\]
\end{lemma}

The results for dependence-adjusted FNC+Ridge estimator follow directly by combining Lemma \ref{lemma:fnc_int} with Theorem \ref{thm:ridge}, while the results for dependence-adjusted {FNC+Ridgeless} follow directly by combing Lemma \ref{lemma:fnc_int} with Theorem \ref{thm:ridgeless}.

	\subsection{Proof of Lemma \ref{lemma:fnc_int}}
	Recall $\mu_{\min}$ in (\ref{def:mu_min}) and $\mu_{*}$ in (\ref{mu_star}).
	
	We first establish the dimension-reduction result. For any possibly random threshold $t$, denote the number of source features retained by the dependence-adjusted FNC procedure by
	\[
	m_{\mathcal{G}(\hat{\mathbf{z}}^*,t)}
	=
	\sum_{j\in I_1^+}\mathbb{I}\{\hat z_j^*>t\}
	+
	\sum_{j\in I_0^+}\mathbb{I}\{\hat z_j^*>t\}.
	\]
	Since $s^+=|I_1^+|=m^{1-\gamma}$,
	\begin{eqnarray}
		\frac{m_{\mathcal{G}(\hat{\mathbf{z}}^*,t)}}{m}
		&\leq&
		m^{-\gamma}
		+
		\frac{1}{m}
		\sum_{j\in I_0^+}
		\mathbb{I}\{\hat z_j^*>t\}.
		\label{fnc_ridge_proof_1}
	\end{eqnarray}
	The first term is $o(1)$. We next show that the second term is
	$o_p(1)$ for thresholds satisfying
	\[
	\mathrm{P}(t\geq\mu_*)\to1.
	\]
	
	Recall that
	\[
	\hat z_j^*
	=
	z_j^*
	-
	a_j\mathbf{b}_j^T(\widehat{\mathbf w}-\mathbf w).
	\]
	Therefore,
	\[
	\mathbb{I}\{\hat z_j^*>t\}
	=
	\mathbb{I}\left\{
	z_j^*>
	t+a_j\mathbf{b}_j^T(\widehat{\mathbf w}-\mathbf w)
	\right\}.
	\]
	By Lemma~\ref{lemma:hatW},
	\[
	\Delta_m
	:=
	\max_{1\leq j\leq m}
	\left|
	a_j\mathbf{b}_j^T(\widehat{\mathbf w}-\mathbf w)
	\right|
	=o_p(1).
	\]
	Hence, for any fixed constant $a>0$,
	\[
	\begin{split}
		&
		\mathrm{P}\left(
		\frac{1}{m}
		\sum_{j\in I_0^+}\mathbb{I}\{\hat z_j^*>t\}>a
		\right)
		\\
		&\qquad\leq
		\mathrm{P}\left(
		\frac{1}{m}
		\sum_{j\in I_0^+}
		\mathbb{I}\{z_j^*>t-C\}>a
		\right)
		+
		\mathrm{P}(\Delta_m>C).
	\end{split}
	\]
	Since $\Delta_m=o_p(1)$, the second term is $o(1)$.
	Since
	$z_j^*\sim N(0,1)$ for $j\in I_0^+$, Markov's inequality gives
	\[
	\begin{aligned}
		&\mathrm{P}\left(
		\frac{1}{m}\sum_{j\in I_0^+}
		\mathbb{I}\{z_j^*>\mu_{*}-C\}>a
		\right)\\
		&\qquad\leq
		\frac{|I_0^+|}{ma}\bar{\Phi}(\mu_{*}-C)
		\leq a^{-1}\bar{\Phi}(\mu_{*}-C).
	\end{aligned}
	\]
	By $\mu_{*}-\mu_{\min}\rightarrow\infty$ and
	$\mu_{\min}\to\infty$ from (\ref{2.8}) and (\ref{def:mu_min}), we have
	$\mu_{*}-C\rightarrow\infty$, and therefore
	$\bar{\Phi}(\mu_{*}-C)=o(1)$.
	For any fixed $u$, by monotonicity, we have
	\[
	\begin{aligned}
		&\mathrm{P}\left(
		\sup_{u\geq \mu_{*}}\frac{1}{m}\sum_{j\in I_0^+}
		\mathbb{I}\{z_j^*>u-C\}>a
		\right)\\
		&\qquad=\mathrm{P}\left(
		\frac{1}{m}\sum_{j\in I_0^+}
		\mathbb{I}\{z_j^*>\mu_{*}-C\}>a
		\right)=o(1).\\
	\end{aligned}
	\]
	Since $\mathrm{P}(t\geq\mu_*)\to1$, which implies $\mathrm{P}(t<\mu_*)=o(1)$, we obtain
	\[
	\begin{aligned}
		&\mathrm{P}\left(
		\frac{1}{m}\sum_{j\in I_0^+}
		\mathbb{I}\{z_j^*>t-C\}>a
		\right)\\
		&\qquad\leq\mathrm{P}(t<\mu_*)+\mathrm{P}\left(
		\sup_{u\geq \mu_{*}}\frac{1}{m}\sum_{j\in I_0^+}
		\mathbb{I}\{z_j^*>u-C\}>a
		\right)\\
		&\qquad=o(1)+o(1)=o(1).\\
	\end{aligned}
	\]
	It follows that 
	\[
	\frac{1}{m}
	\sum_{j\in I_0^+}\mathbb{I}\{\hat z_j^*>t\}
	=o_p(1).
	\]
	Together with (\ref{fnc_ridge_proof_1}), this gives
	\begin{equation}\label{fnc_ridge_proof_2}
		\frac{m_{\mathcal{G}(\hat{\mathbf{z}}^*,t)}}{m}
		=o_p(1).
	\end{equation}
	
	For a fixed FNP control level $\epsilon$, let
	$\hat t$ denote the threshold obtained
	under Theorem~\ref{thm:adj_fnp_hat}. As derived in (\ref{eq:hatT}), we have
	\[
	\mathrm{P}(\hat t\geq\mu_*)\to1.
	\]
	Therefore, applying (\ref{fnc_ridge_proof_2}) at $\hat t$, and noting that
	$m(\epsilon) = m_{\mathcal{G}(\hat{\mathbf{z}}^*,\hat t)}$, we obtain
	\[
	\frac{m(\epsilon)}{m}
	=o_p(1).
	\]
	Since $m/p=O(1)$ and the number of predictors in the reduced target model satisfies
	$p'(\epsilon)\leq m(\epsilon)$, 
	\[
	\frac{p'(\epsilon)}{p}
	\leq
	\frac{m(\epsilon)}{p}
	=
	\frac{m(\epsilon)}{m}\frac{m}{p}
	=o_p(1).
	\]
	Together with {$p/n\to\omega_0\in(0,+\infty)$}, this gives
	\[
	\omega_n(\epsilon)
	=
	\frac{p'(\epsilon)}{n}
	=
	\frac{p'(\epsilon)}{p}\frac{p}{n}
	=o_p(1),
	\]
	which proves the first result.
	
	We next establish the target signal-retention result. For any possibly random threshold
	$t>0$, equal signal strengths among the target predictors imply that
	\begin{eqnarray}
		\kappa_{\mathcal{G}(\hat{\mathbf z}^*,t)}
		&\geq&
		\frac{1}{|I_1|}
		\sum_{j\in I_1\cap I_1^+}
		\mathbb{I}\{\hat z_j^*>t\}
		\nonumber\\
		&=&
		\frac{|I_1\cap I_1^+|}{|I_1|}
		-
		\frac{1}{|I_1|}
		\sum_{j\in I_1\cap I_1^+}
		\mathbb{I}\{\hat z_j^*\leq t\}
		\nonumber\\
		&\geq&
		\frac{|I_1\cap I_1^+|}{|I_1|}
		-
		\frac{1}{|I_1|}
		\sum_{j\in I_1^+}
		\mathbb{I}\{\hat z_j^*\leq t\}.
		\label{fnc_ridge_proof_3}
	\end{eqnarray}
	
	At the FNC threshold $\hat t$, Theorem~\ref{thm:adj_fnp_hat} gives
	\[
	\mathrm{FNP}_{\mathcal{G}(\hat{\mathbf z}^*,\hat t)}
	\leq
	\epsilon+o_p(1).
	\]
	Since
	\[
	\mathrm{FNP}_{\mathcal{G}(\hat{\mathbf z}^*,\hat t)}
	=
	\frac{1}{|I_1^+|}
	\sum_{j\in I_1^+}
	\mathbb{I}\{\hat z_j^*\leq\hat t\},
	\]
	we obtain
	\[
	\frac{1}{|I_1|}
	\sum_{j\in I_1^+}
	\mathbb{I}\{\hat z_j^*\leq\hat t\}
	\leq
	\frac{|I_1^+|}{|I_1|}\epsilon
	+o_p(1),
	\]
	where the $o_p(1)$ term absorbs the factor
	$|I_1^+|/|I_1|$ under the assumed asymptotic regime.
	
	Setting $t=\hat t$ in (\ref{fnc_ridge_proof_3}) and noting that
	$\kappa(\epsilon)=\kappa_{\mathcal{G}(\hat{\mathbf z}^*,\hat t)}$,
	we obtain
	\[
	\kappa(\epsilon)
	\geq
	\frac{|I_1\cap I_1^+|}{|I_1|}
	-
	\frac{|I_1^+|}{|I_1|}\epsilon
	-o_p(1).
	\]
	Finally, by the definition of $D(I_1^+,I_1)$,
	\[
	\frac{|I_1\cap I_1^+|}{|I_1|}
	=
	\sqrt{\frac{|I_1^+|}{|I_1|}}\,
	D(I_1^+,I_1).
	\]
	Therefore,
	\[
	\kappa(\epsilon)
	\geq
	\sqrt{\frac{|I_1^+|}{|I_1|}}\,
	D(I_1^+,I_1)
	-
	\frac{|I_1^+|}{|I_1|}\epsilon
	-o_p(1),
	\]
	which proves the second result.

\end{document}